%% file: main.tex
\pdfoutput=1
\documentclass{article}

\usepackage{microtype}
\usepackage{graphicx}
\usepackage{booktabs} %
\usepackage{array}    %
\usepackage{arydshln} %

\usepackage[pdftex]{hyperref}
\hypersetup{ pdftitle = {CryoEmu: From Raw Cryo-EM Particles to All-Atom Biomolecular Ensembles via Pair-Representation Mixtures}}

\expandafter\def\csname ver@algorithmic.sty\endcsname{}

\usepackage[accepted]{icml2025}
\makeatletter
\renewcommand{\Notice@String}{}
\makeatother

\usepackage{amsmath}
\usepackage{amssymb}
\usepackage{mathtools}
\usepackage{amsthm}

\usepackage[capitalize,noabbrev]{cleveref}

\usepackage{capt-of}   %
\usepackage{stfloats}  %
\usepackage{wrapfig}
\usepackage{placeins}  %
\usepackage{float}     %
\usepackage{algpseudocode}
\usepackage{longtable,arydshln}
\usepackage{tikz}
\usetikzlibrary{arrows.meta,fit,backgrounds}
\algrenewcommand{\algorithmicrequire}{\textbf{Input:}}
\algrenewcommand{\algorithmicensure}{\textbf{Output:}}

\renewcommand{\cite}{\citep}

\graphicspath{{results/}{./}}

\newcommand{\rr}{\mathbf{r}}

\newcommand{\uu}{\mathbf{u}}
\newcommand{\Ncal}{\mathcal{N}}

\DeclareMathOperator*{\logsumexp}{logsumexp}
\DeclareMathOperator*{\softmax}{softmax}
\DeclareMathOperator{\CTF}{CTF}

\DeclareMathOperator*{\argmax}{arg\,max}

\icmltitlerunning{CryoEmu: Cryo-EM Conformational Landscapes with Structure Prediction Models}

\begin{document}

\twocolumn[
\icmltitle{CryoEmu: From Raw Cryo-EM Particles to All-Atom Biomolecular Ensembles via Pair-Representation Mixtures}

\icmlsetsymbol{equal}{*}
\begin{icmlauthorlist}
\icmlauthor{James M. Krieger}{fci}
\icmlauthor{Adam Foster}{comp}
\icmlauthor{Sarah Lewis}{comp}
\icmlauthor{Alexandru-Nicolae Popescu}{fci}
\icmlauthor{Wai Shing Tang}{comp}
\icmlauthor{Frank No\'{e}}{comp}
\icmlauthor{Radoslav I. Enchev}{fci}
\end{icmlauthorlist}

\icmlaffiliation{fci}{Visual Biochemistry Laboratory, Francis Crick Institute, London, UK}
\icmlaffiliation{comp}{AI for Science, Microsoft Research}

\icmlcorrespondingauthor{Radoslav I. Enchev}{radoslav.enchev@crick.ac.uk}
\icmlcorrespondingauthor{Frank No\'{e}}{franknoe@microsoft.com}

\icmlkeywords{Structural Biology, Diffusion Models, Cryo-EM, Machine Learning, ICML}

\vskip 0.3in
]

\printAffiliationsAndNotice{}  %

\begin{abstract}
    {\hyphenpenalty=10000 \emergencystretch=1.5em %
        Cryo-electron microscopy (cryo-EM) can capture individual copies of a molecular machine at many stages of
        its functional cycle. In routine single-particle analysis, the demands on expert time and computing
        resources often limit atomic modelling to a few well-populated states. We develop CryoEmu to model a
        broader range of conformations directly from particle images, without first reconstructing a density map
        for each state. CryoEmu represents an ensemble as a mixture model in the pair representation space of a pretrained biomolecular diffusion model, either Boltz2 or BioEmu2.
        We train our ensembles by maximum a posteriori estimation, marginalise over unknown particle poses and adapt the number of mixture components by split--merge
        expectation maximisation. For the bacterial DNA damage sensor UvrA, CryoEmu recovers both activated
        conformations,
        including one that
        neither base model sampled. 
        For the ABC transporter MsbA, it recovers inward- and outward-open states,
        a feat that requires significant large-scale conformational change away from the unguided base model.
        From a heterogeneous, unlabelled MsbA particle set, CryoEmu identified the known PDB-deposited states as well as hinting at a previously uncharacterised intermediate state.
    \par}
\end{abstract}

\section{Introduction}\label{sec:intro}

{\hyphenpenalty=10000 \exhyphenpenalty=10000 \emergencystretch=1.5em %
Machine learning has transformed structural biology, particularly in structure prediction and
single-particle cryo-electron microscopy (cryo-EM). A central challenge is to relate structural variability
to molecular mechanism. An ABC transporter, for example, can open to either side of a membrane, and even within
the inward-open state the extent of opening can vary. Cryo-EM can resolve both distinct states and
continuous variation \cite{scheres2007disentangling,cryodrgn,recovar}. AI agents can now automate much of this analysis, under human
supervision \cite{athukoralage2026vault} or independently on benchmark complexes
\cite{cort2026cryoanalysisbench}. In routine practice, however,
specialists still inspect successive reconstructions, decide how many classes to try and select particle
subsets for further refinement \cite{kinman2023cryodrgn}. Each subdivision leaves fewer images per map and
adds to the time and computation needed for refinement, model building and validation. As a result, the
atomic models often describe only a few well-populated states, even when the images contain evidence of
further variation \cite{toader2023methods}.\par}

{\hyphenpenalty=10000 \emergencystretch=1.5em %
A complementary approach is to use prior knowledge of protein structure to propose atomic models and ask
which of them the images support.
Since AlphaFold 3 \citep{abramson2024af3}, the majority of state-of-the-art biomolecular structure models have been based on diffusion sampling \citep{boltz2,protenixv1,gastegger2026bioemu2} and so can theoretically sample a wide range of conformations. 
In practice, however, these models typically under-sample the conformational landscape, focusing probability mass on a dominant mode. Several mechanisms have been proposed to enhance conformational diversity: BioEmu2 trained on large quantities of in-house molecular dynamics data \citep{gastegger2026bioemu2}, whereas other authors proposed to manipulate an existing pretrained model at inference time to enhance diversity \citep{delalamo2022,wallner2023afsample,suzuki2026pairscaling}.\par}

{\hyphenpenalty=10000 \emergencystretch=1.5em %
Guiding a generative model with experimental data can even reveal a
state the base model missed.
ROCKET \citep{rocket2025} edits multiple sequence alignment (MSA) inputs to AlphaFold 2 given a cryo-EM density, recovering an outward-open transporter state when AlphaFold2 only predicted inward-open models.
Several other methods now optimise internal representations of generative models at inference time to improve agreement with
experimental data, including NMR measurements, X-ray diffraction data and reconstructed volumes from
cryo-EM \cite{maddipatla2026,embedopt2026}.

A single volume, however, can average over the very differences
we wish to resolve, and also requires much of the original cryo-EM processing pipeline to obtain. To distinguish molecules that contributed to the same density, we propose to return to the
individual cryo-EM images. The challenge is to disentangle changes in conformation from changes in viewing
direction. These challenges are starting to be solved with several methods using particle likelihoods to score atomic models and refine ensembles (see Sec~\ref{sec:related_work}).

{\hyphenpenalty=10000 \emergencystretch=1.5em %
In CryoEmu, each class represents an ensemble of atomic structures (Fig.~\ref{fig:1_method}).
One class, for example, can describe inward-open transporters with different degrees of
opening. Each class has its own pair
representation, which conditions a pretrained diffusion model. The overall ensemble is then
$\sum_k \pi_k p(x \mid z_k)$, where $\pi_k$ are weights and $z_k$ are different, learned pair
representations. We fit the ensemble by \emph{maximum a posteriori} estimation, applying
gradient descent in pair representation space and fully marginalising over unseen poses at
every invocation of the likelihood. We further adapt the number of classes by split--merge
expectation maximisation \cite{ueda2000smem}.\par}

Very recent work on Fold'EM \cite{foldem} also showed that generative models can recover
structures from heterogeneous particle images even when poses are unknown, with one atomic
structure per class and the number of classes set in advance. CryoEmu extends this approach by representing each component as an ensemble of atomic structures, marginalising over unknown particle poses and adapting the number of components during inference. This allows us to explore both discrete and continuous conformational heterogeneity without specifying the number of states in advance.

In summary, we make three main contributions.
\begin{itemize}
  \item CryoEmu fits a mixture of atomic ensembles without precomputed poses, class labels or a fixed number
  of classes. We implement our pair-representation space update for two base models, Boltz2 and BioEmu2 \cite{boltz2,gastegger2026bioemu2}. 
  \item Applied to UvrA, a bacterial ATPase recognising DNA damage \cite{nirwal2025uvra}, CryoEmu recovers
  both activated DNA-bound conformations from each class alone and from a mixture of the two, despite
  one of them (9GXQ) being absent from the ensembles sampled by either unguided base model.
  \item For the bacterial ABC transporter MsbA incubated with ATP before vitrification \cite{zhang2024msba},
  CryoEmu recovers key states from each class alone, a mixture of the two and unprocessed particles.
  From unprocessed particles, CryoEmu identified a range of intermediate states, potentially including some that do not have a corresponding PDB entry. This reveals the existence of greater conformational diversity than is typically recoverable by the traditional pipeline. We ran a classical density reconstruction using the subsets of particles identified by CryoEmu, and this partially bore out this finding.
\end{itemize}

\section{Background}\label{sec:background}

\subsection{Density reconstruction from cryo-EM images}
\label{sec:background:density}
\begingroup\setlength{\abovedisplayskip}{12pt plus 4pt minus 2pt}\setlength{\belowdisplayskip}{12pt plus 4pt minus 2pt}%
Single-particle cryo-EM data is formed by transmitting a beam of electrons through a vitrified specimen, capturing $10^4$ to $10^6$ individual `particles' \citep{toader2023methods}.
Given a macromolecule with atomic configuration $x_i$, the electron beam `sees' the structure through its implied charge density $V_i$.
This gives a statistical model $Y_i \sim p(Y \mid V_i, \psi_i)$ for the $i$th particle image, independently over particles, where $\psi_i$ indicates unobserved variables including the physical pose of $x_i$, and the common likelihood model incorporates the physics of image formation and a noise process \citep{scheres2012bayesian,cryolike}.
A homogeneous reconstruction assumes a common density $V$ across particles, which suits a rigid macromolecule whose copies share one conformation. Given a prior distribution $p(V)$, a \emph{maximum a posteriori} (MAP) estimate \citep{scheres2012bayesian} of $V$ can be computed via marginalization over $\psi$ and optimization of $V$
\begin{equation}\label{eq:v_map}
\begin{aligned}
    V^{\text{MAP}}=\argmax_V\  p(V) \prod_{i=1}^n \int p(\psi)p(Y_i \mid V, \psi) \,d\psi.
\end{aligned}
\end{equation}
Implementations generally represent $V$ on a voxel grid and optimize it by expectation--maximization \citep{dempster1977,scheres2012}.
Extending this to discrete heterogeneity \citep{scheres2007disentangling} gives $K$ densities with weights $\pi_1,\dots,\pi_K$. Writing the $\psi$-marginalized likelihood as $p(Y \mid V)$, the MAP objective for $V^\text{MAP}_{1:K},\pi^\text{MAP}_{1:K}$ is
\begin{equation}\label{eq:v_map_multimodal}
     \argmax_{V_{1:K},\pi_{1:K}} \ \prod_{k=1}^K p(V_k) \prod_{i=1}^n  \left(\sum_{k=1}^K \pi_k p(Y_i \mid V_k) \right) .
\end{equation}
Other approaches to heterogeneity are discussed in Sec.~\ref{sec:related_work}.
Density-based methods face several challenges: the grid representation is overly expressive, so the optimisation is prone to problems in the data such as preferred orientations and low signal, which can leave parts of the density poorly constrained \citep{scheres2012overfitting,henderson2013avoiding,sorzano2022consensus}. Workflows therefore proceed iteratively and use regularisation to limit overfitting \cite{scheres2012bayesian,kimanius2024blush}, and a remaining task is to build the atomic model into the density \citep{malhotra2019modelling,bansia2026modelbuildingDL}.

\par\endgroup

\subsection{Diffusion generative models of biomolecular structural ensembles}\label{sec:background:generative}
Recent generative models of biomolecular structure \cite{boltz2,gastegger2026bioemu2} follow AlphaFold 3 \citep{abramson2024af3} in using two submodules. In the sequence trunk, sequence-based information is processed to produce a pair representation $z_\text{trunk}$ that carries relationship information for every residue pair in the system (suitably generalized to non-protein constituents).
In the structure module, $z_\text{trunk}$ is taken as an input and the predicted atomic structure is progressively denoised to produce a structural sample. By diffusing the final structure from noise, a range of structural predictions can be sampled for a given $z_\text{trunk}$.

The structure module is trained as a denoiser \citep{karras2022edm}: a clean structure $x$ is corrupted with Gaussian noise of width $\sigma$ and the denoiser model $D_\theta(x+\sigma\varepsilon;\sigma, z_\text{trunk})$ is optimized to reconstruct the original. At inference time, $D_\theta$ gives the drift of a stochastic differential equation that progressively generates the structure.

Diffusion models can in theory sample a wide range of conformational states but large-scale biomolecular structure models tend to focus on a narrow mode \citep{chakravarty2024alphafold}; to widen this, Boltz2 was trained on public MD data \citep{boltz2} and BioEmu2 on large-scale proprietary MD data \citep{gastegger2026bioemu2}. Other methods widen sampling at inference time by MSA perturbation, enhanced sampling and steering (Sec.~\ref{sec:related_work}).

\section{CryoEmu}\label{sec:cryoemu}

We bring the power of modern generative biomolecular structure models to bear on cryo-EM data analysis.
This direction offers many benefits: it proceeds directly from data to atomic models, skipping density reconstruction; it leverages the performance of large models as a much improved starting point for analysis and as implicit regularisation towards the space of plausible structures; and it offers a path to more streamlined and automatic analysis.

\subsection{Homogeneous atomic reconstruction in the pair representation latent space}
\label{sec:cryoemu:homogeneous}
As in classical reconstruction, the data signal enters via the particle image likelihood
\begin{equation}\label{eq:marginalized_lik}
    p(Y_i \mid x) = \int p(Y_i \mid V(x), \psi) \, d\psi
\end{equation}
where $V(x)$ maps an atomic structure to its implied charge density.
Our image likelihood is derived from CryoLike \citep{cryolike} and uses full marginalization over $\psi$ at every invocation (unknown pose setting). 
To incorporate the likelihood signal from experimental data into the generative model, one might consider targeting a Bayesian posterior $p(x \mid Y_{1:n}) \propto p_\theta(x)\prod_{i=1}^n p(Y_i \mid x)$,
where $p_\theta(x)$ denotes the generative model's unguided sampling distribution, produced using $z_\text{trunk}$.
Steering methods \citep{chung2023dps} can be employed to move samples from this prior towards the posterior.
We repeatedly found, however, that the generative model prior is too strong for this to be a suitable method---as seen in Appendix~\ref{sec:alternatives}, even the more flexible base model, BioEmu2, samples a small region of conformational space and steering was insufficient.

Instead, we seek a MAP estimate in the pair representation space of the generative model,
\begin{equation}\label{eq:z_map}
    z^\text{MAP} = \argmax_z p(z \mid z_\text{trunk}) \prod_{i=1}^n  \mathbb{E}_{p_\theta(x \mid z)}\left[ p(Y_i \mid x) \right],
\end{equation}
where $p(z\mid z_\text{trunk})$ encourages the model to remain somewhat close to the sequence trunk's original output, and $p_\theta(x \mid z)$ samples from the structure module given the edited pair representation $z$.
Comparing to homogeneous density reconstruction of \eqref{eq:v_map}, our proposal \eqref{eq:z_map} optimizes in a model-defined latent space where each point itself defines an ensemble over atomic structures $p_\theta(x \mid z)$, rather than on a voxel grid defining a density.
Homogeneity in the sense of this paper therefore refers to a single $z$-defined distribution over $x$, as opposed to a single atomic structure.

Samples from the distribution $p_\theta(x \mid z)$ are not directly accessible as differentiable functions of $z$. To approximately maximize \eqref{eq:z_map}, we optimize $z$ via the one-step denoiser outputs (as introduced in Sec.~\ref{sec:background:generative}).
The exact loss and learning algorithm are described in Appendix~\ref{sec:onecomp}.

\begin{figure*}[t]
\centering
\includegraphics[width=0.9\textwidth,keepaspectratio]{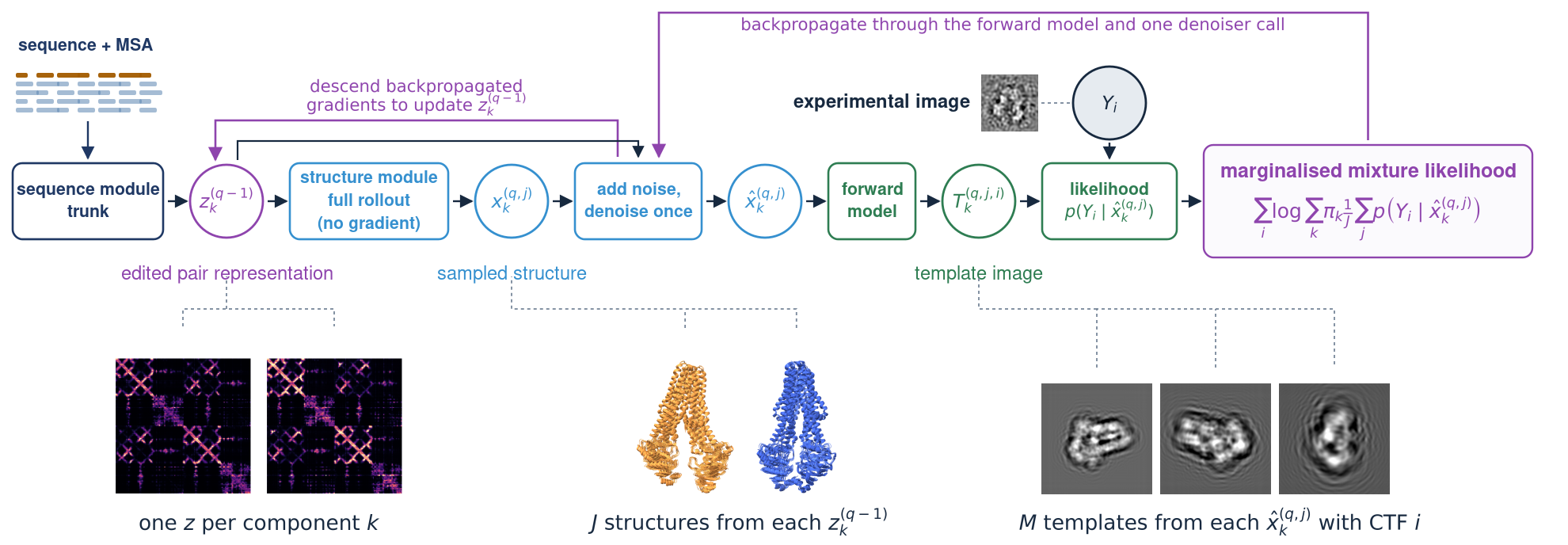}
\vspace{-9pt}%
\caption{\textbf{Method schematic for CryoEmu.}
Multiple structural ensembles are generated by conditioning sampling from structure prediction diffusion models with pair representation embeddings optimised from sequence trunk outputs with image likelihood gradients.
}
\label{fig:1_method}
\end{figure*}

\subsection{Heterogeneous reconstruction with a known number of modes}
\label{sec:cryoemu:heterogeneous}

Our approach can rather directly be extended to discover multiple modes in structure space from a set of particle images without cluster labels.
Our key idea is to define a mixture model with different learned values of the pair representation defining its components (see Fig.~\ref{fig:1_method}).
The structural ensemble that we learn in this case is defined by $K$ pair representations $z_1,\dots,z_K$ with weights $\pi_1,\dots,\pi_K$ giving a mixture over structures $\sum_{k=1}^K \pi_k p_\theta(x \mid z_k)$. \par}

As before, we seek a MAP estimate of the model parameters,
\begin{equation}\label{eq:z_map_hetero}
\begin{aligned}
    & z_{1:K}^\text{MAP}, \pi^\text{MAP}_{1:K} = \argmax_{z_{1:K},\pi_{1:K}} \Bigg( \sum_{k=1}^K \log p(z_k \mid z_\text{trunk}) \\
    & \qquad + \sum_{i=1}^n \log \sum_{k=1}^K  \pi_k \mathbb{E}_{p_\theta(x \mid z_k)}\left[p(Y_i \mid x)\right]  \Bigg),
\end{aligned}
\end{equation}
{\hyphenpenalty=10000 \emergencystretch=1.5em %
combining pair representation learning with the classical heterogeneous reconstruction of eq.~\eqref{eq:v_map_multimodal}.
Our specific optimization algorithm follows the same principle as the homogeneous case: we maximize the marginalized likelihood of the one-step denoiser outputs. Marginalization is now over both $k$ and $x$ as shown in eq.~\eqref{eq:z_map_hetero} and Appendix~\ref{sec:kcomp}.
This relationship also enables classification across components when holding $z_k$ fixed (Appendix~\ref{sec:classify}).\par}

\subsection{Unknown number of modes with SMEM}
\label{sec:cryoemu:smem}
Finally, we turn our attention to discovering an unknown number of modes in a structural ensemble.
While the MAP estimation objective in this case is little different to our two earlier sections, the problem of optimization with an unknown number of variables becomes substantially trickier.

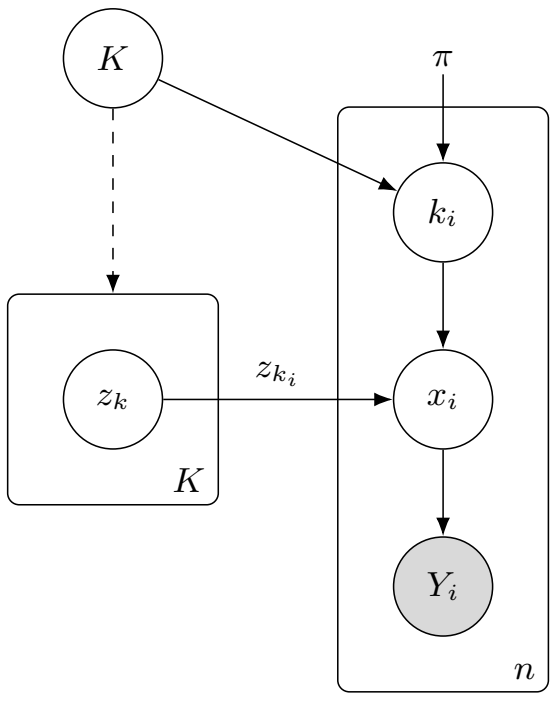
\begin{figure}[t]
    \centering
    \resizebox{0.45\columnwidth}{!}{
        \begin{tikzpicture}[
            >=Latex,
            cryo latent/.style={circle, draw, minimum size=9mm, inner sep=1pt},
            input/.style={inner sep=2pt},
            plate/.style={draw, rounded corners=3pt, inner sep=5mm},
            every node/.style={font=\small}
        ]
            \node[cryo latent] (K)  at (-2,   2.4) {$K$};
            \node[cryo latent] (z)  at (-2,  -0.7) {$z_k$};
        
            \node[input]    (pi)    at (1,  2.4) {$\pi$};
            \node[cryo latent] (k)  at (1,  1)   {$k_i$};
            \node[cryo latent] (x)  at (1, -0.7) {$x_i$};
            \node[cryo latent, fill=black!15]
                           (Y)     at (1, -2.4) {$Y_i$};
        
            \begin{scope}[on background layer]
                \node[plate, fit=(z),
                      label={[anchor=south east]south east:$K$}]
                    (clusters) {};
                \node[plate, fit=(k)(x)(Y),
                      label={[anchor=south east]south east:$n$}]
                    (particles) {};
            \end{scope}
        
            \draw[->] (K) -- (k);
            \draw[->] (pi) -- (k);
            \draw[->] (k) -- (x);
            \draw[->] (z) -- node[above] {$z_{k_i}$} (x);
            \draw[->] (x) -- (Y);
            \draw[->, dashed] (K.south) -- (clusters.north);
        \end{tikzpicture}
    }
    \vspace{-3pt}%
    \caption{\textbf{Probabilistic graphical model for CryoEmu.}
    Circles are random variables and the shaded circle is the observed particle image.
    The system is $K$ components, each with a pair representation $z_k$; the dashed arrow marks that
    $K$ sets the size of the $K$ plate rather than a conditional dependence. For particle $i$ the label
    $k_i$ is drawn with probabilities $\pi$, the structure $x_i$ from the frozen diffusion model
    conditioned on $z_{k_i}$, and the image $Y_i$ follows by the image formation model, marginalised over
    pose.}
    \label{fig:pgm}
    \vspace{-4pt}%
\end{figure}

We augment our overall probabilistic model by placing a geometric prior $K \sim \text{Geom}(p_K)$ over the number of clusters.
The graphical model in Fig.~\ref{fig:pgm} illustrates our full probabilistic model. Its posterior over the unknown variables is
\predisplaypenalty=0 %
\begin{equation}\label{eq:marg_lik_smem}
\begin{aligned}
    & p(K, z_{1:K} \mid Y_{1:n}, \pi_{1:K}) \\
    & \propto p(K)\prod_{k=1}^K p(z_k \mid z_\text{trunk}) \prod_{i=1}^n \sum_{k=1}^K \pi_k \mathbb{E}_{p_\theta(x\mid z_k)}[p(Y_i \mid x)].
\end{aligned}
\end{equation}
\predisplaypenalty=10000 %
Following MAP estimation again, for a fixed value of $K$ we apply multi-round SGD for $z_{1:K}$, refitting $\pi_{1:K}$ at each round.
To optimize $K$, we base our method on split--merge expectation--maximization (SMEM) \cite{ueda2002vbsmem}.

For a \emph{split} proposal, given a sample of $J$ structures $x_k^{(q, j)} \overset{\text{iid}}{\sim} p_\theta(x \mid z^{(q-1)}_k)$ for cluster $k$ at step $q$, we mean-centre, superpose, and project them onto the first principal component. 
A split is proposed when the principal component values for cluster $k$
are bimodal (Sarle's coefficient \cite{ellison1987effect} at least $0.6$), the two halves are well
separated (silhouette \citep{rousseeuw1987silhouettes} at least $0.5$) and their medoids are at least $2$\,\AA{} apart in RMSD.
When multiple $k$ pass the threshold, we split the one with the highest silhouette.

For a \emph{merge} proposal, we use the same centred and superposed samples and score each cluster pair $k, k'$ by the RMSD between their medoids in units of the mean of their spreads, the spread being the RMSD of a cluster's samples to its own medoid; the pair is eligible when this ratio is at most 2; where several pairs are eligible, we merge the least separated. The merged cluster takes the mean of $z_k$ and $z_{k'}$ as its $z$-value.
The merge is chosen after the split, so a child of the split can merge with another cluster.

{\hyphenpenalty=10000 \emergencystretch=1.5em %
Following a split or merge, we re-optimize only parameters of clusters involved in the split or merge, keeping two parallel mixtures: the \emph{proposal}, which has the children, and the \emph{comparator}, which keeps the original clusters. %
We run SGD as usual, but without updating $\pi$ and $z$ values for uninvolved clusters, this matches the partial EM step of \citet{ueda2000smem}. We compare the marginal likelihoods, as per eq.~\eqref{eq:marg_lik_smem}, of a held-out validation set under the proposal and the comparator.
We accept the move when the gain on the held-out set 
exceeds
$\lambda\,\Delta K$, where $\lambda=-\log(1-p_K)$ accounts for the prior on $K$ and
$\Delta K$ is the proposed change in the value of $K$ from splits and merges.
For a merge this cost is negative, so a merge may be accepted
that loses a little likelihood.
Further details are presented in Appendix~\ref{sec:methods-smem}.\par}

\section{Related Work}
\label{sec:related_work}

{\hyphenpenalty=10000 \exhyphenpenalty=10000 \emergencystretch=1.5em %
Biophysics, structure prediction and cryo-EM are converging on structural ensembles as a central paradigm for explaining function. Authors have approached the task of generating physically plausible ensembles in various ways. Enhanced-sampling molecular dynamics uses physics \cite{henin2022enhancedsampling,xie2026enhanced}; AlphaFold-related approaches perturb inputs \cite{sala2023}, steer diffusion with experimental data \cite{maddipatla2025inverse, cryoboltz, crystalboltz}, or optimise representation embeddings \cite{rocket2025, confornets, conforflux, maddipatla2026, embedopt2026}; and hybrids combine the two \cite{alphafoldMetainference, ohnuki2026af3red, conformix}.\par}

Most cryo-EM methods go from images to volumes, using discrete classification or continuous approaches like PCA and neural networks \cite{toader2023methods, cossioZhongReview}.
Images were connected directly to atomic models early on. BioEM evaluates the posterior probability per image given a predefined set of candidate structures \cite{bioem}. HEMNMA and its descendants \cite{hemnma, hamitouche2022deephemnma, mdspace, woollard2022physics} instead generate a conformation per image by optimising normal mode amplitudes and alignments, and Orbweaver \cite{palovcak2026orbweaver} takes a starting structure and learns its covariance, modes of motion and their extents. CryoLike \cite{cryolike} builds on BioEM and uses a Fourier--Bessel representation to compute image-to-structure likelihoods efficiently. CryoSBI \cite{cryosbi} amortises the comparison of images with structures by simulation-based inference, and EMber \cite{ember} pretrains an image encoder whose embeddings can be probed for the populations of candidate states. These all depend on prior structural information: an ensemble of candidate models or a reference model with global normal modes. CryoJAX ensemble optimisation (cryoJAX-EO) \cite{cryojaxEnsemble} removes this limit by refining atomic coordinates and ensemble weights directly, by automatic differentiation with an MD force field prior.

{\hyphenpenalty=10000 \exhyphenpenalty=10000 \emergencystretch=1.5em %
Many methods build on autoencoders like CryoDRGN \cite{cryodrgn}, where an encoder maps each image to a latent vector, which a decoder maps to a volume. They instead decode atomic structures \cite{cryofold, atomvae, li2024cryostar, ducrocq2025cryosphere, cryodyna}. CryoSPHERE \cite{ducrocq2025cryosphere} learns the partitioning and movements of a structure as segments, like multi-body refinement \cite{multibodyRefinement2018}. \par}

Recent work brings AlphaFold-type models to particle images. CoCoFold \cite{cocofold} finetunes the AlphaFold-Multimer structure module and CoCoFold2 \cite{cocofold2} optimises embedding perturbations for Protenix, each giving a single structure. CryoARC \cite{cryoarc} and CoCoFlex \cite{cocoflex} give a structure per particle by encoding each image into a change to the pair representation or embeddings. Fold'EM, developed concurrently with CryoEmu, optimises poses, and one embedding and structure per class for Protenix, and interpolates between embeddings for continuous motion \cite{foldem}. CryoEmu learns a mixture of ensembles and learns the number of mixture components, marginalising over poses without prior classification.

\input{uvra_table2_foldem_wide_b512only_27dec}

\section{Results}\label{sec:results}

We apply CryoEmu and related methods to two systems with public EMPIAR datasets \cite{iudin2016empiar}: the DNA repair protein UvrA bound to AMP-PNP and DNA (Fig.~\ref{fig:foldem_experiment}; EMPIAR-13396, image sets 3 and 4) \cite{nirwal2025uvra} as previously studied by \citet{foldem} and the ATP-binding cassette (ABC) exporter MsbA (Fig.~\ref{fig:3_single}; EMPIAR-12507) \cite{zhang2024msba}, which is a well-studied system with a wide range of conformations.

\subsection{CryoEmu on UvrA--DNA classes and mixtures}\label{sec:uvra}

\begin{figure*}[!t]
\centering
\includegraphics[width=0.81\textwidth,keepaspectratio]{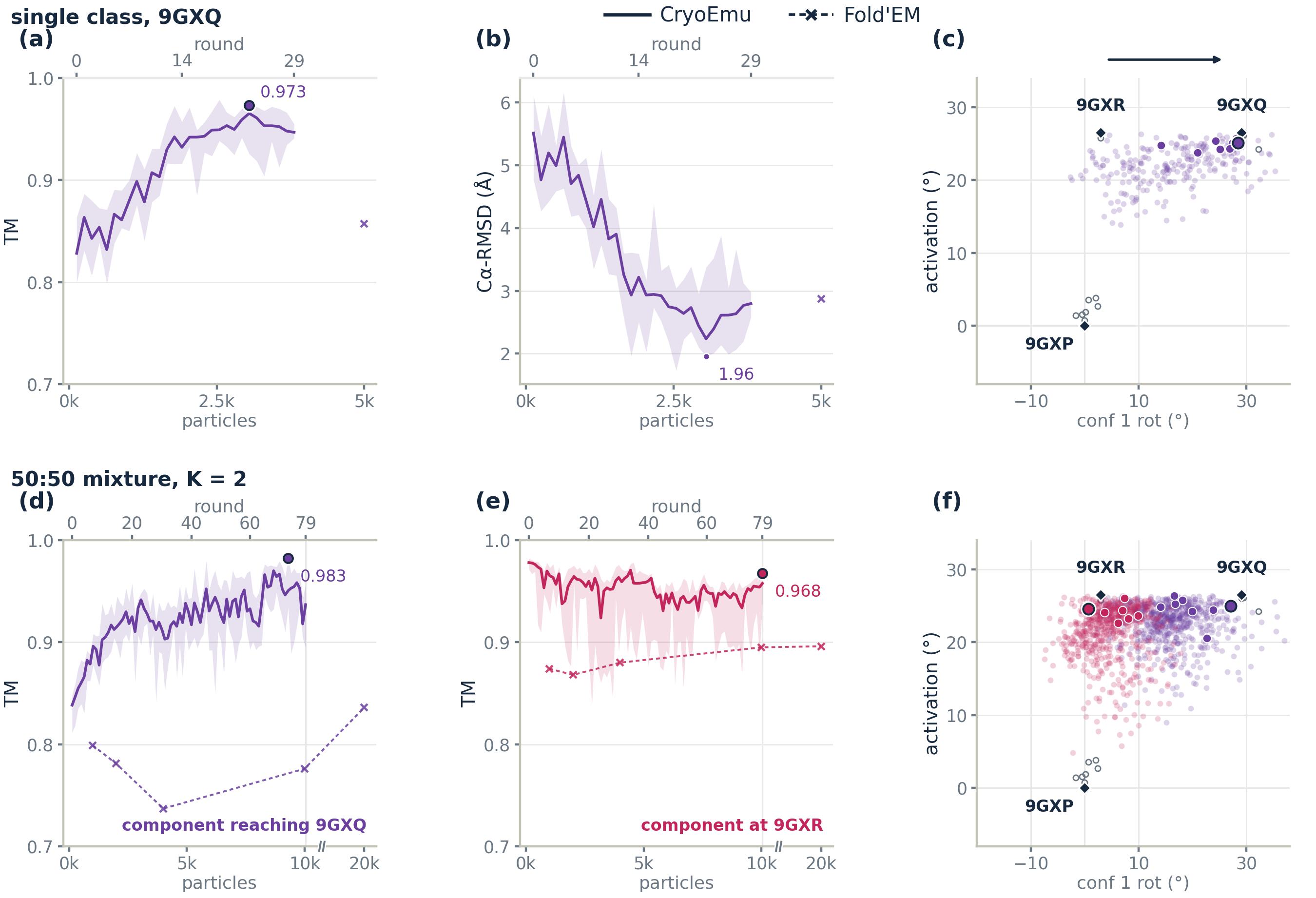}
\hyphenpenalty=10000 \exhyphenpenalty=10000 \emergencystretch=1.5em %
\caption{\textbf{Boltz2 CryoEmu on UvrA--DNA.}
\textbf{(a--c)} One class of 9GXQ particles and \textbf{(d--f)} two components on the 50:50 mixture, 9GXQ purple and 9GXR crimson.
\textbf{(a, d, e)} TM-score and \textbf{(b)} C$\alpha$ RMSD to the run's own target, against particles consumed with the round on the upper axis: line, median over the round's samples; band, their spread; cross, Fold'EM at the particles it used. Best samples with high TM scores have large ringed circles and a separate lowest RMSD sample has a dot, reported in Table~\ref{tab:uvra}.
\textbf{(c, f)} Activation rotation against conformation~1 rotation: small dots are every round, darkening with round, and the larger circles show the round the ringed sample comes from; diamonds and open circles are deposited structures. The arrow in (c) is the direction of travel.
The deposited structures and base models are in Fig.~\ref{fig:s_uvra_deposited}, the 9GXR single class in Fig.~\ref{fig:s_uvra_single} and the rest of the mixture runs in Fig.~\ref{fig:s_uvra_mixture}.
}
\label{fig:foldem_experiment}
\end{figure*}

{\hyphenpenalty=10000 \exhyphenpenalty=10000 \emergencystretch=1.5em %
UvrA binds DNA as a dimer on either side of a damage site, in a basal state with ADP or no nucleotide (9GXP). AMP-PNP switches it to two conformations, 9GXQ (conformation 1) and 9GXR (conformation 2), through rotations between subunits and DNA bending (Fig.~\ref{fig:s_uvra_deposited}a). Particles are deposited as separate sets, so the two classes can be analysed separately and together, as the Fold'EM authors did \cite{foldem}.\par}

{\hyphenpenalty=10000 \emergencystretch=1.5em %
We modelled the complex with four AMP-PNP molecules and two ions each of magnesium and zinc, as in 9GXQ. We modelled the abasic damage site as either a full adenine (A) base as the Fold'EM authors did \cite{foldem} or as an unknown nucleotide (N) that ends up abasic as in the experiment, both well supported by both base models. Base Boltz2 sampled a single conformation near 9GXR with straighter DNA, as the Fold'EM authors observed for Protenix-v1 \cite{foldem}.
Base BioEmu2 sampled a wider range, approaching all three conformations, but still further from 9GXQ (Fig.~\ref{fig:s_uvra_deposited}b--c).

On single classes, Boltz2 CryoEmu with full A moved samples to each target (Fig.~\ref{fig:foldem_experiment}a--c, Fig.~\ref{fig:s_uvra_single}a--b and Table~\ref{tab:uvra}). Lowest RMSDs were 1.96 and 1.68 \AA{} to 9GXQ and 9GXR, against 2.87 and 1.54 \AA{} for Fold'EM with \textit{ab initio} poses.\par} 

{\hyphenpenalty=10000 \emergencystretch=1.5em %
On the 50:50 mixture, Boltz2 CryoEmu with two components separated the conformations (Fig.~\ref{fig:foldem_experiment}d--f), with one component reaching 1.57 \AA{} to 9GXQ and the other 2.14 \AA{} to 9GXR, against 3.72 and 1.66 \AA{} for the \textit{ab initio} Fold'EM mixture (Table~\ref{tab:uvra}), from fewer particles, with more rounds improving 9GXQ RMSD and staying close to 9GXR.\par}

BioEmu2 CryoEmu separated the conformations less well between two components, in line with its wider prior, but one component sampled both, with best C$\alpha$-atom RMSDs to 9GXQ and 9GXR of 1.43 and 2.08 \AA{} (Fig.~\ref{fig:s_uvra_mixture}e and Table~\ref{tab:uvra}). It gave worse DNA (Fig.~\ref{fig:s_uvra_mixture}f and Table~\ref{tab:uvra_bend}), showing that different models suit different use cases. However, even limiting to samples with intact DNA duplexes with DNA bends $10$--$40^\circ$ resulted in best RMSDs of 2.08 and 2.16 \AA{}.

\subsection{CryoEmu recovers MsbA state ensembles from a single class and a two-class mixture}\label{sec:single-steer}

\begin{figure*}[!b]
\centering
\includegraphics[width=\textwidth,keepaspectratio]{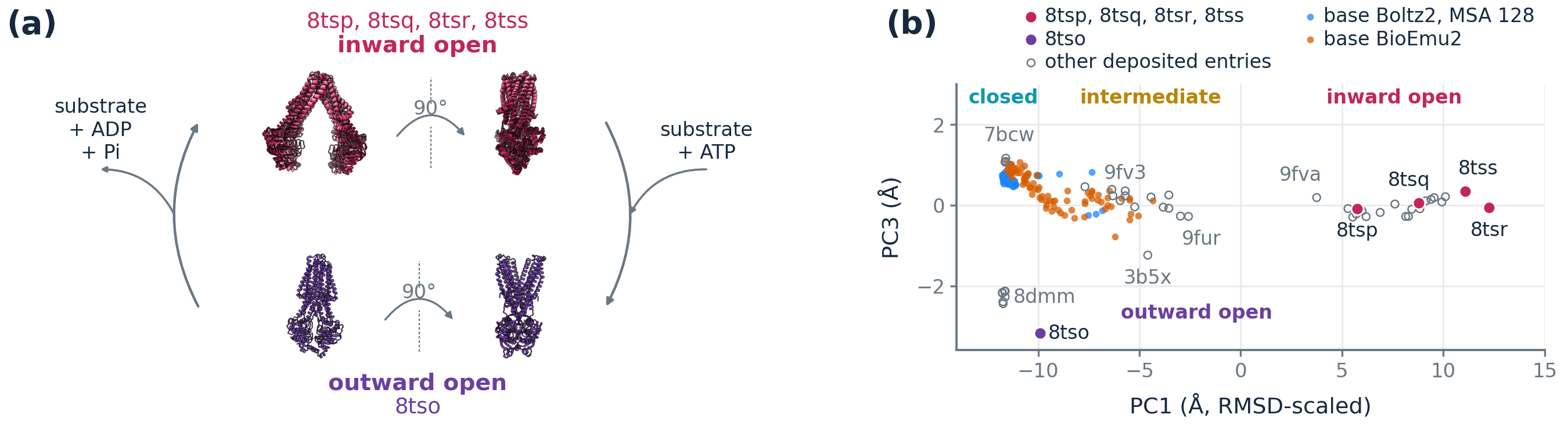}
\vspace{-9pt} %
\hyphenpenalty=10000 \exhyphenpenalty=10000 \emergencystretch=1.5em %
\caption{\textbf{MsbA deposited structures and base models.}
\textbf{(a)} Simplified transport cycle, showing each state from EMPIAR-12507 in two views $90^\circ$ apart with the four inward-open structures together.
\textbf{(b)} Deposited structures on PC1 (inward opening) and PC3 (outward opening), with the base model ensembles of Boltz2 with the MSA subsampled to 128 sequences and of BioEmu2. The five EMPIAR-12507 entries are filled and coloured by state, the other deposited entries open.
}
\label{fig:3_single}
\end{figure*}

{\hyphenpenalty=10000 \emergencystretch=1.5em %
MsbA is an ABC exporter that uses ATP to move lipid-like molecules out of cells, causing multi-drug resistance \cite{thomas2020abc}. Substrates bind in inward-open states, ATP binding closes the nucleotide-binding domains (NBDs) and gives outward-open states, releasing substrates, and hydrolysis resets the system (Fig.~\ref{fig:3_single}a). Principal component analysis (PCA) of over 40 deposited structures separates the two motions (Fig.~\ref{fig:3_single}b and Fig.~\ref{fig:s1_msba_mechanism}): PC1 is inward opening, a large movement of intracellular arms and NBDs, and PC3 is outward opening, a local rearrangement of the transmembrane helices opening a cavity between pairs of extracellular loops or `tips'. 

EMPIAR-12507 from MsbA incubated with ATP before freezing gave four reported inward-open sub-states, narrow (8tsp, 8tsq) and wide (8tss, 8tsr), and one outward-open state (8tso) \cite{zhang2024msba}.\par}

{\hyphenpenalty=10000 \emergencystretch=1.5em %
With no image data (Sec.~\ref{sec:methods-priors}), base Boltz2 with default settings sampled a single closed state (Fig.~\ref{fig:s3_priors_extra}a, Fig.~\ref{fig:s_chainswap}a and Table~\ref{tab:priors_a1}). Subsampling the MSA to 128 sequences with zero recycles \cite{delalamo2022} reached intermediates (Fig.~\ref{fig:3_single}b), but only for a few subsampled MSAs, and some samples reverted the native domain-swap, placing two helices with the NBD of their own subunit (Fig.~\ref{fig:s3_priors_extra}a, diamonds, and Fig.~\ref{fig:s_chainswap}b). 

Base BioEmu2 spanned intermediate states (Fig.~\ref{fig:3_single}b) in both structure prediction and MD modes. MSA subsampling, more samples, step scale or more diffusion steps did not widen this (Fig.~\ref{fig:s3_priors_extra}b-c; Table~\ref{tab:priors_a1}). Widest NBD separations were $35.5$ \AA{} for Boltz2 and $39.1$ \AA{} for BioEmu2, against $67.9$ and $76.9$ \AA{} for 8tsp and 8tsq, so neither model reached fully inward-open or outward-open states (Fig.~\ref{fig:3_single}b). \par}

We processed the MsbA dataset ourselves, following the corresponding publication \cite{zhang2024msba} (Sec.~\ref{sec:imageproc} and Fig.~\ref{fig:s2_processing}), and took two classes of one 3D classification (job 25) as single classes and a controlled mixture: an outward-open class of $92{,}232$ particles (class 1) and a narrow inward-open class of $211{,}952$ particles (class 2). The class 2 volume resembles 8tsq, but the class is expected to also contain 8tsp.

\begin{figure*}[!t]
\centering
\includegraphics[width=0.9\textwidth,keepaspectratio]{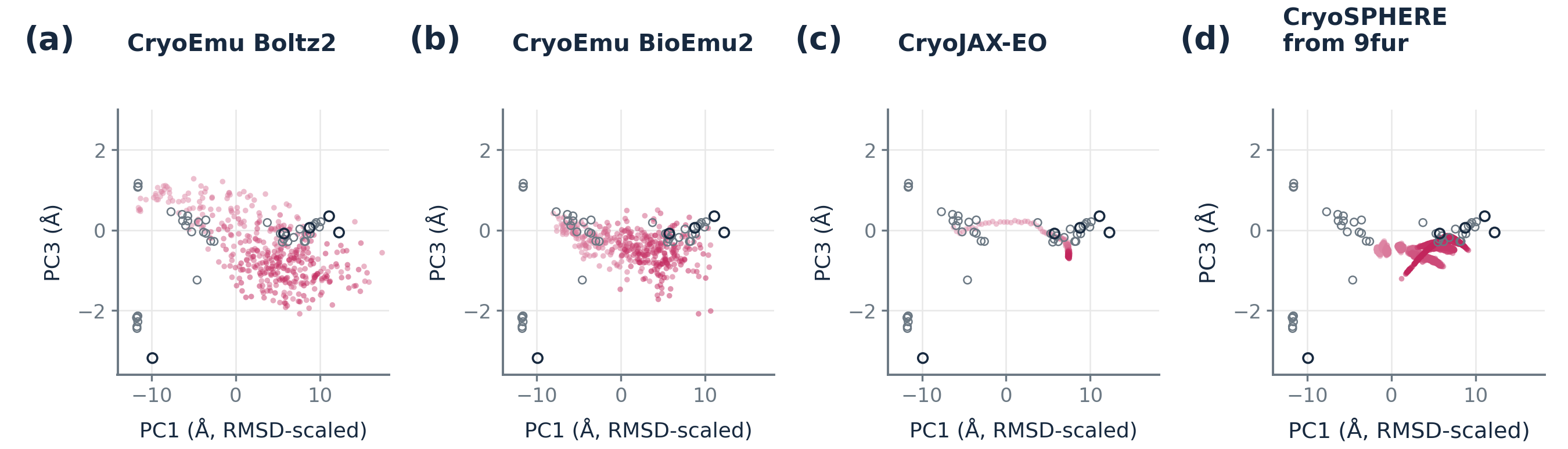}
\hyphenpenalty=10000 \exhyphenpenalty=10000 \emergencystretch=1.5em %
\caption{\textbf{MsbA runs on the narrow inward-open class.}
Class 2 by each method, all on the frame of Fig.~\ref{fig:3_single}b:
\textbf{(a)} Boltz2 CryoEmu, \textbf{(b)} BioEmu2 CryoEmu, \textbf{(c)} CryoJAX-EO and \textbf{(d)} CryoSPHERE from 9fur.
}
\label{fig:msba_single}
\end{figure*}

CryoEmu on class 2 opened the NBDs using both base models, Boltz2 subsampled and BioEmu2 (Fig.~\ref{fig:msba_single}a and b), giving many BioEmu2 samples within 4 \AA{} of either narrow inward-open reference (Table~\ref{tab:exp1_msba}). The CryoEmu-edited BioEmu2 trajectories followed the deposited structures on three PCs, while the edited Boltz2 trajectory initially rose along PC1 alone and adjusted course only at the end (Fig.~\ref{fig:s_single_pcs}a and b), with a tip opening bias here too.

\input{table2_msba}

CryoJAX-EO and CryoSPHERE could also reach the inward-open state, but depended more on their starting structures. CryoJAX-EO struggled to open more closed structures (taken from BioEmu2 and Boltz2), but succeeded from the intermediate from BioEmu2. The MD simulations in implicit solvent take the role of the generative model \cite{cryojaxEnsemble}, allowing it to follow a reasonable pathway and stay close to deposited structures like BioEmu2 CryoEmu, although with some TMD distortions at the end (Fig.~\ref{fig:msba_single}c). CryoSPHERE depended on its starting structure even more strongly: from the BioEmu2 intermediate it struggled to open, reaching a median $d_\text{NBD}$ of 41.0 \AA{} that did not improve over 700 epochs, although a few samples reached $d_\text{NBD}$ values between 8tsp and 8tsq. Starting from the more open 9fur (44.3 \AA{}) it reached a median of 69.3 \AA{} (Fig.~\ref{fig:msba_single}d) and from 9fva (62.8 \AA{}) the median was 71.3 \AA{}, covering both 8tsp and 8tsq.

On the outward-open class, all four methods captured the right conformation (Fig.~\ref{fig:s_outward_five} and Table~\ref{tab:exp1_msba}). CryoEmu-edited Boltz2 overshot the target after about 10 rounds, while the other methods were more robust; edited BioEmu2 overshot only after about 30 and came closer to 8tso, at 3.8 against 6.1 \AA{}. Thus, we focused on BioEmu2.

CryoEmu was capable of producing a meaningful ensemble for the inward open state, in contrast to CryoJAX-EO that has one or a few structures per run and CryoSPHERE whose output was highly dependent on starting structure (Table~\ref{tab:exp1_msba}). CryoEmu BioEmu2 and CryoSPHERE from 9fur covered wide intermediates, at $d_\text{NBD}$ 50--55 \AA{}, in addition to narrow inward-open states near 8tsp and 8tsq. CryoSPHERE showed these intermediates from 9fur but not from 9fva (Fig.~\ref{fig:s_cryosphere_inward}). CryoEmu and CryoSPHERE also revealed narrower intermediates from the outward-open particles, at $d_\text{NBD}$ of 35--47 \AA{}. This suggests more variability in the data, which CryoEmu can capture, supported by some CryoSPHERE runs.

\begin{figure*}[!tp]
\centering
\includegraphics[width=\textwidth,keepaspectratio]{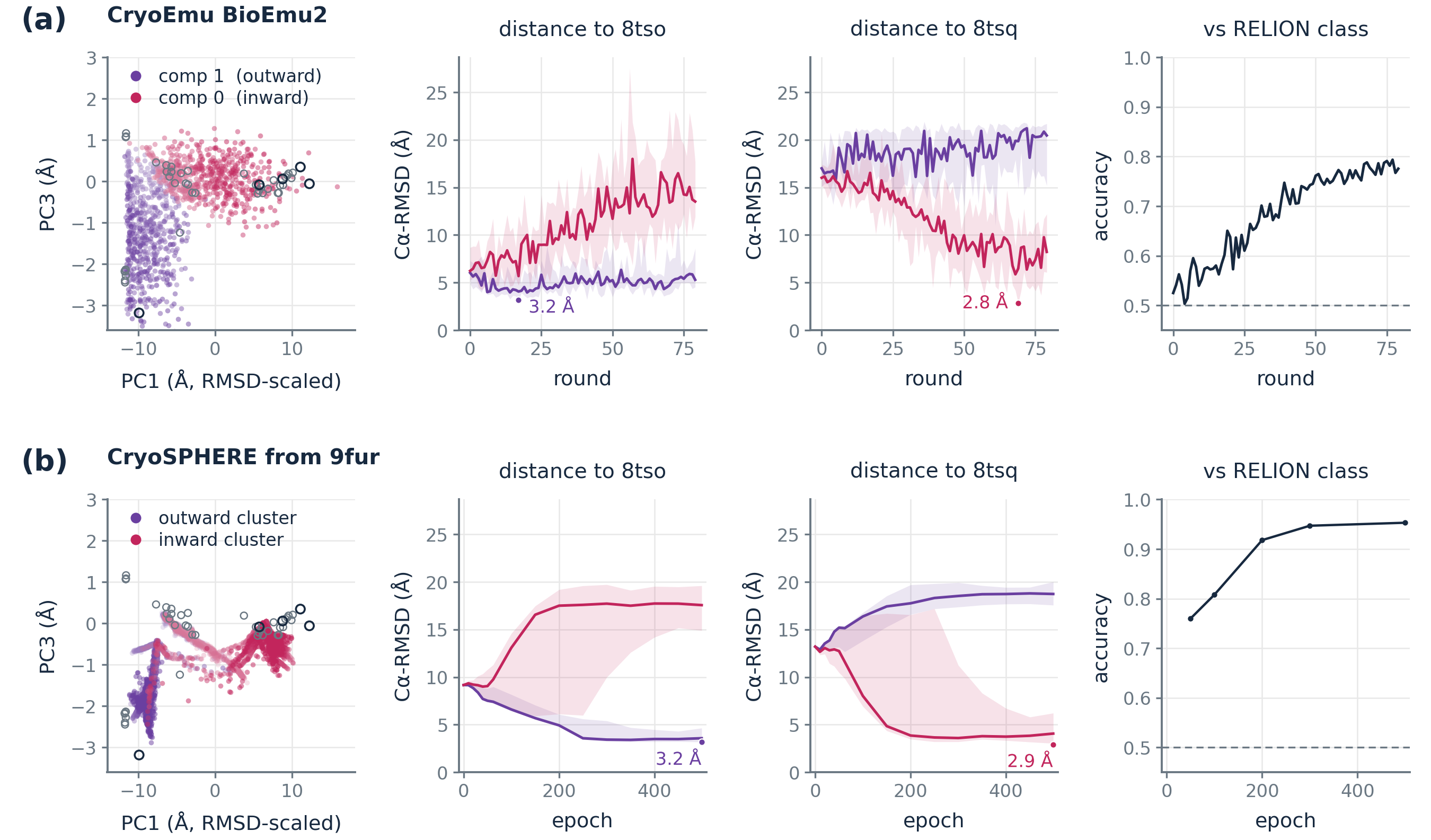}
\vspace{-9pt} %
\hyphenpenalty=10000 \exhyphenpenalty=10000 \emergencystretch=1.5em %
\caption{\textbf{MsbA runs on the 50:50 mixture of the two classes.}
\textbf{(a)} BioEmu2 CryoEmu with 2 components and \textbf{(b)} CryoSPHERE from 9fur. Each row shows samples in the PC1/PC3 frame, C$\alpha$ RMSD to 8tso and to 8tsq, and agreement with the RELION class assignments. Each RMSD line is the median over samples and the band their full range.
}
\label{fig:5_mixture}
\end{figure*}

{\hyphenpenalty=10000 \exhyphenpenalty=10000 \emergencystretch=1.5em %
On a 50:50 mixture of the two classes, two CryoEmu components separated them: one reached a median $d_\text{NBD}$ of 62.4 \AA{} and 5.4 \AA{} C$\alpha$ RMSD to 8tsp, and the other opened its tips instead, at 5.5 \AA{} to 8tso (Fig.~\ref{fig:5_mixture}a and Table~\ref{tab:exp1_msba}). The two CryoEmu components claimed particle images corresponding to the two conformations, with many of them agreeing with the RELION class assignments that the particles original came from, giving an accuracy 78\% (Table~\ref{tab:mixture_a6}). CryoSPHERE from 9fur also separated the classes, reaching inward-open and outward-open conformations within 100 epochs, with medians of 70.4 and 33.8 \AA{}. CryoSPHERE's latent space separation also agreed with the RELION classes, as shown by fitting Gaussian mixture models, reaching the same accuracy after 100 epochs and an accuracy of 95\% after 500 epochs (Fig.~\ref{fig:5_mixture}b and Fig.~\ref{fig:s_cryosphere_5050}). Both CryoEmu and CryoSPHERE again revealed the presence of narrower and wider intermediates with CryoEmu (Table~\ref{tab:exp1_msba}).

The variability revealed by CryoEmu and CryoSPHERE led us to run further RELION 3D classifications (Sec.~\ref{sec:imageproc}). RELION indeed gave several inward-open classes covering a range similar to the four deposited sub-conformations and a low-population narrow inward-open intermediate in line with CryoEmu results (Fig.~\ref{fig:s5_pca_maps_fits}).\par}

\begin{figure*}[!b]
\centering
\includegraphics[width=0.85\textwidth,keepaspectratio]{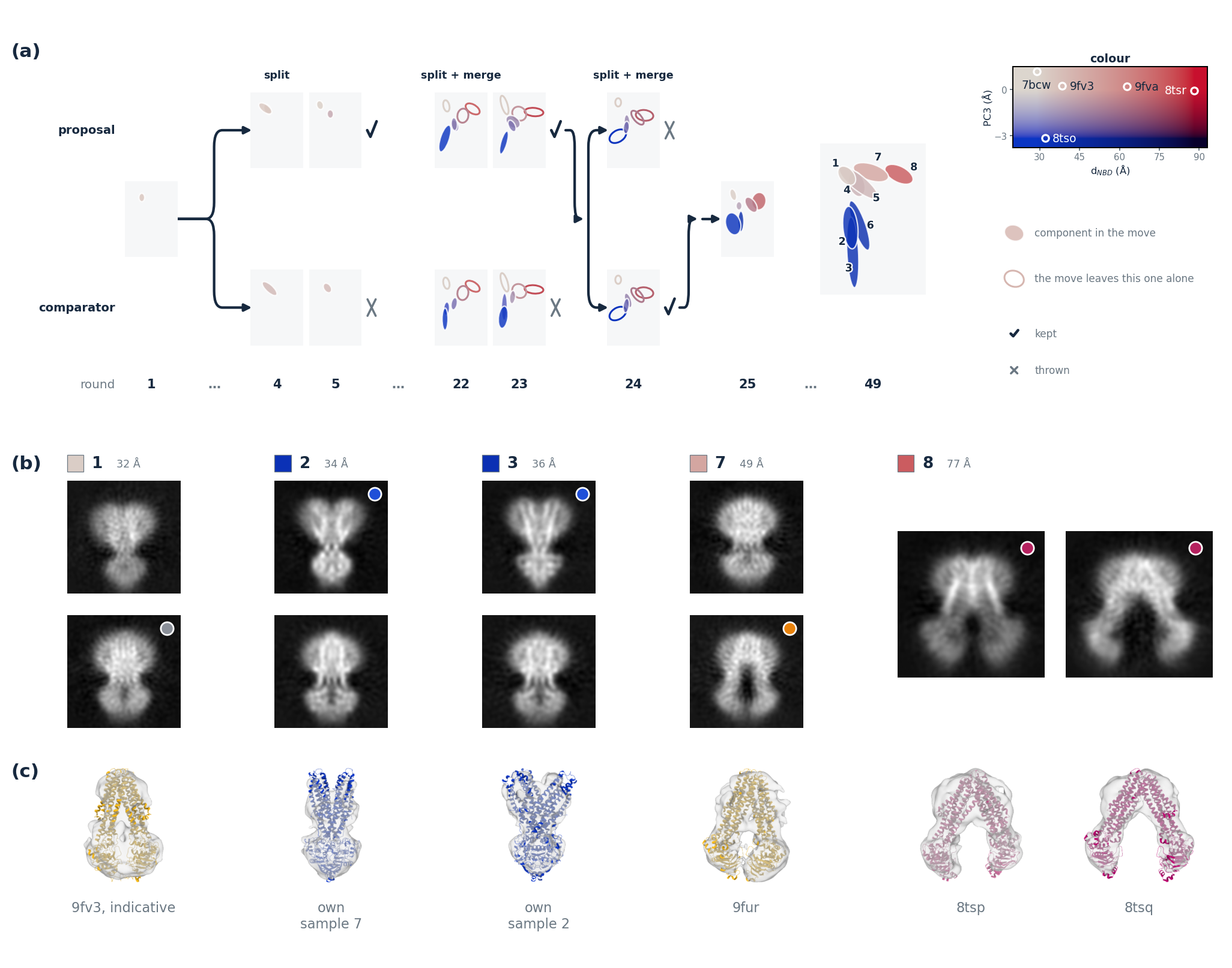}
\vspace{-18pt}%
\hyphenpenalty=10000 \exhyphenpenalty=10000 \emergencystretch=1.5em %
\caption{\textbf{SMEM on the J63 set: how a move is proposed, settled and judged, and what the components it leaves hold.}
\textbf{(a)} The move cycle. Each column is a round and each panel one mixture, drawn as schematic ovals in the PC1/PC3 plane, one per component and coloured on the two-ink $d_\text{NBD}$ and PC3 scale of the key. A move is settled by running a proposal against a comparator (Sec.~\ref{sec:cryoemu:smem}), and the arrow crossing the midline carries the arm that was kept into the next round. Round 49 is the mixture the run came away with, at $K = 8$, numbered as in Table~\ref{tab:smem_components}.
\textbf{(b)} Two of the fifty 2D class averages of representative round-49 components' particles, CryoSPARC's own, with the NBDs down. The chip and number above a column are the component's, with its median $d_\text{NBD}$ beside them. Component 8 holds most of the particles and takes a double-width column with its two averages side by side.
\textbf{(c)} An \textit{ab initio} volume of the same component with the best rigidly fitted structure inside it (Sec.~\ref{sec:metrics-volfit} and Table~\ref{tab:smem_validation}), named under its tile and coloured by state: blue outward-open, orange intermediate and crimson inward-open. Each tile is scaled to its own box, so the tiles carry no common scale. Component 8 shows both of its volumes, 8tsp and 8tsq.
A dot on a class average in (b) marks the view the volume below it is standing in and carries that model's colour. The two rows are made from the same particles, so a dot pairs two views of one set of them rather than one average with one volume; both of component 8's are dotted, two averages and two volumes being the same view at different extents of inward opening.
}
\label{fig:6_j63_ensemble}
\end{figure*}

\subsection{CryoEmu and SMEM find more states in unprocessed MsbA data}\label{sec:unprocessed-ensemble}

{\hyphenpenalty=10000 \exhyphenpenalty=10000 \emergencystretch=1.5em %
One issue with traditional image processing is that it leaves the number of classes a dataset needs, and how much motion each covers, uncertain \cite{lauzirika2025classes,vilas2022processing}. Common practice is to classify repeatedly with
different numbers of classes, masks, and regularisation settings, shifting the balance between local and global features and working hierarchically
\cite{SCHERES2016125,punjani2020nonuniform,kimanius2024blush}. Our CryoSPHERE, CryoEmu and RELION results
above all point to intermediates the authors of EMPIAR-12507 did not report, which we could capture with additional RELION classifications but only if we knew to run them.

Our solution to this problem in CryoEmu is split--merge expectation maximisation (SMEM; Sec~\ref{sec:cryoemu:smem}). We applied CryoEmu with SMEM to an essentially unprocessed set: $193{,}405$ particles of non-junk 2D classes from CryoSPARC job J63, after blob picking with no 3D classification
(see Fig.~\ref{fig:s2_processing}). Starting from a single component, every run grew to between five and eight
components, each split and merge being accepted or rejected by the held-out judge based on eq.~\eqref{eq:marg_lik_smem} with the prior on $K$, and the components
covered inward-open, intermediate and outward-open states (Fig.~\ref{fig:6_j63_ensemble}a, 
Fig.~\ref{fig:supp_smem} and Table~\ref{tab:smem_components}). Wide intermediates have $d_\text{NBD}$ 41.5--54.2 \AA{}, including and surpassing the widest deposited intermediate 9fur at 44.9 \AA{} and reaching into the gap to the narrowest inward-open state 9fva at 62.8 \AA{}.

We therefore used CryoEmu in a different mode to classify the particles. Instead of inferring structural components from a limited set of particles by optimising the pair representations, we held the pair representations fixed and fitted our structural components to the full set of $193{,}405$ particles in this dataset (see Sec.~\ref{sec:classify}). Applying this approach to a set of eight components from one of our runs gave us a new partitioning of the particles that could be verified by traditional image processing methods without requiring them to find the partitioning. Thus, we analysed the particles belonging to each structural component class with 2D classification and multi-class \textit{ab initio} 3D reconstruction in CryoSPARC, which supported a wide intermediate alongside the dominant inward-open and outward-open states (Fig.~\ref{fig:6_j63_ensemble}b-c and Fig.~\ref{fig:supp_smem}). 

The wide intermediate component indeed gave a wide intermediate volume where 9fur fit well in line with the component having $d_\text{NBD}$ values from $41.5$--$54.2$\,\AA{}, and the inward-open component gave volumes matching 8tsp and 8tsq ($\sim60$--$70$ thousand particles) with support from 2D classes also showing a range of inward opening. The volumes also supported several outward-open components ($\sim16$--$20$ thousand particles each, $\sim55$ thousand together), differing in NBD positioning, which were validated by map-model correlation and atom inclusion metrics in ChimeraX 
\cite{pettersen2021chimerax} (Fig.~\ref{fig:6_j63_ensemble}b-c, Fig.~\ref{fig:supp_smem} and Table~\ref{tab:smem_validation}). Narrower intermediates were less clear but were supported by the further RELION classifications above (Fig.~\ref{fig:s5_pca_maps_fits}).

Thus, SMEM allows sampling of different conformations present in the data in an automated manner, removing the need to set the number of components or classes in advance. It captured narrow and wide intermediates suggested by our previous experiments, which have been observed under other experimental conditions, but not in this dataset with MsbA solubilised in detergent micelles formed by DDM.
\par}

\section{Conclusion}\label{sec:conclusion}
{\hyphenpenalty=10000 \exhyphenpenalty=10000 \emergencystretch=1.5em %
CryoEmu fits a mixture of atomic ensembles directly to particle images, with no precomputed poses, no class labels and without a fixed number of mixture components. We implemented this approach for two generative base models: Boltz2 and BioEmu2. Our approach of learning mixtures in the pair representation space appears to have been highly successful in extracting information directly from experimental cryo-EM data to atomic-level structures. On UvrA, CryoEmu identified both key states, including one that is unreachable by the unguided base models, and outperformed Fold'Em in terms of TM scores across the board. On MsbA, CryoEmu again identified key states that weren't accessible to the unguided base models, facilitating conformational changes of 10s of \AA. CryoEmu appears to do better than CryoJAX-EO in the unknown pose setting and is competitive with several known-pose methods despite not using pose information itself. Using unprocessed particles, CryoEmu also hints at the existence of additional states of MsbA that are not revealed by the traditional density reconstruction pipeline that discards a large fraction of particles.

CryoEmu may have a future role to play in experiment-guided self-distillation, where generative models such as BioEmu2 are used to perform improved analysis of cryo-EM datasets, and the improved analysis is then fed back into the model as training data for a later generation.

Using a strong generative model prior, as we have in CryoEmu, also presents interesting questions. Traditional cryo-EM density reconstruction concerns itself greatly with the question of whether a given analysis is overfitting to noise \citep{scheres2012overfitting,henderson2013avoiding}, and to establishing a resolution at which findings can be cleanly attributed to signal in the data, for example, by using the Fourier shell correlation \citep{henderson2013avoiding}. When optimizing in the pair representation space of a generative model, in the absence of any likelihood signal whatsoever, the model will still produce a physically plausible atomic structure. Similarly, splitting cryo-EM data in half and applying CryoEmu separately with the two halves is likely to result in extremely highly correlated outputs, because of the strong bias of the base model. We therefore leave as an important open question how to quantify the contribution of the likelihood signal relative to the influence of the base model. We believe this will remain relevant as we move into a world where the best results are likely to come from combining cryo-EM data with strong generative models, as we have in this paper.
\par}

\section*{Acknowledgments}
{\hyphenpenalty=10000 \exhyphenpenalty=10000 \emergencystretch=2em %
The authors thank the Microsoft Research, UK Medical Research Council (UKRI MRC), Wellcome Trust, Cancer
Research UK and the Chris Banton Translation Fund for funding this project. Many thanks to Pilar Cossio,
Sonya Hanson and David Silva-S{\'a}nchez, Gabija Jurkevi\v{c}i\={u}t\.{e}, Iryna Zaporozhets and all
members of the Enchev and Microsoft Research AI for Science groups for invaluable discussions.

Thanks also to the Structure Biology Science Technical Platform (STP) and High Performance Computing team
at the Francis Crick Institute for all their support.\par}

\section*{Use of AI assistants}
{\hyphenpenalty=10000 \exhyphenpenalty=10000 \emergencystretch=2em %
The authors used Claude Code and Cowork to help develop the method and code, to launch jobs, analyse
results and prepare figures, including with ChimeraX and CryoSPARC, and organise the manuscript and
citations, Google Search (AI Mode, powered by Gemini) for missing literature discovery and citation
checks, and ChatGPT for help with proofreading.\par}

\bibliography{references}
\bibliographystyle{icml2025}

\newpage
\appendix
\onecolumn
\setcounter{table}{0}
\renewcommand{\thetable}{A\arabic{table}}
\input{appendix}

\end{document}

%% file: uvra_table2_foldem_wide_b512only_27dec.tex
\begin{table*}[t]
\centering\footnotesize\setlength{\tabcolsep}{13pt}%
\caption{UvrA--DNA: CryoEmu against Fold'EM. CryoEmu rows give the best sample for each conformation (lowest C$\alpha$ RMSD) over the rounds reported, with its TM-score; in brackets, the lowest RMSD among the samples with an intact duplex and a DNA bend of 10--40$^\circ$. Bend: median DNA bend over the samples with an intact duplex (counts in Table~\ref{tab:uvra_bend}). MolProb.: median MolProbity score over all samples from later rounds, before and after energy minimisation. Fold'EM includes minimisation. Particles: single class, the images drawn with the distinct particles among them in brackets (a particle can be drawn twice); mixtures, distinct particles used (per conformation). The abasic site is N unless a row says full A. Base models are run without image data (24 samples); experimental rows are deposited models, with the particles of each reconstruction \cite{nirwal2025uvra}. A dash marks an unreported value, best values are bold.}\label{tab:uvra}
\resizebox{\textwidth}{!}{%
\begin{tabular}{llcccccc}
\toprule
Method & Particles & \multicolumn{2}{c}{Best RMSD (\AA) $\downarrow$, all and filtered} & TM $\uparrow$ & Bend ($^\circ$) & \multicolumn{2}{c}{MolProb. $\downarrow$} \\
\cmidrule(lr){3-4}\cmidrule(lr){7-8}
 & & 9GXQ & 9GXR & 9GXQ / 9GXR & median & raw & relaxed \\
\midrule
\multicolumn{8}{l}{\emph{Experimental structures}} \\
9GXP & \phantom{0}41,406 & 9.31 & 7.23 & 0.677 / 0.831 & 1.7 & 1.51 & -- \\
9GXQ & 197,058 & 0.00 & 5.59 & 1.000 / 0.822 & 23.2 & 1.72 & -- \\
9GXR & 195,233 & 5.59 & 0.00 & 0.801 / 1.000 & 17.2 & 1.91 & -- \\
\midrule
\multicolumn{8}{l}{\emph{Base models}} \\
Boltz2, full A & 0 & 4.64 & 1.44 & 0.869 / 0.985 & 7.3 & 1.76 & 1.17 \\
Boltz2, abasic N & 0 & 5.09 & 1.46 & 0.847 / 0.984 & 13.9 & 1.75 & 1.16 \\
BioEmu2, abasic N, structure mode & 0 & 4.07 & 1.83 & 0.895 / 0.976 & 34.9 & 1.48 & 1.08 \\
Protenix v1.0.4 & 0 & 5.96 & 2.01 & 0.734 / 0.886 & straight & -- & -- \\
\midrule
\multicolumn{8}{l}{\emph{Single class, 9GXQ}} \\
Fold'EM, 9GXQ & 5,000 & 2.87 (--) & -- & 0.857 / \makebox[1.6em]{--} & bent & -- & 1.22 \\
CryoEmu, Boltz2, full A, 9GXQ & 3,840 (3,812 unique) & \textbf{1.96 (1.96)} & 4.29 (4.72) & \textbf{0.973} / 0.883 & 20.9 & 1.90 & \textbf{1.20} \\
\midrule
\multicolumn{8}{l}{\emph{Single class, 9GXR}} \\
Fold'EM, 9GXR & 5,000 & -- & \textbf{1.54 (--)} & \makebox[1.6em]{--} / 0.898 & bent & -- & \textbf{1.11} \\
CryoEmu, Boltz2, full A, 9GXR & 3,840 (3,808 unique) & 4.25 (4.25) & 1.68 (1.68) & 0.889 / \textbf{0.979} & 16.9 & 1.85 & 1.12 \\
\midrule
\multicolumn{8}{l}{\emph{50:50 mixture}} \\
Fold'EM & 10,000 / 10,000 & 3.72 (--) & \textbf{1.66 (--)} & 0.836 / 0.896 & bent & -- & 1.32 / 1.38 \\
CryoEmu, \settowidth{\dimen0}{BioEmu2, }\makebox[\dimen0][l]{Boltz2, }K=2, abasic N, comp 1 & 5,041 / 5,005 & 1.57 (1.57) & 3.24 (3.28) & 0.983 / 0.929 & 17.6 & 1.80 & 1.18 \\
CryoEmu, \settowidth{\dimen0}{BioEmu2, }\makebox[\dimen0][l]{Boltz2, }K=2, abasic N, comp 0 & 5,041 / 5,005 & 3.67 (3.67) & 2.14 (2.14) & 0.913 / 0.968 & 19.1 & 2.08 & 1.34 \\
CryoEmu, BioEmu2, K=1, abasic N & 5,073 / 5,125 & \textbf{1.43 (2.08)} & 2.08 (2.16) & \textbf{0.985} / \textbf{0.970} & 31.4 & 1.53 & \textbf{1.13} \\
\bottomrule
\end{tabular}}
\end{table*}

%% file: table2_msba.tex
\providecommand{\cellbold}[1]{\setbox0\hbox{#1}\makebox[\wd0][r]{\textbf{#1}}}
\begin{table*}[!tp]
\centering\footnotesize\setlength{\tabcolsep}{3pt}
\caption{MsbA runs on each single class, split by whether the method estimates the poses or is given them, and on the 50:50 mixture of the two classes. CryoEmu rows pool rounds 20--29, 80 samples; their MolProb.\ is the median over the 80, raw and after energy minimisation. RMSD (\AA): the best structure of the set to each reference, set mean in brackets. $d_{\mathrm{NBD}}$ (\AA): the mean (min, max); 8tsp 67.9, 8tsq 76.9, 8tso 32.0. Of the structures within $4$~\AA{} of either inward reference, the 8tsp and 8tsq columns give the percentage closer to each; `either' is the percentage of the whole set within $4$~\AA{} of one of them, and the outward block gives the same against 8tso. Particles: for CryoEmu the distinct particles drawn, for the others the dataset size $\times$ epochs. Arrows mark the better direction; bold, the best among methods that estimate poses. The mixture block has $92{,}232$ particles per class and its own statistics: $d_{\mathrm{NBD}}$ is the mean and the other columns the median, over the $n$ structures of a row, with the minimum--maximum (CryoSPHERE) or 10th--90th percentile range (CryoEmu) in brackets. CryoSPHERE is the run started from 9fur, decoded at its last epoch, 499 of 500, its clusters taken from a two-component Gaussian mixture on the latents; CryoEmu is BioEmu2 with two components, rounds 70--79 pooled.}\label{tab:exp1_msba}
\resizebox{\textwidth}{!}{%
\begin{tabular}{lrrrrrrrrrrr}
\toprule
\textbf{Single-class inward open (8tsp, 8tsq)} & \multicolumn{2}{c}{MolProb. $\downarrow$} & \multicolumn{1}{c}{$d_{\mathrm{NBD}}$} & \multicolumn{3}{c}{RMSD, best (mean), to $\downarrow$} & \multicolumn{2}{c}{\% closer to $\uparrow$} & \multicolumn{1}{c}{\% $<$4 \AA} &   &   \\ \cmidrule(lr){2-3}\cmidrule(lr){4-4}\cmidrule(lr){5-7}\cmidrule(lr){8-9}\cmidrule(lr){10-10}
 & raw & minim. & mean (range) & 8tsp & 8tsq & mean & 8tsp & 8tsq & either & Particles & Time (h) $\downarrow$ \\
\midrule
\multicolumn{11}{l}{\textit{Unknown pose}} \\
CryoJAX-EO, pose search & -- & 1.30 & 72.1 (72.1, 72.1) & 3.2 (3.2) & 3.6 (3.6) & 3.4 (3.4) & 100 & 0 & 100 & 211,952 $\times$ 1.4 & 63.5 \\
CryoEmu Boltz2 & 1.67 & 0.65 & 63.5 (41.2, 97.9) & 4.5 (7.1) & 4.2 (8.4) & 4.4 (7.8) & 0 & 0 & 0 & 3,817 & \cellbold{0.5} \\
CryoEmu BioEmu2 & 2.55 & \cellbold{0.53} & 62.0 (48.3, 81.3) & \cellbold{2.9 (4.8)} & \cellbold{3.1 (7.0)} & \cellbold{3.0 (5.9)} & 88 & 12 & 41 & 3,943 & \cellbold{0.5} \\
\cmidrule{1-11}
\multicolumn{11}{l}{\textit{Known pose}} \\
CryoJAX-EO, known poses & -- & 1.14 & 73.3 (73.3, 73.3) & 3.1 (3.1) & 2.8 (2.8) & 3.0 (3.0) & 0 & 100 & 100 & 211,952 $\times$ 11.8 & 13.3 \\
CryoSPHERE, intermediate start & N/A (C$\alpha$) & -- & 41.0 (31.6, 61.3) & 7.9 (12.4) & 10.7 (15.2) & 9.3 (13.8) & 0 & 0 & 0 & 211,952 $\times$ 300 & 12.8 \\
CryoSPHERE, 9fva start & N/A (C$\alpha$) & -- & 71.3 (63.7, 76.5) & 2.0 (2.8) & 2.4 (3.3) & 2.2 (3.0) & 54 & 46 & 100 & 211,952 $\times$ 300 & 12.5 \\
CryoSPHERE, 9fur start & N/A (C$\alpha$) & -- & 69.3 (49.8, 80.0) & 2.5 (4.3) & 3.3 (5.1) & 2.9 (4.7) & 79 & 21 & 57 & 211,952 $\times$ 300 & 12.7 \\
\midrule
\textbf{Single-class outward open (8tso)} & \multicolumn{2}{c}{MolProb. $\downarrow$} & \multicolumn{1}{c}{$d_{\mathrm{NBD}}$} & \multicolumn{2}{c}{RMSD best (mean) $\downarrow$} & \multicolumn{3}{c}{tip diff. from 8tso $|{\downarrow}|$} & \multicolumn{1}{c}{\% $<$4 \AA} &   &   \\ \cmidrule(lr){2-3}\cmidrule(lr){4-4}\cmidrule(lr){5-6}\cmidrule(lr){7-9}\cmidrule(lr){10-10}
 & raw & minim. & mean (range) & \multicolumn{2}{c}{8tso} & $\Delta t_1$ & $\Delta t_2$ & $\Delta t_3$ & 8tso & Particles & Time (h) $\downarrow$ \\
\midrule
\multicolumn{11}{l}{\textit{Unknown pose}} \\
CryoJAX-EO, pose search & -- & 1.34 & 34.1 (34.1, 34.1) & \multicolumn{2}{c}{4.8 (4.8)} & $-$9.6 & $-$9.6 & $-$18.3 & 0 & 146,718 $\times$ 2.0 & 64.0 \\
CryoEmu Boltz2 & 1.91 & 0.72 & 34.3 (30.4, 47.0) & \multicolumn{2}{c}{4.9 (6.0)} & $+$2.1 & $+$11.4 & $+$4.3 & 0 & 3,783 & \cellbold{0.5} \\
CryoEmu BioEmu2 & 1.82 & \cellbold{0.52} & 35.7 (29.8, 46.4) & \multicolumn{2}{c}{\cellbold{2.7 (4.6)}} & \cellbold{$-$0.3} & \cellbold{$-$1.8} & \cellbold{$-$1.9} & 48 & 3,909 & \cellbold{0.5} \\
\cmidrule{1-11}
\multicolumn{11}{l}{\textit{Known pose}} \\
CryoJAX-EO, known poses & -- & 1.34 & 32.2 (32.2, 32.2) & \multicolumn{2}{c}{2.0 (2.0)} & $+$3.9 & $+$1.7 & $+$2.4 & 100 & 146,718 $\times$ 17.0 & 2.0 \\
CryoSPHERE, intermediate start & N/A (C$\alpha$) & -- & 33.6 (27.3, 41.4) & \multicolumn{2}{c}{2.5 (3.2)} & $+$2.2 & $-$1.3 & $-$5.8 & 90 & 92,232 $\times$ 500 & 12.0 \\
CryoSPHERE, 9fur start & N/A (C$\alpha$) & -- & 33.3 (30.6, 38.4) & \multicolumn{2}{c}{3.5 (4.1)} & 0.0 & $-$3.6 & $-$6.2 & 64 & 92,232 $\times$ 300 & 6.3 \\
\midrule
\textbf{50:50 mixture} &   &   & \multicolumn{1}{c}{$d_{\mathrm{NBD}}$} & \multicolumn{3}{c}{Tip distances (\AA)} & \multicolumn{3}{c}{C$\alpha$ RMSD (\AA) to $\downarrow$} &   &   \\ \cmidrule(lr){4-4}\cmidrule(lr){5-7}\cmidrule(lr){8-10}
 &   & $n$ & mean (range) & $t_1$ & $t_2$ & $t_3$ & 8tso & 8tsp & 8tsq & Particles & Time (h) $\downarrow$ \\
\midrule
CryoSPHERE, inward-open-like cluster &   & 474 & 70.4 (37.8--79.6) & 24.6 (19.3--50.9) & 34.8 (32.2--49.7) & 24.0 (20.7--43.1) & 17.6 (5.3--20.8) & 3.2 (2.5--13.7) & 4.1 (2.9--16.7) & 184,464 $\times$ 500 & 15.4 \\
CryoSPHERE, outward-open-like cluster &   & 526 & 33.8 (26.6--38.4) & 31.8 (25.1--41.7) & 44.3 (39.1--51.8) & 39.2 (33.0--47.2) & 3.6 (3.2--5.9) & 15.7 (12.9--18.5) & 18.7 (16.0--21.5) & 184,464 $\times$ 500 & 15.4 \\
CryoEmu BioEmu2, component 0 &   & 80 & 62.4 (53.4--73.8) & 24.8 (21.0--30.2) & 32.5 (29.6--35.2) & 21.9 (19.0--26.6) & 14.5 (11.3--19.9) & 5.4 (3.8--7.7) & 7.6 (4.8--10.1) & 9,963 & 9.4 \\
CryoEmu BioEmu2, component 1 &   & 80 & 33.2 (30.1--40.0) & 31.1 (23.1--41.5) & 49.0 (41.1--59.2) & 44.1 (34.0--57.9) & 5.5 (4.5--6.9) & 17.9 (13.4--18.6) & 20.7 (16.4--21.4) & 9,963 & 9.4 \\
\bottomrule
\end{tabular}}
\end{table*}

%% file: appendix.tex
\raggedbottom  %

\section{Image likelihood}\label{sec:like}

This section defines the likelihood $p(Y_i \mid x)$ of one particle image $Y_i$ given one atomic structure
$x$, Eq.~\eqref{eq:marginalized_lik}. The forward model and the marginalisation follow CryoLike
\cite{cryolike}. We add an all-atom density with a physical weight on each atom, and we differentiate the
result with respect to the atomic coordinates.

\subsection{Image formation}\label{sec:like1-formation}

A structure $x$ consists of $N$ atoms, each with an element and a position $\rr_a$. Its density is a sum of
isotropic Gaussians, one per atom,
\begin{equation}
V(\rr; x) = \sum_{a=1}^{N} \frac{w_a}{(2\pi s_a^2)^{3/2}}
            \exp\!\left(-\frac{\lVert \rr-\rr_a\rVert^2}{2s_a^2}\right),
\label{eq:density}
\end{equation}
where the centre $\rr_a$, the width $s_a$ and the weight $w_a$ are all read from $x$: $s_a$ is the van der
Waals radius of the atom's element \cite{Bondi_1964} and $w_a$ is its number of electrons. The atoms of
proteins, nucleic acids and metal ions are included, together with ligands made only of C, N, O, S, H and P.

By the projection--slice theorem, the image of $V$ seen from a viewing direction $m$ is a central slice of
its Fourier transform, which is available in closed form. On a polar grid of the slice, with radial
frequencies $k_v$ and in-plane angles $\theta_w$, the template is
\begin{equation}
T_m(k_v,\theta_w) = \sum_{a=1}^{N} g_{v,a}\,
   \exp\!\left(-2\pi\mathrm{i}\, k_v\, \uu_{m,w}\!\cdot\!\rr_a\right) - b\,S(k_v,\theta_w),
\qquad
g_{v,a} = \frac{w_a}{(2\pi)^{3/2} s_a^{3} N}\,\exp\!\left(-2\pi^2 s_a^2 k_v^2\right),
\label{eq:template}
\end{equation}
where $\uu_{m,w}$ is the unit vector of the grid point in three dimensions and lengths are in units of half
the box. The amplitude $g_{v,a}$ carries the normalisation of CryoLike, which puts structures with different
numbers of atoms on a common scale. $S$ is the transform of a constant over the box and
$b=\sum_a [(2\pi)^{3/2} s_a^{3} N]^{-1}$; subtracting $b\,S$ removes the mean of the template.

The microscope enters through the standard contrast transfer function with astigmatism
\cite{rohou2015ctffind4},
\begin{equation}
\CTF(k,\theta) = -\sqrt{1-A^2}\,\sin\gamma + A\cos\gamma,
\qquad
\gamma(k,\theta) = -\pi\lambda k^2\,\Delta f(\theta) + \tfrac{\pi}{2} C_s \lambda^3 k^4 - \phi,
\label{eq:ctf}
\end{equation}
with electron wavelength $\lambda$, spherical aberration $C_s$, amplitude contrast $A$, phase shift $\phi$
and defocus $\Delta f(\theta)=\Delta f_0+\Delta f_1\cos 2(\theta-\theta_0)$. An image is modelled as
\begin{equation}
Y_i = \nu\,\CTF_i\,T_m + c\,S + \varepsilon,
\qquad \varepsilon \sim \Ncal(0,\sigma_\varepsilon^{2})\ \text{independently at each grid point},
\label{eq:forward}
\end{equation}
with unknown amplitude $\nu$, offset $c$ and noise variance $\sigma_\varepsilon^{2}$, and with the template
rotated in the plane by an angle $\theta_w$ and shifted by a displacement $d$, both also unknown.

\subsection{Marginalised likelihood}\label{sec:like2-marginalised}

All unknowns of Eq.~\eqref{eq:forward} are integrated out for every image and every structure, each time
the likelihood is evaluated. Let $\langle\cdot,\cdot\rangle$ be the inner product on the polar grid with its
quadrature weights, $X=\CTF_i\,T_m$ after the rotation and shift, and write $I_{xy}=\langle X,Y_i\rangle$ and
likewise for the other pairs of $X$, $Y_i$ and $S$. The amplitude and the offset enter linearly, so they
integrate analytically, leaving
\begin{equation}
A = I_{xx}I_{ss}-\lvert I_{sx}\rvert^2, \qquad
B = I_{xy}I_{ss}-\mathrm{Re}\big(I_{sx}^*I_{sy}\big), \qquad
D = I_{yy}I_{ss}-\lvert I_{sy}\rvert^2 - \frac{B^2}{A},
\label{eq:gram_determinants}
\end{equation}
where $D$ is the residual of the two-parameter least-squares fit. Integrating the noise variance against a
scale-invariant prior then gives, for one image, viewing direction, displacement and in-plane angle,
\begin{equation}
\ell_{imdw} = -\,p\,\log D \;-\; \tfrac12\log A \;+\; \text{const},
\label{eq:ellsmdw}
\end{equation}
with $p = L^2/2 - 2$ for an image of $L^2$ pixels. The pose $\psi$ of Eq.~\eqref{eq:marginalized_lik} is the
triple $(m,d,w)$, and the integral over it is a sum over the three grids,
\begin{equation}
\log p(Y_i\mid x) \;=\; \logsumexp_{m,d,w}\big(\ell_{imdw} + \log \omega_m\big),
\label{eq:posemarg}
\end{equation}
where $\omega_m$ holds the quadrature weight of the viewing direction and the uniform priors over
displacements and in-plane angles. Every step is differentiable in the atom positions, so
$\nabla_x \log p(Y_i \mid x)$ is obtained by backpropagation.

\section{The CryoEmu algorithm}\label{sec:methods}

This section gives the algorithms behind Sec.~\ref{sec:cryoemu}, in the same order: one component
(Alg.~\ref{alg:onecomp}), a known number of components (Alg.~\ref{alg:kcomp}) and an unknown number
(Alg.~\ref{alg:emsmem}). Algorithms~\ref{alg:onecomp} and~\ref{alg:kcomp} are written line for line in
parallel so that their differences can be read across. Approaches that we tried and did not adopt are kept
apart, in Appendix~\ref{sec:alternatives}.

\subsection{One component}\label{sec:onecomp}

Boltz2 \cite{boltz2} and BioEmu2 \cite{gastegger2026bioemu2} each consist of a sequence trunk, which outputs
a pair representation $z_\text{trunk}$, and a diffusion structure module with denoiser $D_\theta$, which
samples structures given a pair representation. As in IT-Opt \cite{maddipatla2026} and EmbedOpt
\cite{embedopt2026}, we leave the network weights fixed and optimise the pair representation $z$ that is
passed to the structure module, starting from $z^{(0)}=z_\text{trunk}$. We use each model's sampler
unchanged, with $30$ diffusion steps.

Our learning algorithm for $z^\text{MAP}$ proceeds in rounds, indexed by $q$.
At step $q$, we optimize $z^{(q)}$ to minimize the loss
\begin{equation}\label{eq:denoiser_homogeneous}
    \ell(z) =  -\log p(z \mid z_\text{trunk}) - \mathbb{E}_{\sigma \sim p_\text{edit}(\sigma),\varepsilon \sim N(0,I)}\left[ \sum_{i=1}^n \log \mathbb{E}_{p_\theta(x\mid z^{(q-1)})} \left[p(Y_i \mid D_\theta(x + \sigma \varepsilon; \sigma, z))\right] \right],
\end{equation}
where the innermost expectation uses a full diffusion rollout with the previous iteration's pair representation $z^{(q-1)}$ and is approximated with a Monte Carlo sum.
We optimize $z$ using plain stochastic gradient descent (SGD) \citep{robbins1951stochastic}.

To achieve this concretely, first, $J$ structures $x^{(q,j)}$ are sampled from $p_\theta(x \mid z^{(q-1)})$ by a full
diffusion rollout. Second, $z$ is updated. The samples are not differentiable functions of $z$, so each is
noised to a fixed level $\sigma$ and denoised once under the pair representation being optimised,
\begin{equation}
\hat x^{(q,j)}(z) = D_\theta\big(x^{(q,j)} + \sigma\varepsilon_{j};\ \sigma,\ z\big),
\qquad \varepsilon_{j}\sim\Ncal(0,I),
\label{eq:redenoise}
\end{equation}
and the loss of Eq.~\eqref{eq:denoiser_homogeneous} is evaluated on a batch of $n_M$ images,
\begin{equation}
\ell(z) = -\frac{1}{n_M}\sum_{i=1}^{n_M} \log \frac{1}{J}\sum_{j=1}^{J} p\big(Y_i \mid \hat x^{(q,j)}(z)\big)
          \;+\; \frac{1}{2\sigma_z^{2}}\big\lVert z - z_\text{trunk}\big\rVert^{2}.
\label{eq:editobj}
\end{equation}
The first term is a log-sum-exp over the samples of the image log-likelihoods of
Eq.~\eqref{eq:posemarg}, so an image is explained by the samples that fit it best and the samples are free
to explain different images. The second term is the Gaussian prior $-\log p(z \mid z_\text{trunk})$ of width
$\sigma_z$, as in IT-Opt. The loss is backpropagated through the likelihood and the denoiser, and $z$ takes
one step of SGD,
\begin{equation}
z^{(q)} = z^{(q-1)} - \eta\,\nabla_{z}\,\ell\big(z^{(q-1)}\big).
\label{eq:editstep}
\end{equation}
The distribution $p_\text{edit}(\sigma)$ of Eq.~\eqref{eq:denoiser_homogeneous} is the single value
$\sigma$. Because the data term is a mean over the batch where Eq.~\eqref{eq:z_map} has a sum over all
images, $\sigma_z$ corresponds to a prior of width $\sigma_z/\sqrt{n_M}$ on the summed objective.

\begin{algorithm}[H]
\footnotesize
\caption{CryoEmu with one component}
\label{alg:onecomp}
\begin{algorithmic}[1]
\Require $z_\text{trunk}$; images $Y_{1:n}$; rounds $Q$; samples $J$; noise level $\sigma$; batch size
         $n_M$; step size $\eta$; prior width $\sigma_z$
\Ensure  pair representation $z$ and structures $\{x^{(Q,j)}\}$
\State $z^{(0)} \gets z_\text{trunk}$
\For{$q = 1,\dots,Q$}
  \State $x^{(q,j)} \sim p_\theta\big(x \mid z^{(q-1)}\big)$, \quad $j = 1,\dots,J$
       \Comment{full diffusion rollout}
  \State draw $n_M$ images
  \State $\hat x^{(q,j)}(z) \gets D_\theta\big(x^{(q,j)} + \sigma\varepsilon_{j};\ \sigma,\ z\big)$
       \Comment{noise, denoise once}
  \State $L_{i}(z) \gets \logsumexp_{j}\log p\big(Y_i \mid \hat x^{(q,j)}(z)\big) - \log J$
       \Comment{marginalise over samples}
  \State $\ell(z) \gets -\tfrac{1}{n_M}\sum_i L_i(z) + \tfrac{1}{2\sigma_z^2}\lVert z - z_\text{trunk}\rVert^2$
  \State $z^{(q)} \gets z^{(q-1)} - \eta\,\nabla_{z}\,\ell\big(z^{(q-1)}\big)$
       \Comment{backpropagate, one SGD step}
\EndFor
\State \Return $z^{(Q)}$, $\{x^{(Q,j)}\}$
\end{algorithmic}
\end{algorithm}

\subsection{$K$ components, $K$ known}\label{sec:kcomp}

With $K$ components (Sec.~\ref{sec:cryoemu:heterogeneous}) each component $k$ has its own pair
representation $z_k$, started at $z_\text{trunk}$, and its own $J$ samples $x_k^{(q,j)}$. Sampling and
denoising are as above, per component. The likelihood of an image is marginalised first over the samples
of each component and then over the components,
\begin{equation}
L_{ik}(z_k) = \log \frac{1}{J}\sum_{j=1}^{J} p\big(Y_i \mid \hat x_k^{(q,j)}(z_k)\big),
\qquad
\ell(z_{1:K}) = -\frac{1}{n_M}\sum_{i=1}^{n_M} \logsumexp_{k}\big(\log\pi_k + L_{ik}(z_k)\big)
          \;+\; \sum_{k=1}^{K}\frac{\lVert z_k - z_\text{trunk}\rVert^{2}}{2\sigma_z^{2}},
\label{eq:mixll}
\end{equation}
which is the objective of Eq.~\eqref{eq:z_map_hetero} on the denoised samples, with one batch of images
shared by all components. The weights $\pi_{1:K}$ take no gradient step. Each round has a weight fit and
then an edit step: the weights are first set to those that maximise the mixture likelihood of the images
scored against the sampled structures $x_k^{(q,j)}$, and are then held fixed. The loss is
backpropagated and every $z_k$ takes the step of Eq.~\eqref{eq:editstep}. Through the log-sum-exp over
components, each $z_k$ is moved by the images that its component explains.

\begin{algorithm}[H]
\footnotesize
\caption{CryoEmu with $K$ components}
\label{alg:kcomp}
\begin{algorithmic}[1]
\Require as Alg.~\ref{alg:onecomp}, plus the number of components $K$
\Ensure  pair representations $z_{1:K}$ and structures $\{x_k^{(Q,j)}\}$
\State $z_k^{(0)} \gets z_\text{trunk}$, \quad $k = 1,\dots,K$
\For{$q = 1,\dots,Q$}
  \State $x_k^{(q,j)} \sim p_\theta\big(x \mid z_k^{(q-1)}\big)$, \quad $j = 1,\dots,J$, \quad $k = 1,\dots,K$
       \Comment{full diffusion rollout}
  \State $\pi_{1:K} \gets$ the weights that best explain the images scored against $x_k^{(q,j)}$
       \Comment{weight fit}
  \State draw $n_M$ images, shared by all components
  \State $\hat x_k^{(q,j)}(z_k) \gets D_\theta\big(x_k^{(q,j)} + \sigma\varepsilon_{k,j};\ \sigma,\ z_k\big)$
       \Comment{noise, denoise once}
  \State $L_{ik}(z_k) \gets \logsumexp_{j}\log p\big(Y_i \mid \hat x_k^{(q,j)}(z_k)\big) - \log J$
       \Comment{marginalise over samples}
  \State $\ell(z_{1:K}) \gets -\tfrac{1}{n_M}\sum_i \logsumexp_k\big(\log\pi_k + L_{ik}(z_k)\big)
         + \sum_k \tfrac{1}{2\sigma_z^2}\lVert z_k - z_\text{trunk}\rVert^2$
       \Comment{and over components}
  \State $z_k^{(q)} \gets z_k^{(q-1)} - \eta\,\nabla_{z_k}\,\ell\big(z_{1:K}^{(q-1)}\big)$, \quad $k = 1,\dots,K$
       \Comment{backpropagate, one SGD step}
\EndFor
\State \Return $z_{1:K}^{(Q)}$, $\{x_k^{(Q,j)}\}$
\end{algorithmic}
\end{algorithm}

\subsection{Classification: assigning particles to components.}\label{sec:classify}The same quantities classify particles.
The probability that image $i$ belongs to component $k$ is
\begin{equation}
r_{ik} = \softmax_{k}\big(\log\pi_k + L_{ik}\big),
\label{eq:resp}
\end{equation}
with $L_{ik}$ of Eq.~\eqref{eq:mixll} evaluated on the sampled structures $x_k^{(q,j)}$ of a round and
$\pi_{1:K}$ the weights that maximise the mixture likelihood of the images scored. With $L_{ik}$ on the
denoised structures and the same weights, $r_{ik}$ is the weight with which image $i$ enters the gradient
for $z_k$. Evaluated after a run for every particle of a dataset,
which need not be the one the components were fitted on, they give a classification: each particle is
assigned to its most probable component, and the particles of a component can then be reconstructed in the usual way.

\subsection{Unknown $K$: split--merge moves}\label{sec:methods-smem}

To let $K$ change we add split and merge moves in the manner of SMEM \cite{ueda2000smem,ueda2002vbsmem}, under the model of
Eq.~\eqref{eq:marg_lik_smem} (Alg.~\ref{alg:emsmem}). Moves are proposed from the sampled structures of a
round.

\paragraph{Split.} The $J$ structures of a component are superposed and projected onto their first
principal component, and the sorted scores are cut at the largest gap. A split is proposed when the scores
are bimodal (Sarle's coefficient \cite{ellison1987effect} at least $0.6$), the two halves are well
separated (silhouette at least $0.5$) and their medoids are at least $2$\,\AA{} apart in RMSD. The two
children share the parent's structures between them and both take its pair representation unchanged.

\paragraph{Merge.} A merge is proposed for two components whose medoids are closer than twice the mean of
their spreads, the spread being the root-mean-square RMSD of a component's structures to its medoid. The
merged component takes the mean of the two pair representations and all of the structures.

\paragraph{Choosing the moves.} At most one split and one merge are taken per round. Of the components
that pass the split criteria, the one with the highest silhouette is split. The merge is chosen after the
split, as the pair with the smallest separation, so a child of the split can merge with another component.

\paragraph{Settling.} The effect of a move shows only once its components have been updated, so it is judged
after settle rounds in which two configurations are both kept, sampled and updated on the same images: the
\emph{proposal}, which has the children, and the \emph{comparator}, which keeps the parents the move would
replace. We first run a partial EM settle, in which only the
components involved in the move are sampled and updated and the other components and their weights are
held fixed, and then a full EM settle, in which every component is sampled and updated. This follows
\citet{ueda2000smem}, who return to full EM steps after the partial ones and only then compare the two
configurations.

\paragraph{Judging.} The proposal and the comparator are compared on $n_J$ images that are held out from
every other step. Each is scored with Eq.~\eqref{eq:mixll}, and the gain is the difference of the totals. Under the prior
$K\sim\text{Geom}(p_K)$ each additional component costs $\lambda = -\log(1-p_K)$. 
We typically used a very low value for $p_K$.
The proposal is kept when its gain in marginalized likelihood on the validation set is positive, and the
comparator restored otherwise. We found that the held-out images appear to reduce the need for a strong prior over $K$, as a component that fits only noise gains nothing on images that it was not fitted to
\cite{vehtari2002cv}.

\begin{algorithm}[t]  %
\footnotesize
\caption{CryoEmu with split and merge moves}
\label{alg:emsmem}
\begin{algorithmic}[1]
\Require as Alg.~\ref{alg:kcomp}, plus the split and merge thresholds and $n_J$ held-out images
\Ensure  as Alg.~\ref{alg:kcomp}, and the final $K$
\State $z_k^{(0)} \gets z_\text{trunk}$, \quad $k = 1,\dots,K$
\For{$q = 1,\dots,Q$}
  \State one round of Alg.~\ref{alg:kcomp}
       \Comment{while a move settles: for the proposal and for the comparator}
  \If{a move is settling}
    \State gain $\gets$ data term of the proposal $-$ data term of the comparator, on the $n_J$ held-out images
    \State keep the proposal if gain $> 0$, otherwise restore the comparator
       \Comment{judge}
  \Else
    \If{a component passes the split criteria}
      \State divide its structures at the largest gap; both children take $z_k$; \quad $K \gets K+1$
    \EndIf
    \If{a pair passes the merge criterion}
      \State merge the closest such pair $k,k'$ at $\tfrac12\big(z_k + z_{k'}\big)$; \quad $K \gets K-1$
    \EndIf
    \State if a move was made, keep the comparator alongside the proposal
  \EndIf
\EndFor
\State \Return $z_{1:K}$, $\{x_k^{(Q,j)}\}$, $K$
\end{algorithmic}
\end{algorithm}

\newpage  %
\section{Comparison with the closest methods}\label{sec:related-table}

Table~\ref{tab:related_methods} sets CryoEmu beside CryoLike, from which its likelihood derives, and the
three methods that we compare with in Sec.~\ref{sec:results}; the wider literature is covered in
Sec.~\ref{sec:related_work}.

\begin{table}[H]
\centering\footnotesize
\caption{CryoEmu and the closest methods that relate atomic structures to individual particle images.}
\label{tab:related_methods}
\begin{tabular}{@{}>{\raggedright\arraybackslash}p{0.092\textwidth}>{\raggedright\arraybackslash}p{0.158\textwidth}>{\raggedright\arraybackslash}p{0.135\textwidth}>{\raggedright\arraybackslash}p{0.125\textwidth}>{\raggedright\arraybackslash}p{0.205\textwidth}|>{\raggedright\arraybackslash}p{0.175\textwidth}@{}}
\toprule
Method & Structure to image & Ensemble & Structure generation process & Inference & What CryoEmu shares with it, and where it differs \\
\midrule
CryoLike \cite{cryolike} &
Atomic models, with atoms as Gaussians or hard spheres with a radius and no weight, or maps; CTF;
amplitude, offset \& noise marginalised; pose at its best value or integrated. &
A mixture over supplied structures, as atomic models or maps. &
None. &
A likelihood for every image and structure, then model comparison or reweighting. &
Our likelihood is built on theirs, with each atom weighted by its element's electron count and the pose always
marginalised. \\
\addlinespace[6pt]
CryoJAX-EO \cite{cryojaxEnsemble} &
All atoms, each as multiple Gaussians from electron scattering factors; CTF; pose supplied. &
A set of all-atom structures with population weights; their number is set by the user. &
Steered molecular dynamics pulls each structure towards its updated coordinates. &
Repeated cycles on draws of particles: a likelihood gradient step on the coordinates, then the molecular
dynamics; weights estimated from the same particles. &
Both descend a likelihood gradient, but ours acts on the pair representation of a generative prior rather than
on coordinates, and each component carries a set of structures. \\
\addlinespace[6pt]
CryoSPHERE \cite{ducrocq2025cryosphere} &
One Gaussian per residue at C$\alpha$, of one width, weighted by the mean electrons per atom; CTF;
correlation loss; pose supplied. &
One structure per image through a continuous latent vector with a standard normal prior. &
A decoder gives one rigid motion per learned segment of a starting structure. &
Variational autoencoder; encoder, decoder and segments trained together, on the whole particle set in each
epoch. &
Both hold many structures, but ours are per component and marginalised over, not one per particle, and we
score all atoms rather than one Gaussian per C$\alpha$. \\
\addlinespace[6pt]
Fold'EM \cite{foldem} &
All-atom Gaussians of one width set by the pixel size, weighted by atomic number; CTF; band-limited
normalised correlation; one best pose per particle. &
A user-set number of classes, each with one structure and not a set of samples; each particle is assigned to one class. &
Protenix diffusion from an edited intermediate Pairformer state gives the representative structure of each class. &
Repeated diffusion runs on draws of particles, with a gradient step on the Pairformer states at every
diffusion step; an outer loop alternates these with an argmax over pose and class; initial classes from
B-RECOVAR. &
Both optimise a pair representation, but we marginalise over several structures per class and learn the number
of classes. \\
\addlinespace[6pt]
CryoEmu (this work) &
All-atom Gaussians with radius and electron count by element; CTF; amplitude, offset, noise and pose
marginalised. &
A weighted mixture of components, each a set of sampled structures; their number is fixed or changed by
split and merge. &
Boltz2 or BioEmu2 diffusion from the edited pair representation of each component. &
Repeated rounds of diffusion sampling on draws of particles, with one gradient step on the pair
representations per round, through the marginal likelihood under a Gaussian prior; moves judged on held-out
images. &
\\
\bottomrule
\end{tabular}
\end{table}

\section{Experimental details}\label{sec:runs}

\subsection{Datasets and image processing}\label{sec:imageproc}

Both particle sets come from EMPIAR \cite{iudin2016empiar,iudin2023empiar}: EMPIAR-13396 for UvrA \cite{nirwal2025uvra} and EMPIAR-12507 for MsbA
\cite{zhang2024msba}.

\paragraph{UvrA.} The entry provides the particle stacks behind the maps EMD-51671 and EMD-51672. We used
them whole as conformation 1 ($197{,}058$ particles) and conformation 2 ($195{,}233$), with no further
processing.

\paragraph{MsbA.} The $5{,}831$ movies ($0.5325$\,\AA{} per pixel) were motion-corrected in RELION-5.0
\cite{scheres2012,zivanov2018relion3}, which left $2{,}167$ micrographs after failed movies were removed.
CTF estimation, junk detection, blob picking and 2D classification were done in CryoSPARC v4.7.1
\cite{punjani2017}. The $193{,}405$ particles that remained after removal of the junk 2D classes are the
unprocessed set of Sec.~\ref{sec:unprocessed-ensemble}. To enrich the set we added template picking with
the deposited outward-open and inward-open maps (EMD-41596 and EMD-41597) filtered to $20$\,\AA{}, and
cleaned the combined $673{,}428$ particles by 2D classification, heterogeneous refinement against an
empty-micelle class and non-uniform refinement \cite{punjani2020nonuniform}, giving $596{,}770$ particles
at full size ($384$-pixel box).

These were imported into RELION-5.0 through Scipion \cite{scipion}, refined with Blush regularisation
\cite{kimanius2024blush} and classified in 3D with alignment. A five-class run (job 25) with regularisation
parameter $T=16$ gave an outward-open class of $92{,}232$ particles (class 1), a narrow inward-open class of
$211{,}952$ (class 2), a wide inward-open class of $140{,}120$ (class 5) and two poorer classes (3 and 4);
the first two are the single classes and the
controlled mixture of Sec.~\ref{sec:single-steer}. Further classification of
the $243{,}517$ particles of the outward-open class from CryoSPARC gave an inward-intermediate class
alongside cleaner outward-open classes in two runs: $21{,}984$ particles in a five-class run (job 26,
Fig.~\ref{fig:s5_pca_maps_fits}b--c) and $18{,}368$ in a ten-class run (job 39), whose cleanest outward-open
class had $146{,}718$ particles. The intermediate class of job 39 drew its particles
from across all the classes of job 25, including half of them from the two poorer classes ($38.5\%$ from
class 3 and $11.5\%$ from class 4), $23.4\%$ from class 1, $20.9\%$ from class 2 and $5.7\%$ from class 5;
that of job 26 was similar ($38.8\%$, $12.9\%$, $23.6\%$, $18.3\%$ and $6.4\%$). The two intermediate classes
shared $13{,}232$ particles, $60\%$ of the job 26 class and $72\%$ of the job 39 class. The state is thus recoverable by classification, but
it could easily have been lost to the poorer classes and to the dominant ones, which may be why it was not
reported previously, and the other classes cannot be assumed pure. Some
particles are assigned to more than one class, as expected from the instability of 3D classification
\cite{sorzano2022consensus}. A 15-class run recovered the same intermediate class ($26{,}158$ particles)
and a finer range of inward-open states (Fig.~\ref{fig:s5_pca_maps_fits}).

\paragraph{From particles to likelihood inputs.} The particles of a class, or of a mixture of classes drawn
at random, are gathered into one stack and Fourier-transformed onto the polar grid of
Sec.~\ref{sec:like1-formation}. Their CTF values are read from the RELION star files. A resolution factor
sets the highest frequency kept, as a fraction of Nyquist, and the spacing of the viewing directions; we
used $0.25$ throughout. MsbA images were binned to $128$ pixels at $1.5975$\,\AA{} and UvrA images to $160$
pixels at $1.68$\,\AA{}, which gives $33$ and $41$ radial shells, each with $256$ in-plane angles. The MsbA
50:50 mixture holds all $92{,}232$ outward-open particles and as many narrow inward-open ones. The UvrA
50:50 mixture holds $278{,}904$ particles. The UvrA stacks combine an untilted and
a tilted session in two optics groups; particles of the second group ($21.5\%$ and $29.8\%$ of the two
conformations) were given the spherical aberration of the first, which changes the CTF by at most $10^{-3}$
at the band limit used.

\subsection{Base model ensembles}\label{sec:methods-priors}

The base models of Secs.~\ref{sec:uvra} and~\ref{sec:single-steer} are Boltz2 and BioEmu2 sampled with no image data and no
change to the pair representation. All used $30$ diffusion steps unless stated.

\paragraph{Boltz2.} MSAs came from the MMseqs2 server \cite{mmseqs2} and physicality guidance was off. For
MsbA we used the full MSA with three recycling steps, and MSAs subsampled to $128$ sequences with zero
recycling steps \cite{delalamo2022} (Fig.~\ref{fig:s3_priors_extra}a). Table~\ref{tab:priors_a1} pools
twelve full-MSA runs ($128$ samples) and twenty subsampled MSAs ($512$ samples), with the four whose samples
open most in the row ``best draws''. Results
varied between subsampled MSAs and two samples were chain-swapped. We saved one subsampled MSA whose
samples reached further towards the intermediate states than most, used it for all Boltz2 CryoEmu runs on
MsbA, and provide it with the paper.

\paragraph{BioEmu2.} For MsbA we sampled in structure prediction mode and in MD equilibrium mode, each with
the full MSA and with a random draw of $128$ of its sequences, $24$ samples per condition, and at step
scales of $1.0$ and $1.5$ with $32$ samples each (Fig.~\ref{fig:s3_priors_extra}b--c). Further runs used
BioEmu2's default of $200$ diffusion steps (Table~\ref{tab:priors_a1}).

\paragraph{UvrA--DNA.} We drew $24$ samples from Boltz2 with the full MSA and zero recycling steps and $24$
from BioEmu2 in structure prediction mode (Fig.~\ref{fig:foldem_experiment}b--c). The DNA bend is measured on samples
with an intact duplex: $23$ Boltz2 and $19$ BioEmu2 samples.

\subsection{CryoEmu run settings}\label{sec:methods-cryoemu-runs}

Table~\ref{tab:run_settings} lists the settings of each run. In every run the step size was
$\eta=3\times10^{4}$, the prior width $\sigma_z=1552.14$ and the sampling seed $42$; the noise level
$\sigma$ of Eq.~\eqref{eq:redenoise} was $24.0$ for Boltz2 and $28.6$ for BioEmu2. Sampling used $30$
diffusion steps and a step scale of $1.5$, except in one mixture run at $1.0$ (Table~\ref{tab:run_settings}). Sampling used no
guidance of any kind, so the samples change only through the pair representations. Boltz2 CryoEmu runs used zero
recycling steps. Tables~\ref{tab:uvra} and~\ref{tab:uvra_bend} take their samples from rounds 20--29 of the
single-class UvrA runs, 70--79 of the Boltz2 two-component run and 10--19 of the BioEmu2 run.

\input{run_settings_a2_27dec}

\subsection{Comparison methods as run}\label{sec:methods-cryojaxeo}

\paragraph{Starting structures.} The starting structures are marked in Fig.~\ref{fig:s3_priors_extra}. Each is the
medoid of one half of a set of base model samples divided at the largest gap along their first principal
component. The $24$ BioEmu2 samples divide into $23$ and one, giving an intermediate and a closed
starting structure $5.67$\,\AA{} apart. The $48$ Boltz2 samples from the saved MSA give two closed starting structures $3.34$\,\AA{}
apart.

\paragraph{CryoJAX-EO.} We ran CryoJAX ensemble optimisation \cite{cryojaxEnsemble} on the outward-open and
narrow inward-open classes, from the BioEmu2 starts and, in further runs, the Boltz2 starts, for $250$
iterations. Each iteration aligns the structures to the consensus map, takes five likelihood steps on the
non-hydrogen coordinates and the weights (batch of $200$ images, step size $0.2$\,\AA{}) and runs $1{,}000$
steps of steered MD (force constant $2\times10^{5}$\,kJ\,mol$^{-1}$\,\AA$^{-2}$; OpenMM, Amber~14 with GBn2
implicit solvent, $2$\,fs, $300$\,K). With known poses the orientations of the RELION classification are
used. With pose search they are estimated for every structure at each iteration by a hierarchical grid
search over rotations (six rounds, $40$ candidates kept per round, shifts within $20$\,\AA{}). Other
settings were the defaults.

\paragraph{CryoSPHERE.}\label{sec:methods-cryosphere} We ran cryoSPHERE \cite{ducrocq2025cryosphere}
version 0.6.1 in its default form: C$\alpha$ atoms only, $20$ learned rigid segments, latent dimension $8$,
with the poses and CTF values of the RELION classification and the same binned images as CryoEmu. Two
settings differ from the defaults. The default clash loss is undefined for a structure with no clash, so we
used the lightweight clash loss of the package's example configuration with weight $0.1$, and the
continuity loss weight was $10$. Runs were $300$ to $500$ epochs with batch size $128$. Starts were the
intermediate BioEmu2 structure and, in separate runs, the deposited structures 9fur and 9fva, each placed in
the class map by a rigid-body fit. The $10$ and $20$ residues that 9fva and 9fur do not model were taken
from the BioEmu2 starting structure and are not scored. Structures were decoded at the encoder's mean latent for
$1{,}000$ random particles.

\section{Evaluation metrics}\label{sec:metrics}

\subsection{Structure metrics}

\paragraph{MsbA.} Structures are projected onto the principal components of the C$\alpha$ coordinates of
the deposited structures \cite{berman2000pdb}. PC1 ($93\%$ of the variance) is the inward opening of the
nucleotide-binding domains (NBDs), PC2 a rocking and twisting of the NBDs past each other
\cite{ward2007twist,arai2017twist_sims} and PC3 ($\sim1\%$) the outward opening of the periplasmic tips
(Fig.~\ref{fig:s1_msba_mechanism}). Inward opening is also measured by $d_\text{NBD}$, the distance between
the centres of the two NBDs (residue $322$ onwards), and outward opening by the distances between the
centres of three tips: residues 48--66 ($t_1$), 155--174 ($t_2$) and 265--288 ($t_3$).

\paragraph{Chain swaps in MsbA.} In MsbA the transmembrane helices of each chain cross over to sit above
the NBD of the other chain. In a chain-swapped sample a stretch of one chain sits where the same stretch
of the other chain belongs (Fig.~\ref{fig:s_chainswap}). The sample is superposed on the deposited
structure nearest to it on PC1, and for each residue the C$\alpha$ distance to the same residue of its
own chain in the reference is compared with that to the other chain. The superposition is refitted on the
residues called unswapped, in three passes. A sample is counted as swapped when at least $10$ consecutive
residues of one chain lie nearer the other chain. The two swapped samples found have high PC3.

\paragraph{UvrA--DNA.} We use two rotations between the protomers. The sample's protomer A is superposed on
that of 9GXQ, and $v$ is the rotation vector, in degrees, that carries protomer B of 9GXQ onto the sample's.
With $v_{QR}$ the same vector for 9GXR ($\lVert v_{QR}\rVert = 26.1^\circ$) and
$\hat u = v_{QR}/\lVert v_{QR}\rVert$,
\begin{equation}\label{eq:uvra_rotations}
\theta_{\parallel} = v\cdot\hat u,
\qquad
\theta_{\perp} = \big\lVert v-(v\cdot\hat u)\,\hat u\big\rVert ,
\end{equation}
so that $\theta_{\parallel}$ is progress along the rotation from 9GXQ to 9GXR (the between-active
rotation, 9GXQ and 9GXR being the two AMP-PNP-bound active states) and $\theta_{\perp}$ the
remainder, away from that axis (the to-active rotation, which is what still separates a sample from
those two states). 9GXQ lies at $(0,0)$, 9GXR at $(26.1,0)$ and 9GXP at $(29.1,26.5)$. We also report the bend of
the DNA duplex: the angle between the helix axes of base pairs 1--12 and 22--33, leaving out the central
pairs 13--21. Each axis is a least-squares line through the midpoints between the C1$'$ atoms of its base
pairs, and a straight duplex has a bend of $0^\circ$. The bend is defined only when the duplex is intact.

\paragraph{Agreement and quality.} Agreement with a reference structure is the C$\alpha$ RMSD after
superposition and the TM-score. For UvrA--DNA it is measured on the reference's own modelled
C$\alpha$ atoms, matched by sequence ($1{,}270$ for 9GXQ and $1{,}238$ for 9GXR), superposed on that
selection, as in the Fold'EM comparison; the selection is therefore per reference rather than common
to the two. Structure quality is the MolProbity score \cite{chen2010molprobity}, as
sampled and after energy minimisation with Amber~14 in GBn2 implicit solvent, together with the
percentage of residues in $\alpha$-helix or $\beta$-sheet and the number of atom pairs closer than
$2.0$\,\AA{}.

\subsection{Table entries}\label{sec:metrics-tables}

The paragraphs below define the entries of the tables whose columns need more than their captions give.
The remaining tables are described where they are used: Table~\ref{tab:related_methods} in
Sec.~\ref{sec:related-table}, Table~\ref{tab:run_settings} in Sec.~\ref{sec:methods-cryoemu-runs},
Table~\ref{tab:priors_a1} in Sec.~\ref{sec:methods-priors}, Table~\ref{tab:smem_components} in
Sec.~\ref{sec:additional-smem} and Table~\ref{tab:smem_validation} in Sec.~\ref{sec:metrics-volfit}.

\paragraph{Single-class MsbA runs (Table~\ref{tab:exp1_msba}).} For each reference we give the lowest RMSD of
any structure of the set and, in brackets, the mean over the set; the last RMSD column averages the two
inward-open references. Of the structures within $4$\,\AA{} of 8tsp or 8tsq, ``\% closer to'' is the
percentage nearer the named reference, and ``count within'' is the number below $4$\,\AA{}, and at most
$3$\,\AA{}, from the nearer of the two. $\Delta t_i$ is the mean over the set of the tip distance $t_i$
minus its value in 8tso, so a positive value is a wider tip. MolProbity scores in every table are medians over
the samples scored, which are all of a row's samples except in Table~\ref{tab:priors_a1}, where $24$ of $32$
were scored in the BioEmu2 rows with $32$ samples and $127$ of $128$ for Boltz2 with the full MSA. Time is wall-clock hours on one GPU up to the
structures shown (NVIDIA A100 for CryoJAX-EO and CryoEmu, L40 for CryoSPHERE). Bold marks the best among the
methods that estimate the poses: CryoJAX-EO with pose search and CryoEmu.

\paragraph{MsbA mixture (Tables~\ref{tab:exp1_msba} and~\ref{tab:mixture_a6}).} Each image is given to the
component with the larger responsibility. Precision is the share of a component's images that come from its
class, recall the share of the class's images that the component takes, and accuracy the share of all images
given to the component of their own class. CryoEmu values are medians over the rounds of a band, each round on
its $8{,}192$ E-step images. For CryoSPHERE, a two-component Gaussian mixture is fitted without labels to the
first principal component of the latents of all $184{,}464$ particles, and each cluster is matched to the
class it agrees with better.

\paragraph{UvrA--DNA (Tables~\ref{tab:uvra} and~\ref{tab:uvra_bend}).} The best sample for a conformation is
the one with the lowest C$\alpha$ RMSD to its deposited model over the rounds reported; its TM-score is
given with it. A mixture component is matched to the conformation it is nearer. Particles
counts the distinct particles used from round 0 to the last round reported. A duplex is intact if no base
pair has a C1$'$--C1$'$ distance above $13$\,\AA{}.

\subsection{Fitting structures into class volumes}\label{sec:metrics-volfit}

To check the components of Sec.~\ref{sec:unprocessed-ensemble} against density, the particles of each
component were reconstructed in CryoSPARC and structures were fitted into the resulting \textit{ab initio}
class maps in UCSF ChimeraX \cite{pettersen2021chimerax} (Table~\ref{tab:smem_validation}).

\paragraph{Contour.} Every map was contoured to a fixed enclosed volume of $2.40\times10^5$\,\AA$^3$, the
level that encloses the whole protein, so that maps are compared at the same envelope whatever their own
scaling. The threshold is the $N$th largest voxel value, for $N$ the enclosed volume divided by the voxel
volume, about $59{,}000$ voxels at $1.6$\,\AA{} per voxel.

\paragraph{Fit.} Each structure was fitted rigidly with \texttt{fitmap} at a resolution of $12$\,\AA{},
matching the \textit{ab initio} maps, from $150$ random starting placements, keeping those with at least
$10\%$ of their points inside the contour, and the best fit was taken. The number of distinct fits
returned measures how well the map determines the placement: a well-defined map returns a few, an
ambiguous one twenty to thirty-six near-tied placements.

\paragraph{Metrics.} The correlation is \texttt{fitmap}'s correlation about the mean, between the density
simulated from the model and the class map over the fitted region. Inclusion is the fraction of the
structure's atoms whose trilinearly interpolated map value at the fitted pose is at or above the contour
level.

\paragraph{Candidates.} The deposited structures 8tsp, 8tsq, 8tss, 8tsr, 8tso, 9fva, 9fur, 9fv3, 7bcw and
6uz2 were fitted into every map, and where none of them fitted well, so were the component's own eight
BioEmu2 samples of round 49, each on its own.

\newpage  %
\section{Additional results}\label{sec:additional-results}

\setcounter{figure}{0}
\renewcommand{\thefigure}{S\arabic{figure}}
\renewcommand{\theHfigure}{S\arabic{figure}}  %

\subsection{UvrA--DNA runs}

\begin{center}
\includegraphics[width=\textwidth]{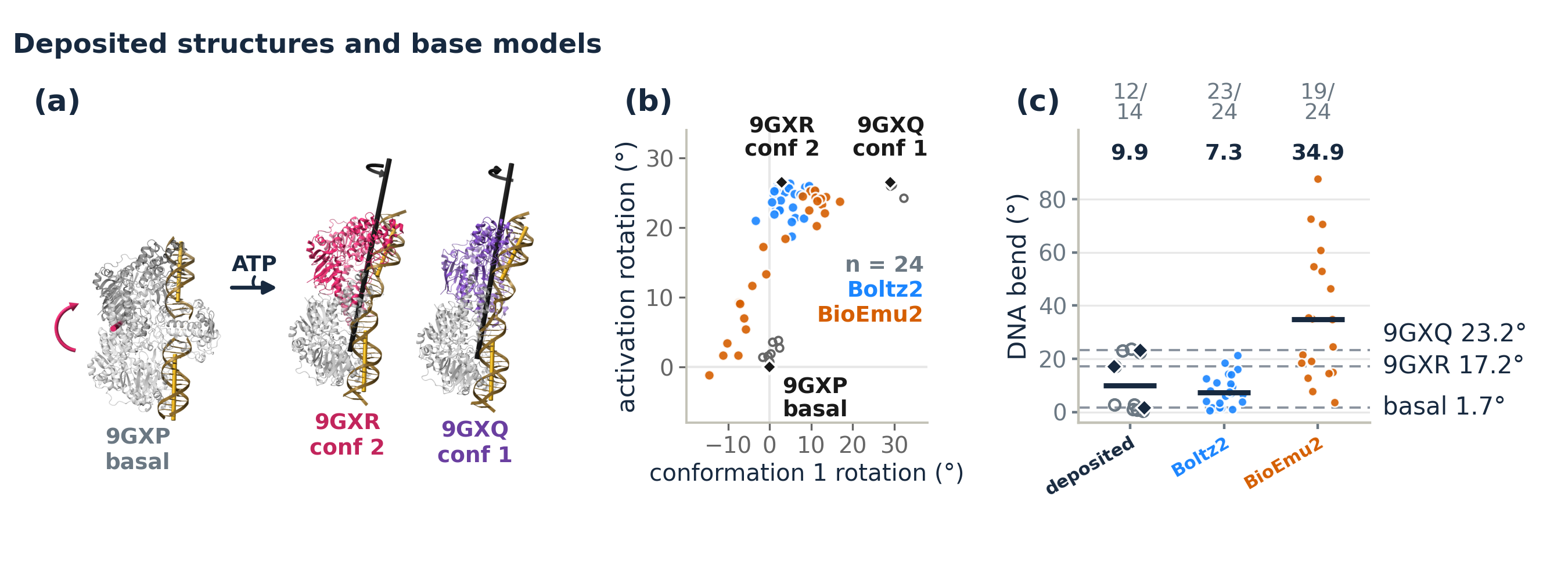}
\captionof{figure}{\textbf{UvrA--DNA: deposited structures and base models.}
\textbf{(a)} Deposited structures: basal 9GXP and, after AMP-PNP, activated conformations 2 (9GXR) and 1 (9GXQ), with the rotation axes and gold rods for the DNA helical axes that bend is measured from.
\textbf{(b)} Activation rotation against conformation~1 rotation, for the deposited structures and 24 base model samples each from Boltz2 with the full MSA and BioEmu2 in structure mode.
\textbf{(c)} DNA bend of the same structures, bars at the medians and dashed lines at the deposited values: medians $9.9^\circ$ deposited, $7.3^\circ$ Boltz2 and $34.9^\circ$ BioEmu2. Only samples with an intact duplex are counted, the numbers above each column (Table~\ref{tab:uvra_bend}).}
\label{fig:s_uvra_deposited}
\end{center}

\begin{center}
\includegraphics[width=\textwidth]{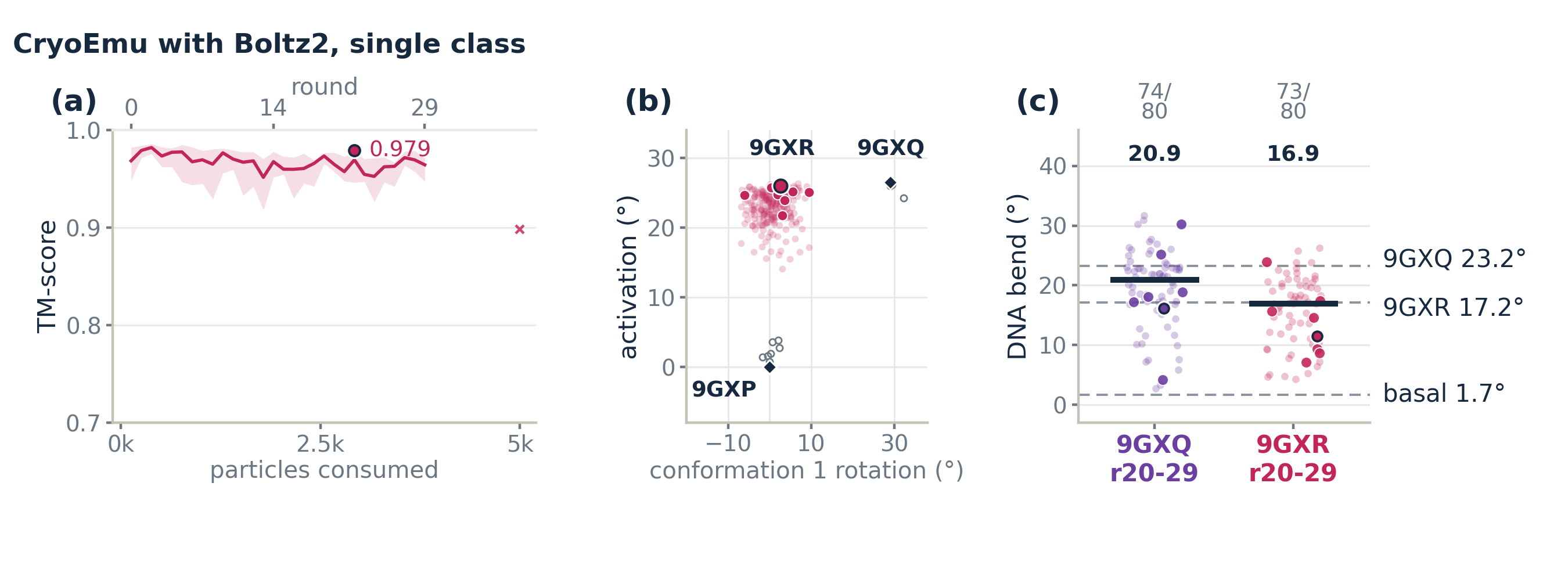}
\captionof{figure}{\textbf{UvrA--DNA: Boltz2 CryoEmu on single classes.}
\textbf{(a)} TM-score to 9GXR for the 9GXR single class, against particles consumed with the round on the upper axis: line, median over the round's samples; band, their full range; cross, Fold'EM at the particles it used; ringed circle best value. No panel filters by duplex, so the best sample reported in Table~\ref{tab:uvra} is the edge of the band.
\textbf{(b)} The same samples in the rotation plane, with the associated deposited structures as diamonds and related entries as open circles.
\textbf{(c)} DNA bend of both single-class runs, medians $20.9^\circ$ for 9GXQ and $16.9^\circ$ for 9GXR against deposited $23.2^\circ$ and $17.2^\circ$.}
\label{fig:s_uvra_single}
\end{center}

\begin{center}
\includegraphics[width=\textwidth]{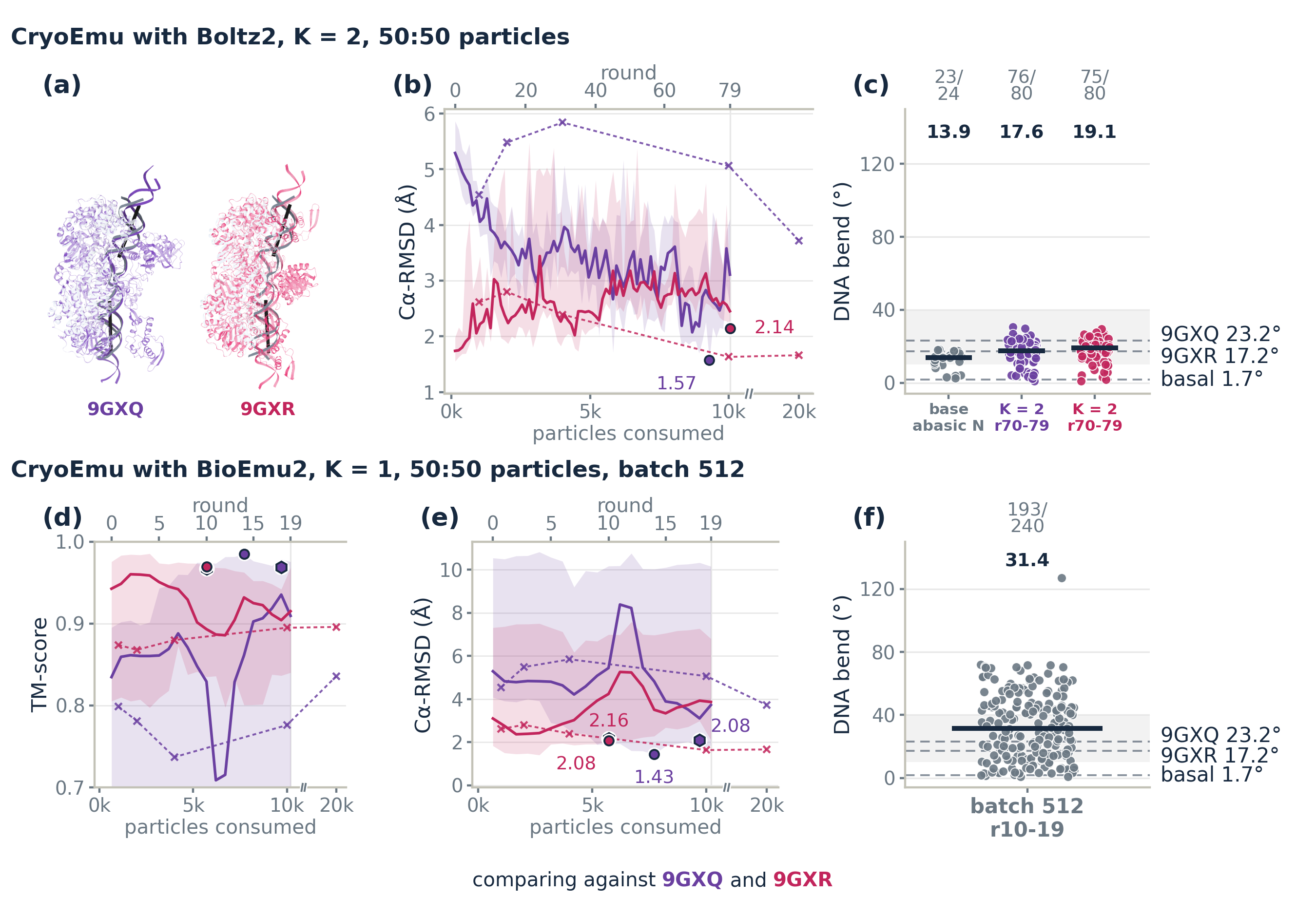}
\captionof{figure}{\textbf{UvrA--DNA: CryoEmu on the 50:50 mixture.}
\textbf{(a--c)} Additional panels for Boltz2 run with two components in \ref{fig:foldem_experiment}d--f, 9GXQ purple and 9GXR crimson.
\textbf{(a)} The structures it recovered, in colour on the grey deposited models; ringed in (b) and in Fig.~\ref{fig:foldem_experiment}d--f.
\textbf{(b)} C$\alpha$ RMSD of each component to its own target, best $1.57$\,\AA{} to 9GXQ and $2.14$\,\AA{} to 9GXR, against Fold'EM's \textit{ab initio} sweep (crosses on dashed lines, out to $20$k particles). The axis breaks after $10$k and none of our samples lies past it.
\textbf{(c)} DNA bend of the abasic-N base model and of the two components, medians $13.9^\circ$, $17.6^\circ$ and $19.1^\circ$.
\textbf{(d--f)} BioEmu2 with one component on the same particles at batch 512.
\textbf{(d)} TM-score and \textbf{(e)} C$\alpha$ RMSD to 9GXQ and to 9GXR, with Fold'EM marked. Both panels mark the same four samples: a ring is the best over the band by C$\alpha$ RMSD, the sample Table~\ref{tab:uvra} reports, and a hexagon the best among those with an intact duplex and a bend of $10$--$40^\circ$, the table's bracketed value.
\textbf{(f)} DNA bend, defined for 193 of the 240 samples, median $31.4^\circ$.}
\label{fig:s_uvra_mixture}
\end{center}

\input{uvra_bend_appendix_b512only_27dec}

\clearpage %
\subsection{The MsbA transport cycle and deposited structures}

\begin{center}
\makebox[\textwidth][c]{\includegraphics[width=\paperwidth,height=0.6\textheight,keepaspectratio]{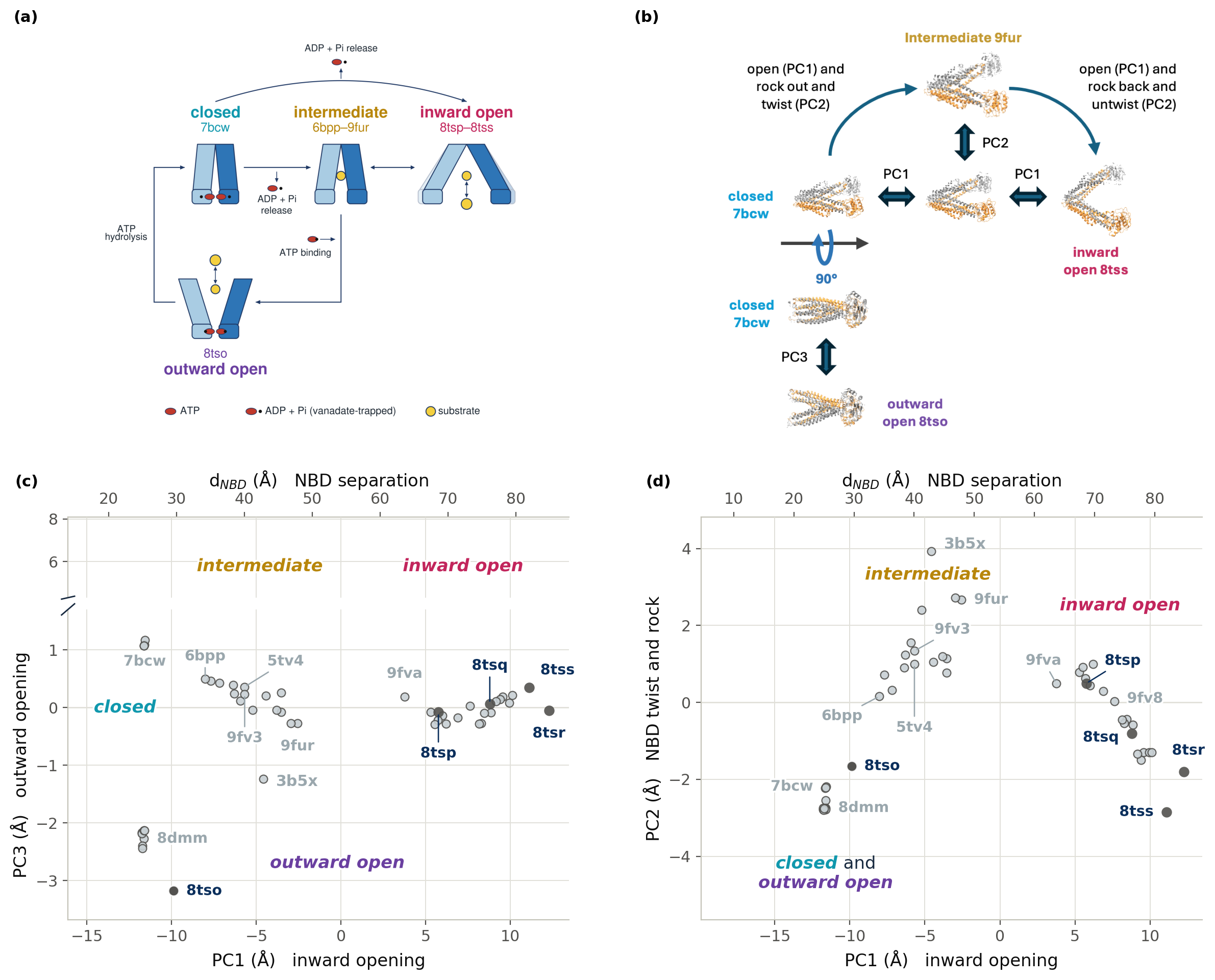}}
\vspace{-8pt}%
\captionof{figure}{\textbf{The MsbA transport cycle and the conformational landscape of its deposited structures.}
\textbf{(a)} A more detailed transport cycle, with representative PDB entries for each state.
\textbf{(b)} The same states as structures, with the first three principal components of the deposited structures marked on the transitions they describe: inward opening (PC1), twisting and rocking of the NBDs (PC2) and outward opening (PC3).
\textbf{(c-d)} The deposited structures projected onto PC1 and PC3 \textbf{(c)} and onto PC1 and PC2 \textbf{(d)}, with $d_\text{NBD}$ along the top. Filled points are the five structures solved from the dataset used here (8tso, 8tsp, 8tsq, 8tsr and 8tss).
}
\label{fig:s1_msba_mechanism}
\end{center}

\subsection{MsbA image processing}

\begin{center}
\includegraphics[width=\textwidth,height=0.86\textheight,keepaspectratio]{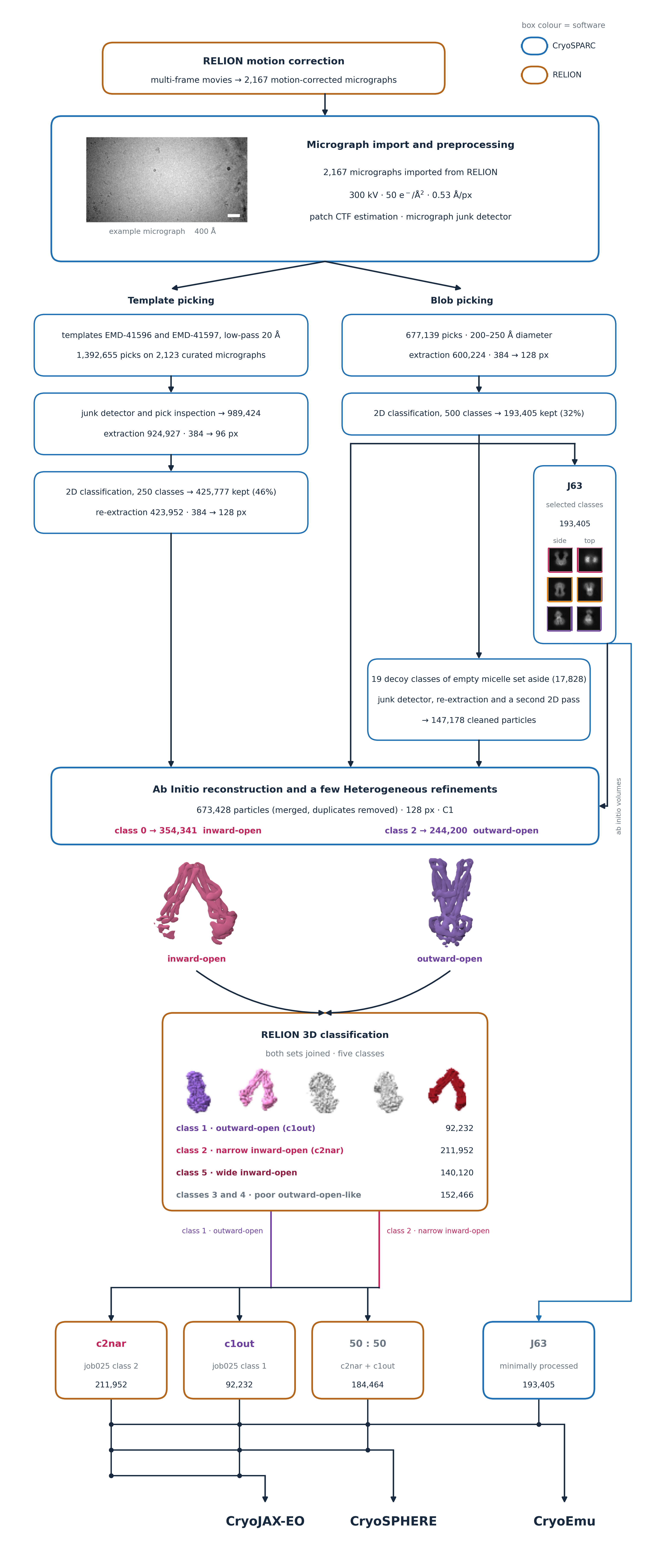}
\captionof{figure}{\textbf{Image processing workflow for the MsbA data.}
Motion correction in RELION, cleaning in CryoSPARC by 2D classification and heterogeneous refinement, then
3D classification in RELION (Sec.~\ref{sec:imageproc}). The volumes of the 3D classification are shown with
the particles that went into each class and mixture used here, and the methods run on each set.
}
\label{fig:s2_processing}
\end{center}

\subsection{Base model ensembles}

\begin{center}
\makebox[\textwidth][c]{\includegraphics[width=\paperwidth,height=0.68\textheight,keepaspectratio]{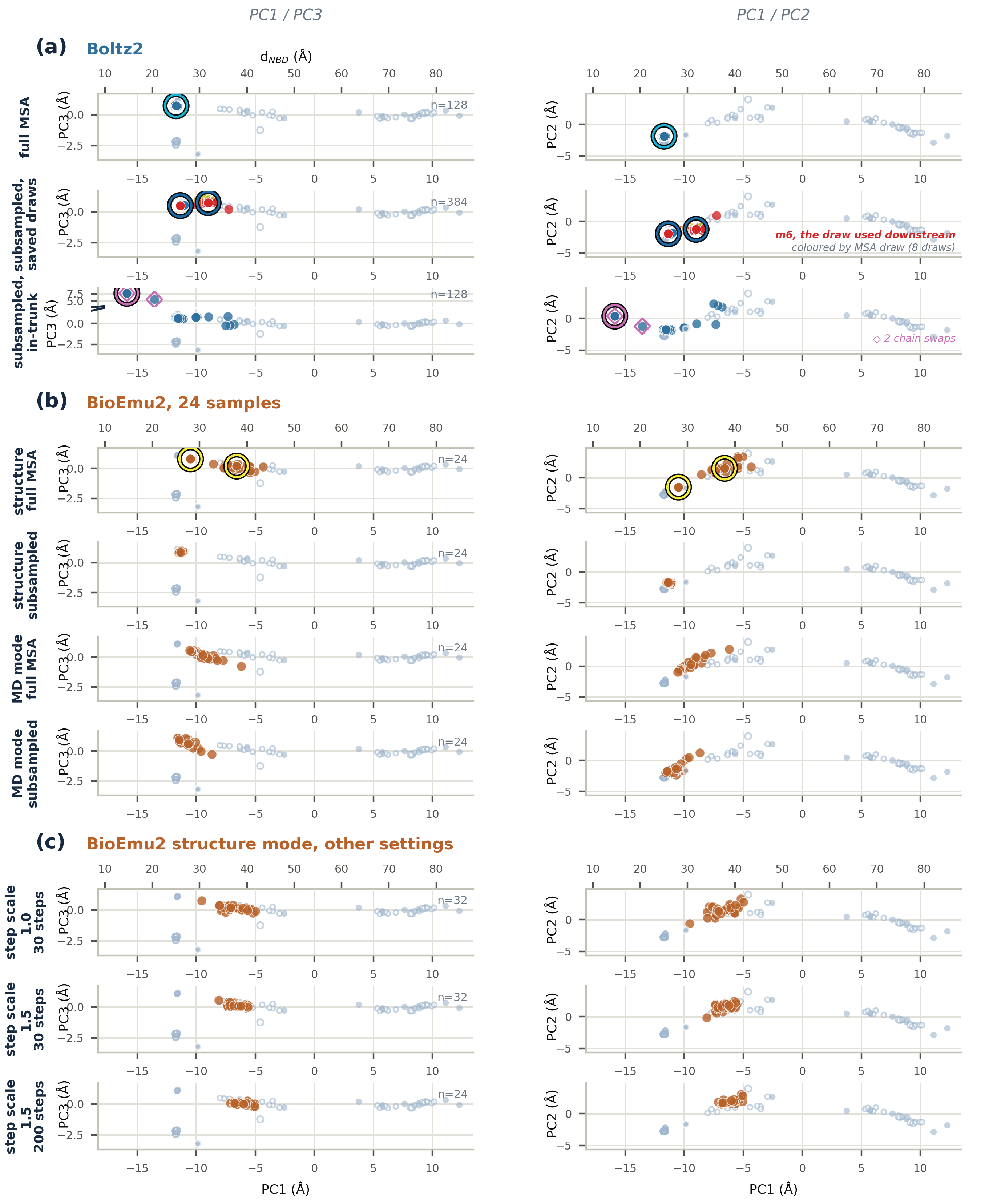}}
\captionof{figure}{\textbf{Base Boltz2 and BioEmu2 ensembles for MsbA.}
Samples projected onto PC1 and PC3 (left) and onto PC1 and PC2 (right) of the deposited structures (pale points), with $d_\text{NBD}$ along the top.
\textbf{(a)} Boltz2 with the full MSA (top) and with subsampled MSAs (middle and bottom; red, the MSA that we saved and reused for the CryoEmu runs; diamonds, the two chain-swapped samples, above a break in the PC3 axis).
\textbf{(b)} BioEmu2 in structure prediction mode and in MD equilibrium mode, each with the full and with a subsampled MSA.
\textbf{(c)} BioEmu2 in structure prediction mode at step scales of 1.0 and 1.5 with 30 diffusion steps, and at step scale 1.5 with 200.
Rings mark single structures: the medoid of the Boltz2 full-MSA samples (cyan), the two Boltz2 starting structures for CryoJAX-EO (dark blue), the two BioEmu2 starting structures (yellow) and a chain-swapped sample (pink). Scores are in Table~\ref{tab:priors_a1} and settings in Sec.~\ref{sec:methods-priors}.
}
\label{fig:s3_priors_extra}
\end{center}

\begin{center}
\includegraphics[width=\textwidth,keepaspectratio]{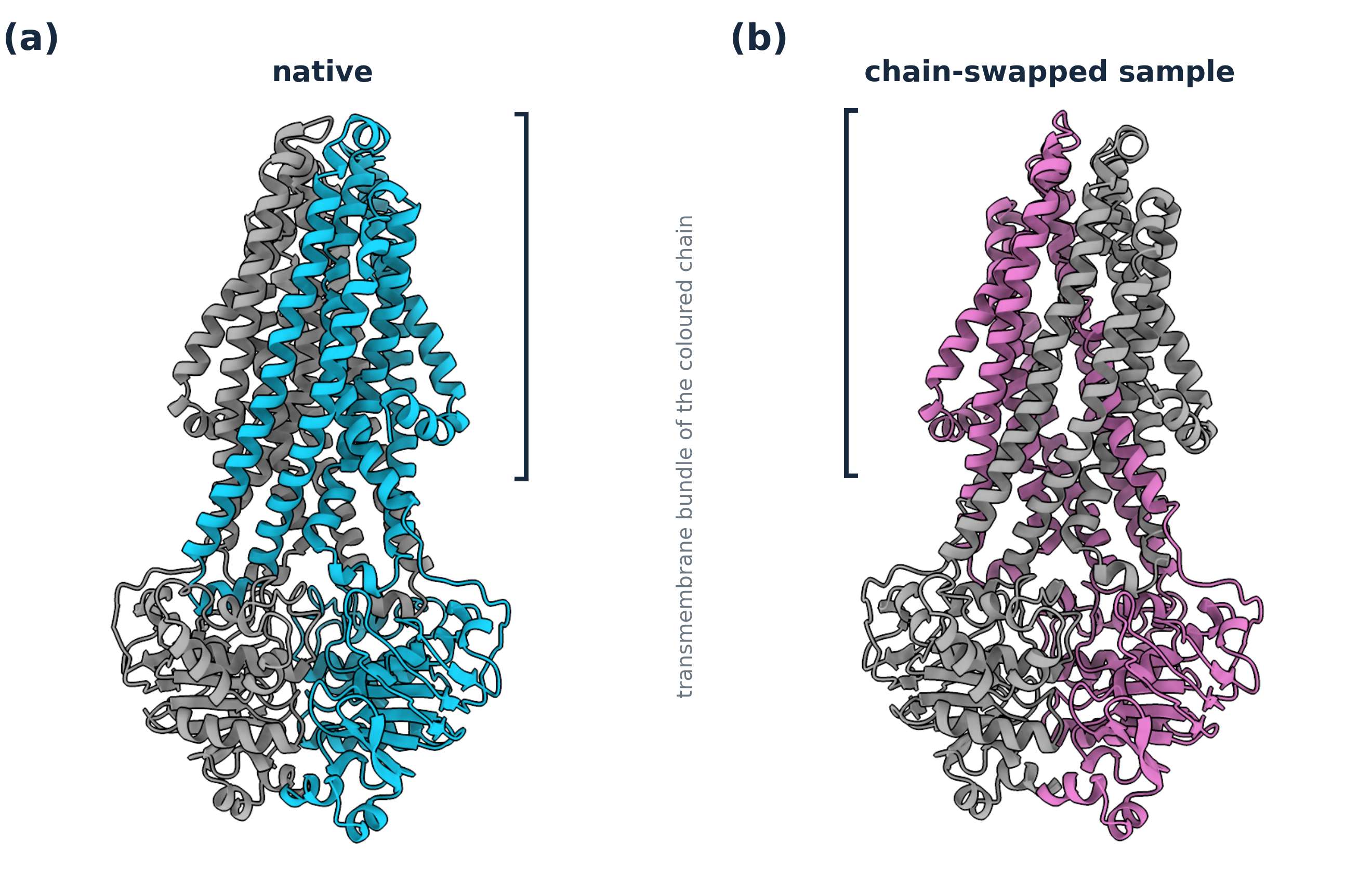}
\captionof{figure}{\textbf{A chain-swapped Boltz2 sample beside a native one.}
\textbf{(a)} The two chains of a closed Boltz2 sample with the native arrangement, one chain teal and the
other grey. \textbf{(b)} The chain-swapped sample marked by the pink diamond in
Fig.~\ref{fig:s3_priors_extra}a, at the same orientation, scale and crop, one chain pink and the other
grey. Teal marks a closed sample and pink a swapped one throughout. The transmembrane helices of each
chain should cross over and sit above the nucleotide-binding domain of the other chain. The bracket marks
the transmembrane bundle of the coloured chain: in (a) it lies to the right of the dimer's mid-line and in
(b) to the left, while the two nucleotide-binding domains are arranged the same way in both. In (b) $286$
residues of one chain sit where the same stretch of the other belongs, which is what the test of
Sec.~\ref{sec:metrics} detects. The second swapped sample, the blue diamond, swaps $127$ residues and is
not rendered.}
\label{fig:s_chainswap}
\end{center}

\input{prior_tables_a1}

\subsection{Single-class MsbA runs}\label{sec:additional-single}

\begin{center}
\includegraphics[width=\textwidth,keepaspectratio]{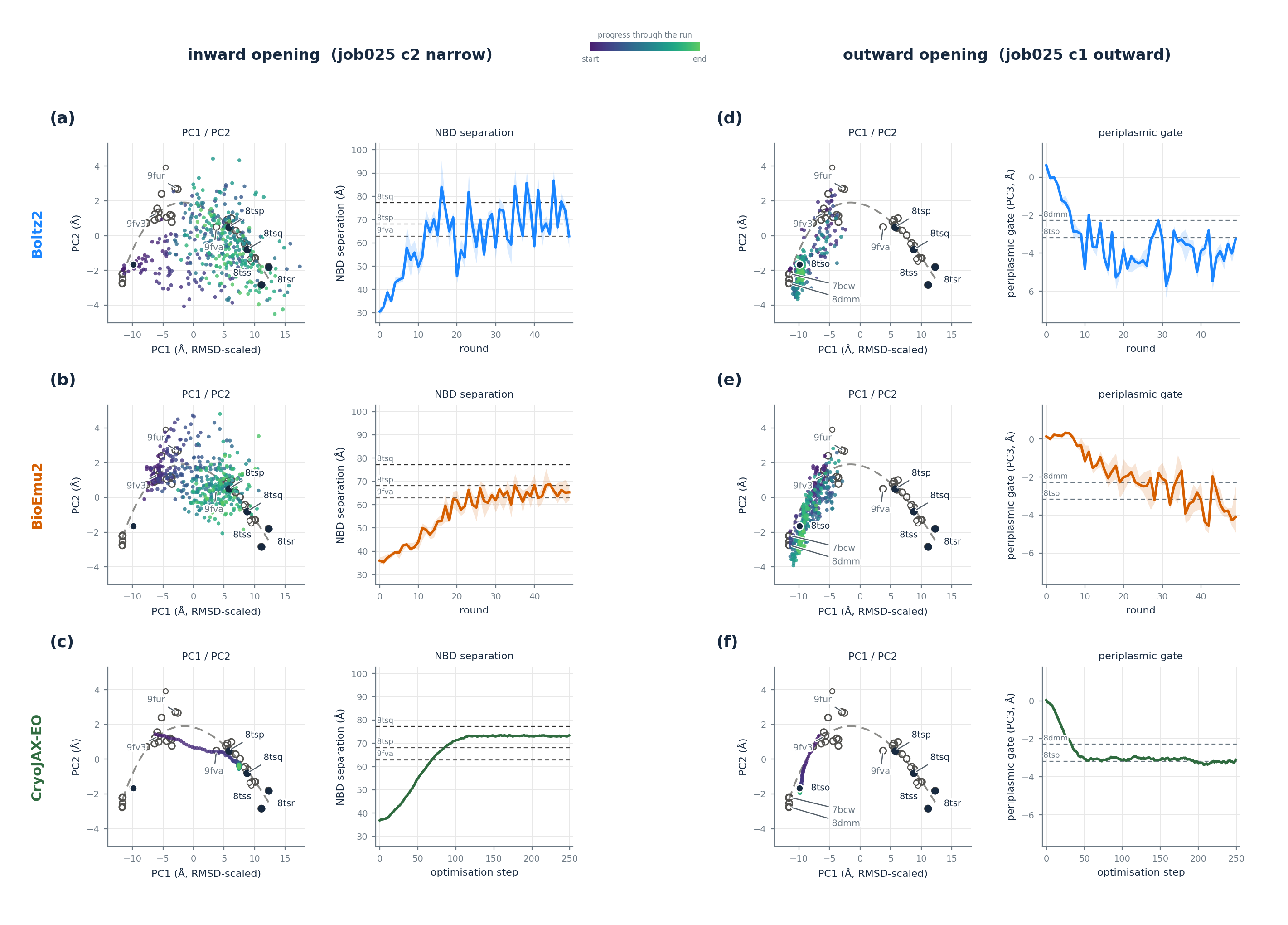}
\vspace{-30pt}%
\captionof{figure}{\textbf{Single-class runs on PC1 and PC2 and main collective variables.}
The runs of Fig.~\ref{fig:3_single}: the inward-open class on the left \textbf{(a--c)} and the outward-open class on the right \textbf{(d--f)}, each block holding Boltz2 CryoEmu, BioEmu2 CryoEmu and CryoJAX-EO in that order down the page.
In each panel, left: every structure of the run on PC1 and PC2, coloured by progress through the run, on the deposited structures (circles), with the arc fitted to them dashed.
Right: $d_\text{NBD}$ for the inward-open class and PC3 for the outward-open class against the round or iteration, as the median over the samples of a round with their interquartile range, with deposited structures as dashed lines.
The CryoEmu panels (a, b, d, e) are $50$ rounds of eight samples a round; the CryoJAX-EO panels (c, f) are a single walker over $250$ optimisation steps, which is why their horizontal axes are labelled differently.}
\label{fig:s_single_pcs}
\end{center}

\begin{center}
\includegraphics[width=\textwidth,keepaspectratio]{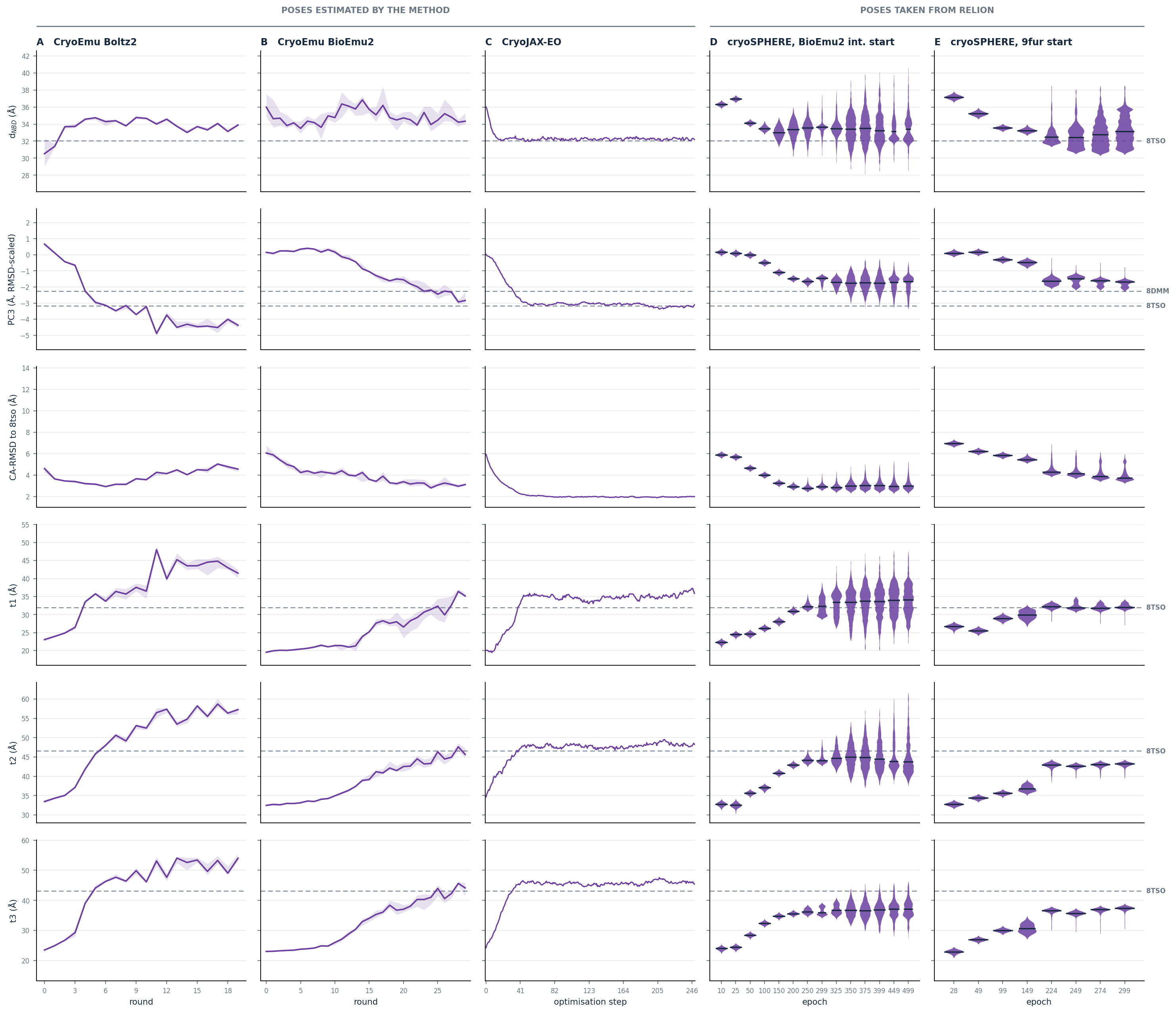}
\captionof{figure}{\textbf{The outward-open class with five methods.}
Columns: CryoEmu with Boltz2 (A) and BioEmu2 (B), CryoJAX-EO (C), and CryoSPHERE from the BioEmu2 intermediate (D) and from 9fur (E). A--C estimate the poses and D--E take them from RELION.
Rows: $d_\text{NBD}$, PC3, C$\alpha$ RMSD to 8tso and the tip distances $t_1$, $t_2$ and $t_3$, with the vertical axis shared across each row and dashed lines at the values of 8tso (and of 8dmm for PC3).
Each column keeps its own grammar. CryoEmu: the median of the eight samples of a round (line) with their interquartile range behind it (band). CryoJAX-EO: the one structure of each iteration. CryoSPHERE: the $1{,}000$ particles decoded at each epoch shown as a unit-peak kernel density laid sideways, with the median ticked. All five are drawn in the one colour of the outward-open state.}
\label{fig:s_outward_five}
\end{center}

\clearpage
\begin{center}
\includegraphics[width=\textwidth,height=0.8\textheight,keepaspectratio]{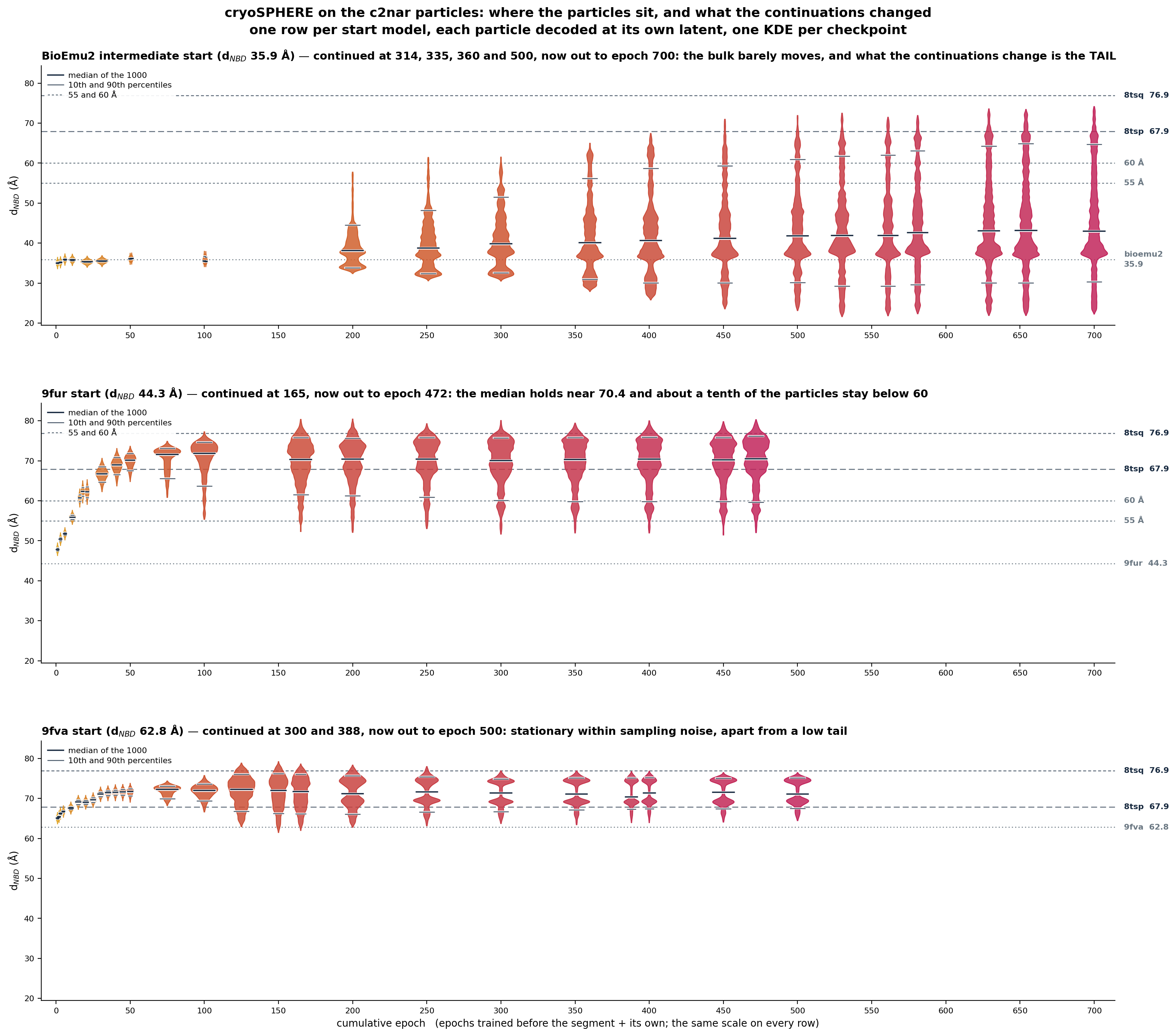}
\captionof{figure}{\textbf{CryoSPHERE on the inward-open class from three starting structures.}
The distribution of $d_\text{NBD}$ over the structures decoded for $1{,}000$ particles at each epoch shown, as a unit-peak kernel density laid sideways, with the median ticked across it and the 10th and 90th percentiles as two thinner ticks.
Rows: runs started from the BioEmu2 intermediate, from 9fur and from 9fva.
Colour runs from the gold of the intermediate state at the first decode to the crimson of the inward-open state at the last, so it carries progress and the state the run is read against.
Dashed and dotted lines mark 8tsq, 8tsp, the $55$ and $60$\,\AA{} rules and the starting structure, told apart by their labels.
}
\label{fig:s_cryosphere_inward}
\end{center}

\subsection{Controlled mixtures}

\begin{center}
\includegraphics[width=\textwidth,height=0.78\textheight,keepaspectratio]{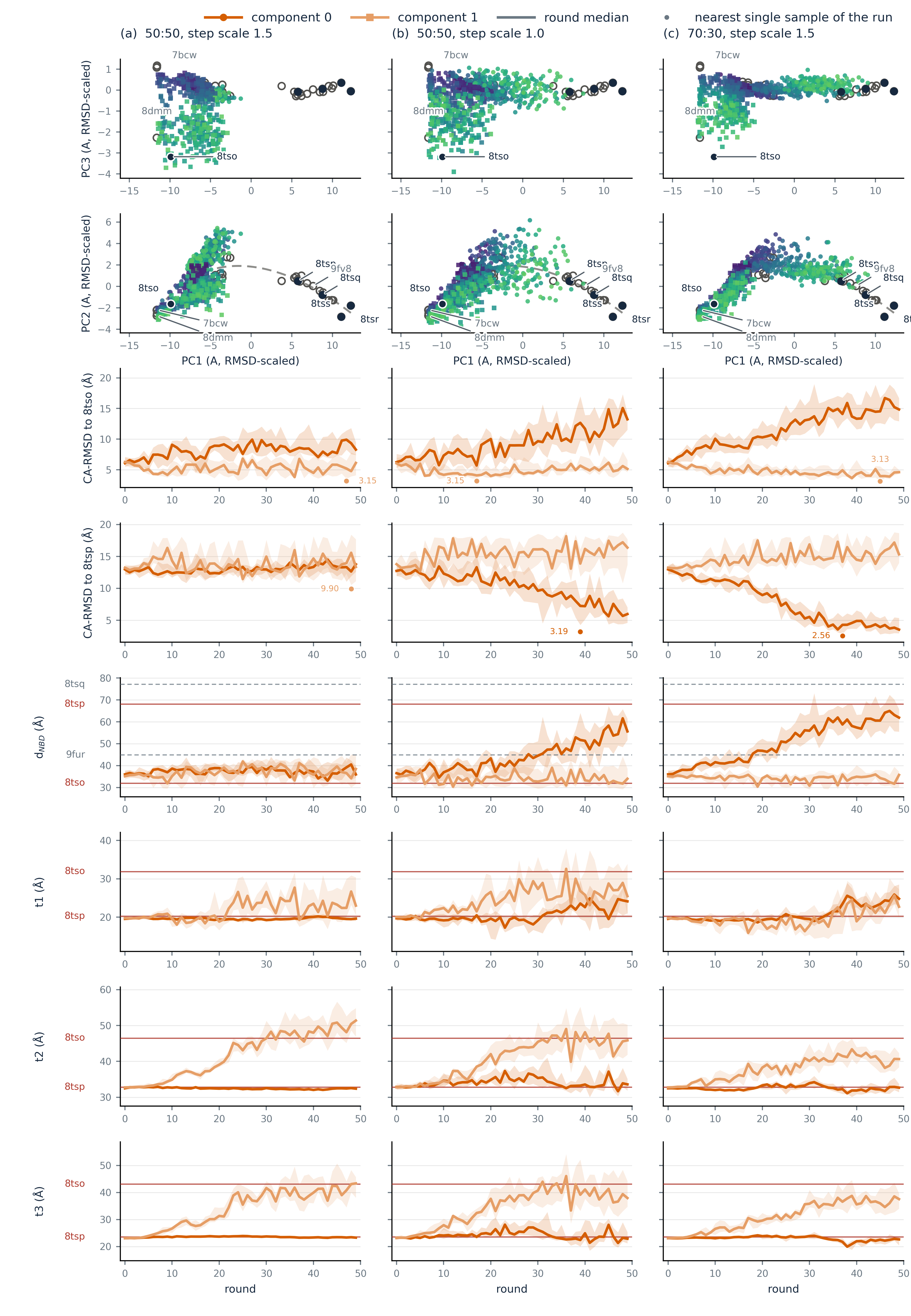}
\captionof{figure}{\textbf{Two components on controlled MsbA mixtures.}
BioEmu2 CryoEmu runs with two components on \textbf{(a)} the 50:50 mixture at step scale 1.5, \textbf{(b)} the 50:50 mixture at step scale 1.0 and \textbf{(c)} the 70:30 mixture at step scale 1.5, over rounds 0--49.
Top two rows: every sample on PC1 and PC3 and on PC1 and PC2, coloured by round, with the marker giving the component and deposited structures as circles; below, the component is the darker or lighter shade.
Rows below: C$\alpha$ RMSD to 8tso and 8tsp, with the nearest sample of the run marked, $d_\text{NBD}$ and the tip distances $t_1$, $t_2$ and $t_3$ against the round, with deposited values as horizontal lines.
Lines are the median over the 8 samples of a component in a round and bands the 10th to 90th percentiles.
}
\label{fig:4_mixtures}
\end{center}

\input{mixture_prec_recall_a6_20dec}

\begin{center}
\begin{minipage}{\textwidth}%
\centering
\includegraphics[width=\textwidth,height=\textheight,keepaspectratio]{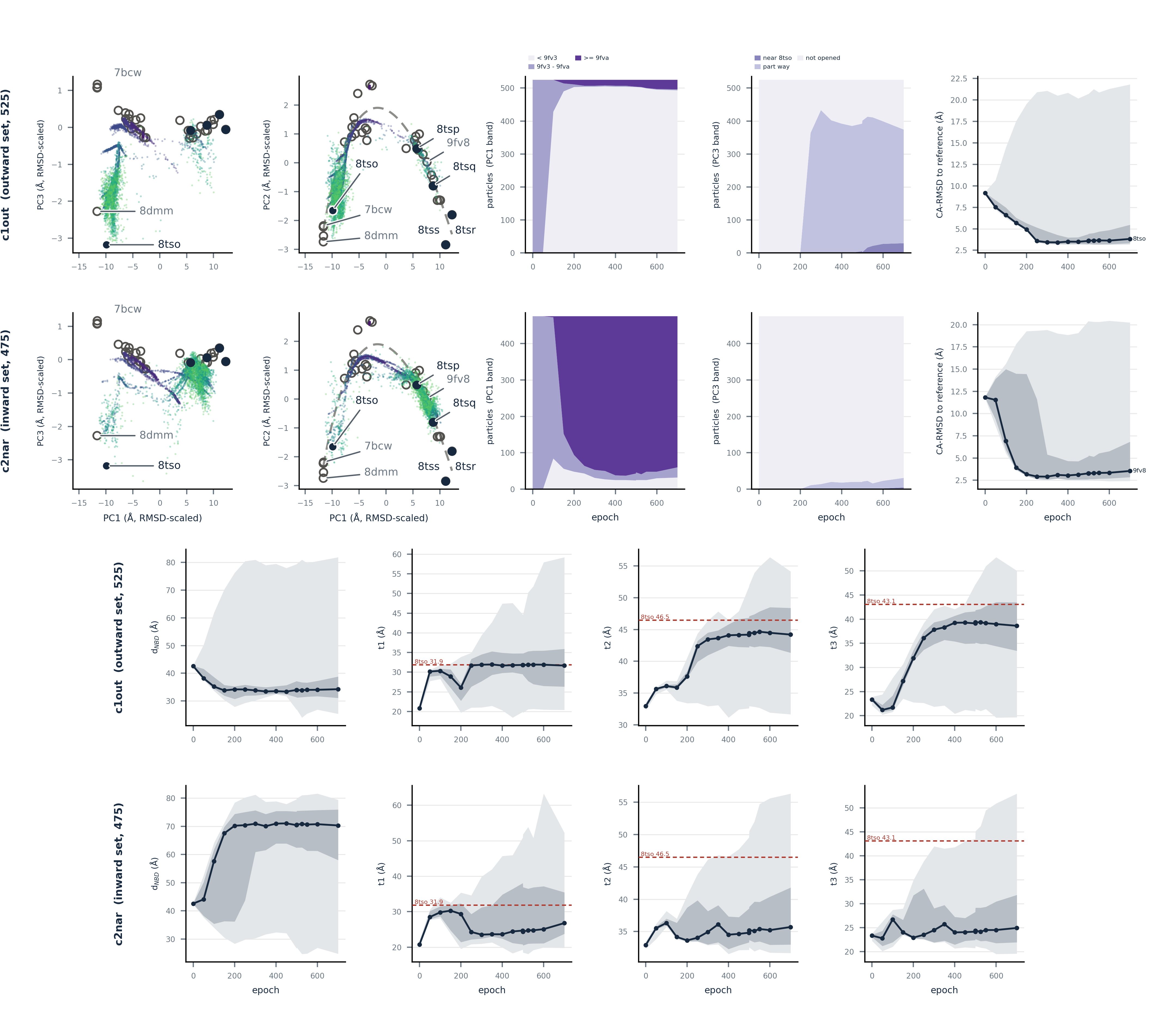}
\vspace{-10pt}%
\captionof{figure}{\textbf{CryoSPHERE on the 50:50 MsbA mixture.}
Structures decoded for $1{,}000$ particles at each epoch shown, split by the class each particle came from. Each block has a row for the outward-open particles (525) above a row for the inward-open particles (475).
Top block, from the left: the decoded structures on PC1 and PC3 and on PC1 and PC2, coloured by epoch, on the deposited structures (circles); the number of particles in each band of PC1, with band edges at 9fv3 and 9fva; the number in each band of PC3 (not opened, part way, near 8tso and past it); and C$\alpha$ RMSD to 8tso (outward-open row) and to 9fv8 (inward-open row). Bottom block: $d_\text{NBD}$ and the tip distances $t_1$, $t_2$ and $t_3$, with their values in 8tso dashed.
Lines are medians, dark bands the 10th to 90th percentiles and light bands the full range.
}
\label{fig:s_cryosphere_5050}
\end{minipage}
\end{center}

\clearpage %
\subsection{Further MsbA image processing}

\begin{center}
\makebox[\textwidth][c]{\includegraphics[width=\paperwidth,height=0.68\textheight,keepaspectratio]{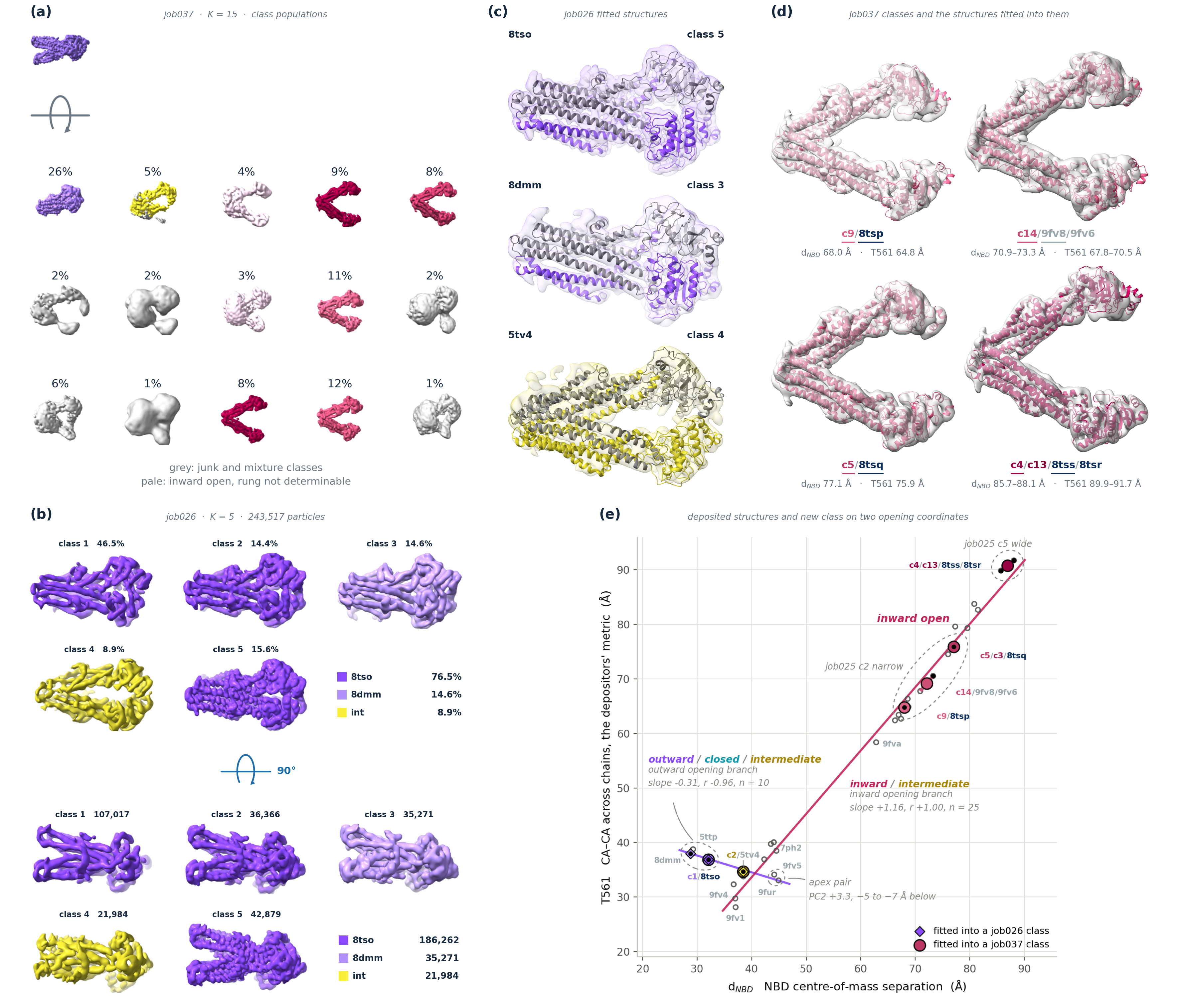}}
\captionof{figure}{\textbf{Further MsbA class maps and fitted structures.}
\textbf{(a)} The fifteen classes of RELION Class3D job037 on the full dataset, with each class's population above its map, taken from the job's own \texttt{run\_it050\_model.star}. Purple is the outward-open candidate and yellow the intermediate; the inward-open classes are coloured by the rung they were placed on (d), pale where the map is too poor to place one, and grey where the class is junk or a mixture. The outward-open class is shown again above the grid, turned about the axis drawn between the two views: its opening faces away in the view the grid uses.
\textbf{(b)} The five classes of job026 on the $243{,}517$ particles previously assigned to the outward-open state, in two views a rotation apart, with each class's population as a percentage (top) and as a particle count (bottom). The keys group the classes by the structure fitted into them in (c): three classes hold 8tso, one 8dmm \cite{lyu2022dmm} and one the intermediate.
\textbf{(c)} The deposited structures fitted into three of those classes, each in the map it was fitted to.
\textbf{(d)} Four job037 classes with the structures fitted into them, labelled with the class or classes, the structure or structures fitted into them, and the NBD centre-of-mass separation $d_\text{NBD}$ and the depositors' T561 C$\alpha$--C$\alpha$ distance, given as a range where more than one structure is named.
\textbf{(e)} Every deposited structure and every fitted class on those two coordinates. The two openings separate into branches with opposite slopes: inward opening moves both measures together ($+1.16$, $r$ $+1.00$, $n = 25$) and outward opening trades one against the other ($-0.31$, $r$ $-0.96$, $n = 10$). Diamonds are classes of job026 and circles classes of job037. Dashed rings group structures that sit together: the two job025 classes used elsewhere in this work, and the apex pair, which this plane does not separate.
}
\label{fig:s5_pca_maps_fits}
\end{center}

\subsection{SMEM on the unprocessed set}\label{sec:additional-smem}

\begin{center}
\includegraphics[width=\textwidth,keepaspectratio]{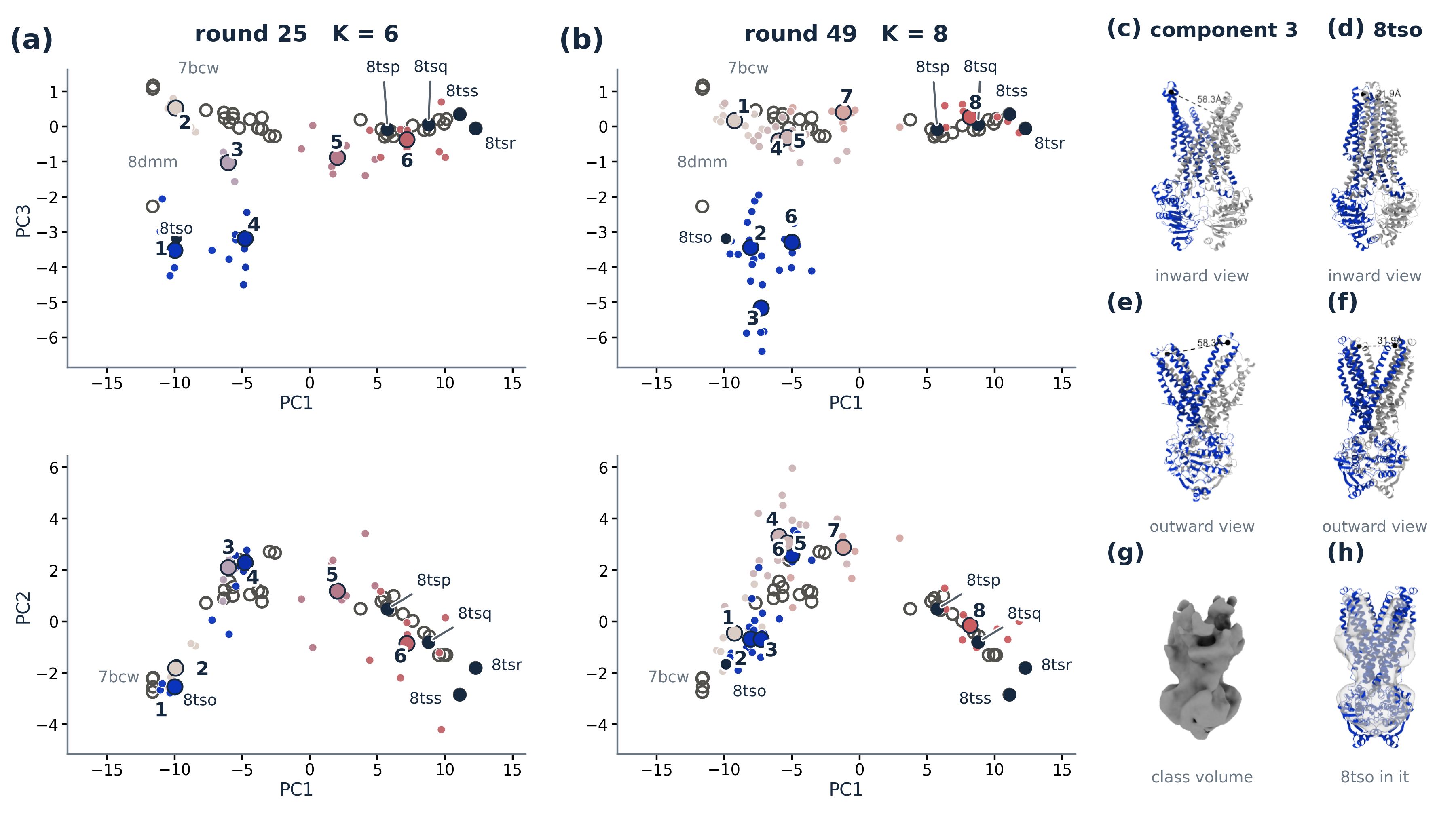}
\vspace{-16pt}%
\captionof{figure}{\textbf{The SMEM mixture on the unprocessed set at two rounds.}
Every sample of every component on the frame of Fig.~\ref{fig:3_single}b, with the deposited structures
behind them. Rows are planes and columns are rounds: PC1 against PC3 above and PC1 against PC2 below,
round 25 ($K = 6$) in \textbf{(a)} and round 49 ($K = 8$) in \textbf{(b)}. Small circles are samples and
large ones the median of their component, coloured on the two-ink $d_{\mathrm{NBD}}$ and PC3 scale of
Fig.~\ref{fig:6_j63_ensemble}. Components are
numbered within a round by ascending median PC1; round 49's $1$--$8$ are those of Table~\ref{tab:smem_components}
and Table~\ref{tab:smem_validation}. The two rounds are numbered by the same rule but independently,
and round 25's components are not those of round 49. The axes are grown to hold
the samples rather than the deposited set: on PC3 one component reaches $-6.4$ against a deposited floor
of $-3.18$, and on PC2 another $+6.0$ against $+2.72$.
\textbf{(c)--(h)} Round-49 component 3 in the left column and 8tso in the right, the deposited
outward-open structure its volume comes closest to.
\textbf{(c, d)} The component's own BioEmu2 sample 2 and 8tso, one chain blue and the other grey, with the
TM1--2 periplasmic gate $t_1$ (Sec.~\ref{sec:metrics}) measured on each: $58.3$\,\AA{} for the sample
against $31.9$\,\AA{} for 8tso. That figure is for the one sample drawn; the component's median over its
eight samples is $43.4$\,\AA{} (Table~\ref{tab:smem_components}), wider than 8tso either way.
\textbf{(e, f)} The same two turned $90^\circ$.
\textbf{(g)} The component's \textit{ab initio} class volume and \textbf{(h)} the same volume with 8tso
rigidly fitted into it (Sec.~\ref{sec:metrics-volfit}). The component's own sample fits that volume better
than any deposited structure does (Table~\ref{tab:smem_validation}).}
\label{fig:supp_smem}
\end{center}

Table~\ref{tab:smem_components} lists the components of the run of Sec.~\ref{sec:unprocessed-ensemble} at
its last round, and the states they were called. Table~\ref{tab:smem_validation} fits deposited structures and
the components' own samples into volumes reconstructed from the particles of each component at round 49.

\input{smem_j63_fullem_r49_27dec}

\input{smem_validation_24dec}

\clearpage %
\section{Alternatives considered and not adopted}\label{sec:alternatives}

The approaches of this section were steps on the way to the method of Appendix~\ref{sec:methods}. They use
the likelihood of Appendix~\ref{sec:like}, but none is part of CryoEmu and none is used in the runs of
Sec.~\ref{sec:results}.

\subsection{Likelihood-only SGD on coordinates}\label{sec:sgdopt}\label{sec:sgd-validation}

\paragraph{Method.} Because the likelihood is differentiable in the coordinates, a structure can be
optimised against the images directly, with no generative model, as in CryoJAX-EO \cite{cryojaxEnsemble}
without its molecular dynamics. For one structure the energy over a batch of $B$ images is
$E(x) = -\tfrac{1}{B}\sum_{i}\log p(Y_i \mid x)$. For $J$ structures with weights $\pi_j$ it is the mixture
$-\tfrac{1}{B}\sum_i \logsumexp_j\big(\log\pi_j + \log p(Y_i \mid x_j)\big)$, whose gradient weights each
image by the responsibility of structure $j$ for it, $\softmax_j\big(\log\pi_j + \log p(Y_i \mid x_j)\big)$,
and whose weights are those that maximise it for the structures in hand. Nothing in the images keeps the coordinates
physical, so two restraints are added,
\begin{equation}
E_{\text{SGD}}(x) = E(x)
  \;+\; \lambda_{\text{cb}}\sum_{h=1}^{H}\sum_a \big(d^{h}_a(x) - d^{h}_a(x^{(0)})\big)^2
  \;+\; \lambda_{\text{cl}}\sum_{(a,b)} \operatorname{softplus}\big(r_0 - r_{ab}(x)\big),
\label{eq:sgdphys}
\end{equation}
where $d^h_a$ is the distance between backbone atoms $h$ residues apart, restrained to its value in the
starting structure $x^{(0)}$ for $h$ up to $H\approx7$, and the last term penalises atom pairs closer than a
contact distance $r_0$. The coordinates then follow $x \leftarrow x - \eta\,\nabla_x E_\text{SGD}$ with a
new batch of images at every step.

\paragraph{What it showed.} On the $211{,}952$ narrow inward-open MsbA particles, runs from a closed
structure failed. A mixture of two structures with at least one in the intermediate state worked best: one
structure opened to $d_\text{NBD}=72.9$\,\AA{}, within $7$\,\AA{} C$\alpha$ RMSD of 8tsp and 8tsq, while its
weight rose and the likelihood improved (Fig.~\ref{fig:s4_c2nar_ctrls}a). A density with one Gaussian per
residue at the C$\alpha$ atom got there faster than the all-atom density. The images therefore carry enough
signal to drive a large conformational change, but the structures lost secondary structure and accumulated
clashes, which is what a generative model is needed for.

\subsection{Coordinate guidance}\label{sec:coord}\label{sec:strong-guidance}

\paragraph{Method.} The same gradient can be applied inside diffusion sampling as backward universal
guidance \cite{bansal2024universal}, the mechanism that Boltz uses for its physicality potentials
\cite{boltz1,boltz2}; CryoBoltz guides towards density maps in a similar way \cite{cryoboltz}. At each
guided diffusion step the denoiser's prediction $\hat x_j$ of every sample is moved down the energy $E$ for
a few steps, and the move is carried into the next noisy structure. With $30$
diffusion steps, guidance was useful only in a window of diffusion time from $0.7$ to $0.4$: earlier, the
noise is too high to commit to a conformation, and later, only local detail changes. The guidance weight
$\lambda_s$ was tapered exponentially through the window.

\paragraph{What it showed.} With Boltz2 on the narrow inward-open MsbA particles and 5 guidance steps per diffusion step, guidance alone
opened the NBDs for only some samples: the median $d_\text{NBD}$ was $37.9$\,\AA{} at $U=4$ gradient steps per guidance step and
$41.0$\,\AA{} at $U=6$ gradient steps per guidance step, with $8\%$ and $21\%$ of samples past $55$\,\AA{}
(Fig.~\ref{fig:s4_c2nar_ctrls}b). Stronger guidance also damaged structures: at 6 gradient steps per guidance step, chain swaps rose
from 1 to 20 of 480 samples, and five of $24$ samples had more than
$320$ atom pairs closer than $2.0$\,\AA{} and helix and sheet content fell as low as $61.2\%$, against
$74.8\%$ and $70.9\%$ for 8tsp and 8tsq. On the outward-open particles, guidance alone brought some samples
within $3$\,\AA{} of 8tso but overshot readily (Fig.~\ref{fig:s4_outward}). Guidance thus moves individual
samples and not the distribution they are drawn from. Adding rounds of updates to the pair representation
moved the whole distribution: both settings reached about $70$\,\AA{} within three to five rounds and
stayed there, with $100\%$ and $96\%$ of samples past $55$\,\AA{} at round 19, so the extra gradient steps
bought nothing that survived the updates. The same held at 3 gradient steps per guidance step for both models
(Fig.~\ref{fig:s4_c2nar_ctrls}c--d), and lowering the guidance to zero gave the same result over more
rounds, which is the method of Appendix~\ref{sec:methods}.

\begin{center}
\makebox[\textwidth][c]{\includegraphics[width=\paperwidth,height=0.8\textheight,keepaspectratio]{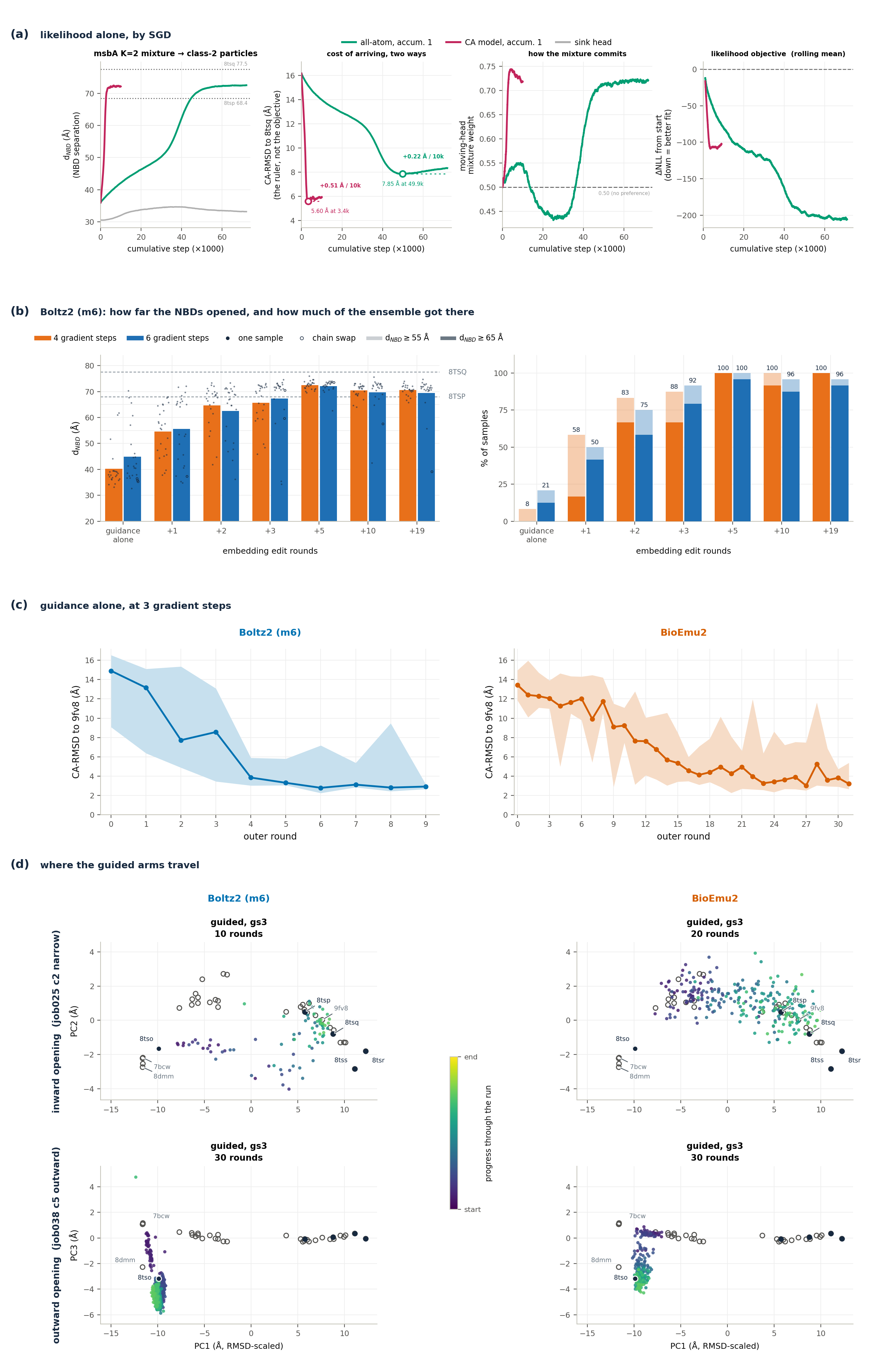}}
\vspace{-12pt}%
\captionof{figure}{\textbf{Earlier approaches on single MsbA classes.}
\textbf{(a)} Likelihood-only SGD (Sec.~\ref{sec:sgdopt}) on the narrow inward-open particles with two
structures, for the all-atom and C$\alpha$ densities. From left to right: $d_\text{NBD}$ with the values of
8tsq and 8tsp marked; C$\alpha$ RMSD to 8tsq; weight of the moving structure; change in negative
log-likelihood from the start.
\textbf{(b)} Coordinate guidance (Sec.~\ref{sec:coord}) with Boltz2 at four and six gradient steps per
guidance step, 24 samples per round, alone and then after rounds of updates to the pair representation.
Left: $d_\text{NBD}$; bars, the mean of the round; points, the samples (hollow, chain-swapped: 1 of 480 at
four steps and 20 of 480 at six). Right: percentage of samples with $d_\text{NBD}$ of at least $55$\,\AA{}
(pale) and $65$\,\AA{} (solid).
\textbf{(c)} Guidance at three gradient steps followed by rounds of updates: C$\alpha$ RMSD to 9fv8 per
round for edited Boltz2 (left) and edited BioEmu2 (right); line, median; band, range over samples.
\textbf{(d)} The runs of (c) projected onto the principal components of the deposited structures, coloured
by progress, for the inward-open (top) and outward-open (bottom) particles.
}
\label{fig:s4_c2nar_ctrls}
\end{center}

\begin{center}
\includegraphics[width=\textwidth]{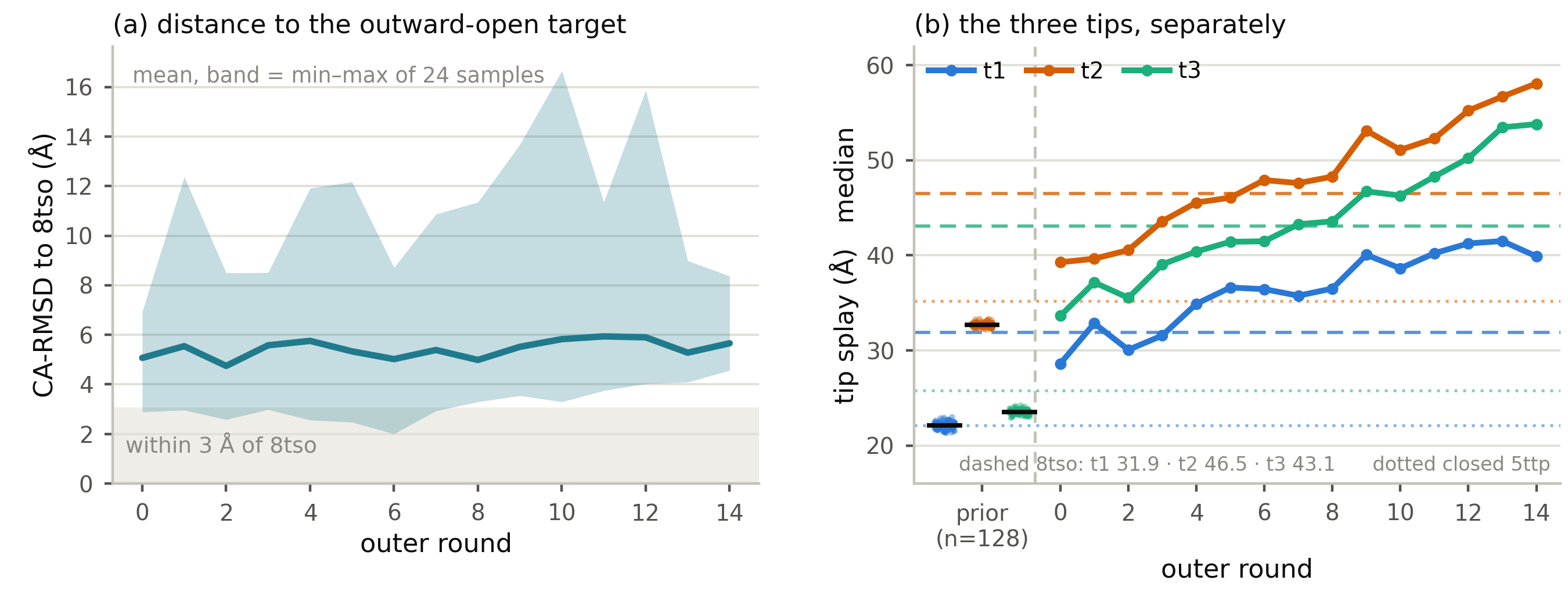}
\vspace{-26pt}%
\captionof{figure}{\textbf{Coordinate guidance with Boltz2 on the outward-open MsbA particles.}
Rounds of optimisation of the pair representation with coordinate guidance on, $24$ samples per round.
\textbf{(a)} C$\alpha$ RMSD to 8tso: the mean of each round (line) and the range of its samples (band); the
shaded region is within $3$\,\AA{}. Of the $360$ samples, $2.8\%$ are within $3$\,\AA{}.
\textbf{(b)} The median of each tip distance in each round (Sec.~\ref{sec:metrics}), after the $128$
base Boltz2 samples (left). Dashed lines are the values of 8tso and dotted lines those of the closed 5ttp.
All three distances begin below those of 8tso and end above them. The image model has no detergent
belt, so density of the micelle can favour tips that move further apart.}
\label{fig:s4_outward}
\end{center}

\subsection{Physics potentials}\label{sec:potentials}

Under strong guidance, backbone torsions and secondary structure can depart from what is expected of a
protein, as above. We provide two potentials for such settings, usable both in guidance and as extra terms
of the loss on the pair representation. The first is a van der Waals overlap term between atoms of the same
chain, which BioEmu2 has and Boltz2 lacks; ours follows Boltz2's term between chains and leaves out
sequence neighbours. The second is a Ramachandran term,
\begin{equation}
R_{\text{rama}}(x) = \sum_{a} M_{c(a)}\big(\phi_a(x),\, \psi_a(x)\big),
\label{eq:rama_potential}
\end{equation}
summed over the residues $a$ that have both backbone torsions $\phi_a$ and $\psi_a$, where $c(a)$ is the
class of the residue (general, glycine, proline or pre-proline) and $M_c$ is the negative logarithm of the
torsion density of that class in the Top500 set of high-resolution structures \cite{lovell2003}, read by
periodic bilinear interpolation. These densities were derived for structure validation
\cite{chen2010molprobity} and are used in refinement \cite{headd2012,emsley2010coot}. The term refers to no
starting structure, so it allows secondary structure to remodel between populated regions. Added to the
loss on the pair representation, it reduced the loss of secondary structure seen under guidance, where
poor samples appear from the first rounds, without removing it (Fig.~\ref{fig:s_rama_ss}a,b). With the
method of Appendix~\ref{sec:methods} and neither potential, edited Boltz2 lost secondary structure at later rounds,
and edited BioEmu2 was more robust, with every sample above $70\%$ over the $50$ rounds
(Fig.~\ref{fig:s_rama_ss}c--f). The runs of Sec.~\ref{sec:results} therefore use neither potential.

\begin{center}
\includegraphics[width=0.86\textwidth]{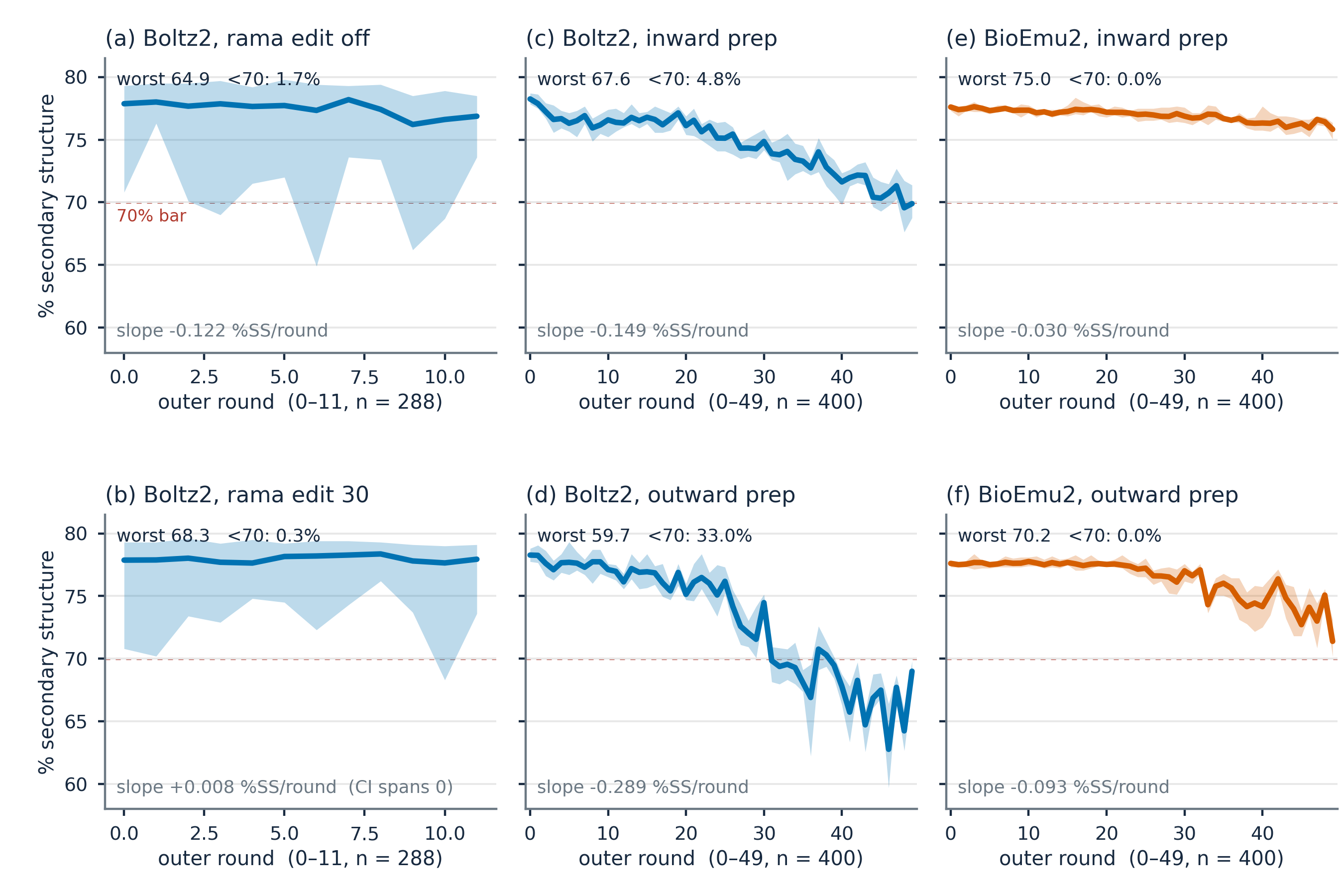}
\vspace{-12pt}%
\captionof{figure}{\textbf{Secondary structure over rounds, and the Ramachandran term.}
Percentage of residues in helix or sheet in each round: the mean (line) and the range of the round's samples
(band), with the lowest sample, the percentage of samples below $70\%$ (the dashed line marks $70\%$) and the
fitted slope.
\textbf{(a, b)} Boltz2 with coordinate guidance on the outward-open particles, without and with the
Ramachandran term of Eq.~\eqref{eq:rama_potential} in the loss on the pair representation ($24$ samples per
round). The term raised the lowest sample from $64.9\%$ to $68.3\%$ and lowered the samples below $70\%$ from
$1.7\%$ to $0.3\%$. These two panels compare with each other only, as the others have no guidance.
\textbf{(c--f)} Single-class runs with no guidance and no potential, under the settings of
Table~\ref{tab:run_settings} ($50$ rounds of $8$ samples): edited Boltz2 (c, d) and edited BioEmu2 (e, f) on the inward-open (top) and outward-open (bottom)
particles. Edited Boltz2 lost secondary structure over the rounds, with $4.8\%$ and $33.0\%$ of samples below
$70\%$. The mean of edited BioEmu2 also fell, more slowly, and none of its samples was below $70\%$.}
\label{fig:s_rama_ss}
\end{center}

%% file: run_settings_a2_27dec.tex
\begin{table}[H]
\centering\footnotesize
\caption{Settings of the CryoEmu runs. Samples per component and images per M step are per component; Rounds: the rounds up to the last one that any table or figure of the paper reads, counted from round 0 (a run may have gone on past it). The images over all M steps are the images per M step times the rounds (one M step per round). The number of components is fixed in every run except the SMEM run, which starts from one and changes it by split and merge (maximum $100$); for it, $\lambda = -\log(1-p_K)$ is the cost in nats of each extra component under the geometric prior $p_K$ on the number of components. The step scale is the model default ($1.5$) unless a row states it.}
\label{tab:run_settings}
\resizebox{\columnwidth}{!}{%
\begin{tabular}{llrrrrrr}
\toprule
Particles & Model & \shortstack[r]{Components\\at start} & $\lambda$ ($p_K$) & Rounds & \shortstack[r]{Samples per\\component} & \shortstack[r]{Images per\\M step} & \shortstack[r]{Images over\\all M steps} \\
\midrule
UvrA, conformation 1 or 2 (full A) & Boltz2 & 1 & -- & 30 & 8 & 128 & $3{,}840$ \\
UvrA, 50:50 mixture (abasic N) & Boltz2 & 2 & -- & 80 & 8 & 128 & $10{,}240$ \\
UvrA, 50:50 mixture (abasic N) & BioEmu2 & 1 & -- & 20 & 24 & 512 & $10{,}240$ \\
\midrule
MsbA, inward-open or outward-open class & Boltz2 & 1 & -- & 50 & 8 & 128 & $6{,}400$ \\
MsbA, inward-open or outward-open class & BioEmu2 & 1 & -- & 50 & 8 & 128 & $6{,}400$ \\
MsbA, 50:50 mixture, step scale 1.0 & BioEmu2 & 2 & -- & 80 & 8 & 128 & $10{,}240$ \\
MsbA, 50:50 mixture & BioEmu2 & 2 & -- & 50 & 8 & 128 & $6{,}400$ \\
MsbA, 70:30 mixture & BioEmu2 & 2 & -- & 50 & 8 & 128 & $6{,}400$ \\
MsbA, J63 unprocessed set (SMEM) & BioEmu2 & 1 & 0 & 50 & 8 & 128 & $6{,}400$ \\
\bottomrule
\end{tabular}
}
\end{table}

%% file: uvra_bend_appendix_b512only_27dec.tex
\begin{table*}[t]
\centering\footnotesize\setlength{\tabcolsep}{4pt}
\caption{DNA bend (degrees) of the main-table UvrA rows. Bend is undefined on a broken duplex, so every statistic is over the intact samples of the row's own rounds (the rounds read for Table~\ref{tab:uvra}, given in Sec.~\ref{sec:methods-cryoemu-runs}; the base models use all 24 samples of round 0); intact/drawn gives both counts. The bend columns are the median, the 10th--90th percentile range and the share of intact samples between 10 and 40 degrees. The rotation columns are the between-active rotation ($\theta_{\parallel}$ of Eq.~\ref{eq:uvra_rotations}: the rotation of protomer B relative to 9GXQ along the 9GXQ-to-9GXR axis, between the two active states) and the to-active rotation ($\theta_{\perp}$: the remainder, away from that axis, which is zero for the two active states and large for the basal 9GXP), each as median with 10th--90th percentile range over the same intact samples; (between-active, to-active) is (0, 0) for 9GXQ, (26.1, 0) for 9GXR and (29.1, 26.5) for 9GXP. The experimental rows are the deposited models (one structure each, so no spread).}\label{tab:uvra_bend}
\resizebox{\textwidth}{!}{%
\begin{tabular}{lccccccccc}
\toprule
 & & \multicolumn{3}{c}{DNA bend ($^\circ$)} & \multicolumn{2}{c}{Between-active rotation ($^\circ$)} & \multicolumn{2}{c}{To-active rotation ($^\circ$)} \\
\cmidrule(lr){3-5}\cmidrule(lr){6-7}\cmidrule(lr){8-9}
Row & Intact / drawn & Median & 10th--90th pct. & Within 10--40$^\circ$ (\%) & Median & 10th--90th pct. & Median & 10th--90th pct. \\
\midrule
\multicolumn{9}{l}{\emph{Experimental structures}} \\
9GXP & 1/1 (100\%) & 1.7 & -- & 0 & 29.1 & -- & 26.5 & -- \\
9GXQ & 1/1 (100\%) & 23.2 & -- & 100 & 0.0 & -- & 0.0 & -- \\
9GXR & 1/1 (100\%) & 17.2 & -- & 100 & 26.1 & -- & 0.0 & -- \\
\midrule
\multicolumn{9}{l}{\emph{Base models}} \\
Boltz2, full A & 23/24 (96\%) & 7.3 & 1.5--15.8 & 35 & 24.5 & 20.7--28.1 & 2.6 & 0.5--5.4 \\
Boltz2, abasic N & 23/24 (96\%) & 13.9 & 3.9--17.6 & 74 & 25.9 & 23.2--29.0 & 2.8 & 0.4--5.1 \\
BioEmu2, abasic N, structure mode & 19/24 (79\%) & 34.9 & 11.7--71.0 & 53 & 21.2 & 15.8--39.5 & 6.2 & 2.1--23.4 \\
\midrule
\multicolumn{9}{l}{\emph{CryoEmu, single class}} \\
Boltz2, full A, 9GXQ & 74/80 (92\%) & 20.9 & 10.0--26.3 & 89 & 3.3 & -2.6--10.1 & 3.1 & 1.2--6.3 \\
Boltz2, full A, 9GXR & 73/80 (91\%) & 16.9 & 7.3--22.1 & 81 & 27.8 & 23.0--32.0 & 2.1 & 0.8--4.6 \\
\midrule
\multicolumn{9}{l}{\emph{CryoEmu, 50:50 mixture}} \\
\settowidth{\dimen0}{BioEmu2, }\makebox[\dimen0][l]{Boltz2, }K=2, abasic N, comp 1 & 76/80 (95\%) & 17.6 & 5.3--24.1 & 80 & 9.3 & 1.6--15.5 & 3.2 & 1.2--7.1 \\
\settowidth{\dimen0}{BioEmu2, }\makebox[\dimen0][l]{Boltz2, }K=2, abasic N, comp 0 & 75/80 (94\%) & 19.1 & 9.2--24.8 & 85 & 24.8 & 20.8--29.1 & 2.2 & 0.7--8.2 \\
BioEmu2, K=1, abasic N & 193/240 (80\%) & 31.4 & 6.0--62.0 & 44 & 21.5 & 10.4--43.4 & 5.6 & 1.0--22.2 \\
\bottomrule
\end{tabular}}
\end{table*}

%% file: prior_tables_a1.tex
\begin{table}[H]
\centering\scriptsize\setlength{\tabcolsep}{2pt}
\caption{Base model priors for the MsbA dimer, with the reference structures. $d_{\mathrm{NBD}}$ is the mean (min--max) and the other columns the median (min--max) over the $n$ samples. Swaps: samples with the two chains swapped. C$\alpha$ RMSD (\AA) to 8tso (outward open), 8tsq (inward open), 7bcw (closed) and 9fv3 (intermediate).}\label{tab:priors_a1}
\resizebox{\textwidth}{!}{%
\begin{tabular}{lrrrrrrrrrrrrr}
\toprule
 & Step scale & Steps & $n$ & MolProb. & Swaps & $d_{\mathrm{NBD}}$ & $t_1$ & $t_2$ & $t_3$ & RMSD 8tso & RMSD 8tsq & RMSD 7bcw & RMSD 9fv3 \\
\midrule
8tso (outward open) & -- & -- & 1 & 1.32 & 0 & 32.0 & 31.9 & 46.5 & 43.1 & 0.0 & 19.4 & 4.7 & 6.4 \\
8tsp (inward open) & -- & -- & 1 & 1.70 & 0 & 67.9 & 20.3 & 32.8 & 23.6 & 16.4 & 3.7 & 17.9 & 12.0 \\
8tsq (inward open) & -- & -- & 1 & 1.82 & 0 & 76.9 & 19.2 & 32.8 & 23.7 & 19.4 & 0.0 & 20.9 & 15.3 \\
7bcw (closed) & -- & -- & 1 & 1.74 & 0 & 28.9 & 21.8 & 31.9 & 23.1 & 4.7 & 20.9 & 0.0 & 7.2 \\
9fv3 (intermediate) & -- & -- & 1 & 1.75 & 0 & 38.5 & 20.1 & 33.7 & 22.8 & 6.4 & 15.3 & 7.2 & 0.0 \\
\midrule
Boltz2, full MSA & -- & 30 & 128 & 1.80 (1.69--2.07) & 0 & 28.2 (27.7--28.7) & 22.1 (21.4--23.0) & 32.7 (32.2--33.4) & 23.5 (22.9--24.3) & 4.4 (4.3--4.5) & 21.1 (20.9--21.2) & 1.6 (1.4--1.8) & 7.2 (7.0--7.4) \\
Boltz2, subsampled MSA, best draws & -- & 30 & 128 & 1.86 (1.69--2.06) & 0 & 29.6 (27.8--35.5) & 23.1 (21.0--25.0) & 32.8 (31.9--34.3) & 23.5 (22.6--24.5) & 4.3 (4.0--6.4) & 20.8 (16.4--21.1) & 2.0 (1.5--7.1) & 6.9 (2.7--7.2) \\
Boltz2, subsampled MSA, other draws & -- & 30 & 384 & 1.86 (1.74--2.14) & 2 & 28.9 (27.8--32.2) & 23.1 (21.0--26.7) & 32.7 (29.9--34.3) & 23.2 (13.6--24.2) & 4.2 (4.0--23.4) & 20.8 (18.3--32.8) & 1.8 (1.5--21.6) & 6.9 (4.9--23.7) \\
\midrule
BioEmu2 structure mode, subsampled MSA & 1.0 & 30 & 24 & 2.83 (2.65--2.97) & 0 & 28.9 (28.4--29.9) & 21.1 (20.0--21.8) & 31.9 (31.2--32.8) & 23.2 (22.1--23.9) & 4.4 (4.3--4.5) & 20.7 (20.4--20.9) & 1.6 (1.4--1.8) & 6.8 (6.6--6.9) \\
BioEmu2 structure mode, full MSA & 1.0 & 30 & 32 & 2.79 (2.63--2.95) & 0 & 35.7 (30.7--39.1) & 19.9 (18.7--20.5) & 32.8 (31.7--34.6) & 23.1 (22.5--24.1) & 6.2 (4.3--8.7) & 16.4 (15.0--19.1) & 6.7 (3.2--9.6) & 3.0 (2.4--4.9) \\
BioEmu2 structure mode, full MSA & 1.5 & 30 & 32 & 2.63 (2.57--2.70) & 0 & 36.0 (33.7--38.3) & 19.6 (18.9--20.2) & 32.6 (32.0--33.5) & 23.0 (22.6--23.4) & 6.4 (4.6--7.4) & 16.2 (15.2--17.6) & 7.1 (4.4--8.3) & 2.8 (2.2--3.6) \\
BioEmu2 structure mode, full MSA & 1.5 & 200 & 24 & 2.64 (2.52--2.75) & 0 & 36.7 (34.4--39.5) & 19.5 (19.1--20.0) & 32.6 (32.1--33.2) & 22.9 (22.6--23.4) & 6.7 (6.0--8.3) & 15.9 (14.7--16.8) & 7.4 (6.5--9.3) & 2.9 (2.4--4.2) \\
\midrule
BioEmu2 MD equilibrium, subsampled MSA & 1.0 & 30 & 24 & 2.28 (2.14--2.58) & 0 & 30.4 (29.1--32.3) & 20.4 (18.2--23.8) & 32.1 (31.1--33.6) & 23.1 (19.9--24.2) & 4.7 (4.1--5.6) & 20.3 (18.5--21.0) & 2.7 (1.9--5.9) & 6.6 (4.8--7.3) \\
BioEmu2 MD equilibrium, full MSA & 1.0 & 30 & 32 & 2.30 (2.03--2.50) & 0 & 31.5 (28.9--38.5) & 19.8 (18.4--21.5) & 33.1 (31.8--34.7) & 23.4 (22.2--25.2) & 4.6 (4.0--8.7) & 18.9 (16.4--20.2) & 4.7 (2.7--9.8) & 5.0 (4.2--6.2) \\
BioEmu2 MD equilibrium, full MSA & 1.5 & 30 & 32 & 1.13 (1.00--1.19) & 0 & 31.1 (29.4--32.7) & 19.7 (19.1--20.2) & 33.0 (32.2--33.5) & 23.1 (22.7--23.8) & 4.5 (3.9--5.5) & 18.7 (18.1--19.9) & 4.6 (2.7--5.9) & 4.5 (4.1--5.8) \\
BioEmu2 MD equilibrium, full MSA & 1.0 & 200 & 32 & 2.28 (1.97--2.49) & 0 & 31.7 (29.1--39.1) & 19.9 (18.8--21.7) & 33.1 (31.7--33.9) & 23.3 (22.3--24.0) & 5.0 (4.2--9.1) & 18.8 (16.2--20.0) & 5.2 (3.1--10.1) & 4.8 (4.2--5.9) \\
\bottomrule
\end{tabular}}
\end{table}

%% file: mixture_prec_recall_a6_20dec.tex
\begin{center}\footnotesize\setlength{\tabcolsep}{3pt}
\begin{minipage}[c]{0.71\textwidth}\centering
\begin{tabular}{llccccc}
\toprule
 & & \multicolumn{2}{c}{Inward-open class} & \multicolumn{2}{c}{Outward-open class} & \\
\cmidrule(lr){3-4}\cmidrule(lr){5-6}
Method & Rounds/epoch & Precision $\uparrow$ & Recall $\uparrow$ & Precision $\uparrow$ & Recall $\uparrow$ & Accuracy $\uparrow$ \\
\midrule
BioEmu2 CryoEmu & rounds 70--79 & 0.81 & 0.73 & 0.75 & 0.84 & 0.78 \\
CryoSPHERE & epoch 100 & 0.92 & 0.63 & 0.72 & 0.95 & 0.79 \\
CryoSPHERE & epoch 499 & 0.96 & 0.93 & 0.93 & 0.96 & 0.95 \\
\bottomrule
\end{tabular}
\end{minipage}\hfill
\begin{minipage}[c]{0.27\textwidth}
\hyphenpenalty=10000 \exhyphenpenalty=10000 \emergencystretch=2em
\captionof{table}{Separation of the two classes of the MsbA 50:50 mixture. Each image is assigned to its most probable component (CryoEmu, median over the band) or latent cluster (CryoSPHERE) and compared with the class it came from. Chance accuracy is 0.50.}\label{tab:mixture_a6}
\end{minipage}
\end{center}

%% file: smem_j63_fullem_r49_27dec.tex
\begin{table*}[t]
\centering\footnotesize\setlength{\tabcolsep}{4pt}
\caption{J63 unprocessed set, SMEM with full EM (BioEmu2, K=1 start, held-out judge with rollback, mass-normalised M step). One row per component live at the last round of the run (K = 8; 8 samples per component, so the percentiles rest on 8 values; no bands). Median and 10th--90th percentile $d_{\mathrm{NBD}}$ (\AA); No. is the component number of the SMEM figure. State is read from the median $d_{\mathrm{NBD}}$ and the three tip distances. The ladder comes first, from closed to inward open, then, below the dotted rule, the components whose periplasmic tips have splayed; within a state, components are in order of median PC1, the order of the figure's numbers. The last block gives the deposited structures for comparison: $d_{\mathrm{NBD}}$, tip distances and PC scores of the deposited model itself (one value, no spread), with the state read the same way.}\label{tab:smem_components}
\begin{tabular}{llrcrrrrrr}
\toprule
No. & State & Median & 10th--90th & $t_1$ & $t_2$ & $t_3$ & PC1 & PC2 & PC3 \\
\midrule
1 & outward opening & 31.5 & 28.7--35.6 & 17.8 & 42.2 & 29.6 & -9.3 & -0.4 & 0.2 \\
4 & narrow intermediate & 38.2 & 34.1--42.2 & 16.5 & 31.1 & 25.3 & -6.0 & 3.3 & -0.4 \\
5 & intermediate & 38.0 & 32.4--49.6 & 25.0 & 30.0 & 23.3 & -5.4 & 3.1 & -0.3 \\
7 & wide intermediate & 49.5 & 41.5--54.2 & 21.8 & 32.9 & 21.6 & -1.2 & 2.9 & 0.4 \\
8 & inward open & 76.9 & 70.2--85.1 & 25.4 & 31.8 & 23.4 & 8.2 & -0.1 & 0.3 \\
\hdashline[0.4pt/1.2pt]
2 & outward open & 34.2 & 31.2--36.0 & 41.7 & 50.3 & 43.0 & -8.1 & -0.7 & -3.4 \\
3 & wider outward open & 36.2 & 34.9--37.8 & 43.4 & 65.1 & 60.5 & -7.3 & -0.7 & -5.2 \\
6 & wider outward open & 38.0 & 33.1--39.9 & 18.9 & 54.8 & 45.9 & -5.0 & 2.6 & -3.3 \\
\midrule
\multicolumn{10}{l}{\emph{Deposited structures}} \\
7bcw & closed & 28.9 & -- & 21.8 & 31.9 & 23.1 & -11.6 & -2.2 & 1.1 \\
9fv3 & narrow intermediate & 38.5 & -- & 20.1 & 33.7 & 22.8 & -5.7 & 1.3 & 0.2 \\
9fur & wide intermediate & 44.9 & -- & 19.8 & 32.5 & 23.0 & -2.6 & 2.7 & -0.3 \\
9fva & inward open & 62.8 & -- & 20.2 & 33.4 & 23.4 & 3.8 & 0.5 & 0.2 \\
8tsp & inward open & 67.9 & -- & 20.3 & 32.8 & 23.6 & 5.8 & 0.5 & -0.1 \\
8tsq & inward open & 76.9 & -- & 19.2 & 32.8 & 23.7 & 8.8 & -0.8 & 0.1 \\
8tss & inward open & 85.5 & -- & 19.4 & 32.9 & 24.0 & 11.1 & -2.8 & 0.4 \\
8tsr & inward open & 88.0 & -- & 19.8 & 32.7 & 24.0 & 12.3 & -1.8 & 0.0 \\
\hdashline[0.4pt/1.2pt]
8tso & outward open & 32.0 & -- & 31.9 & 46.5 & 43.1 & -9.9 & -1.7 & -3.2 \\
\bottomrule
\end{tabular}
\end{table*}

%% file: smem_validation_24dec.tex
\begin{table*}[t]
\centering\footnotesize\setlength{\tabcolsep}{4pt}
\caption{Fit of structures into the \textit{ab initio} class volumes of the J63 full-EM components at round 49. Each component's particles were classified by its own structures and reconstructed in CryoSPARC (job and class given); each volume was contoured to a fixed protein-enclosing volume of $2.4\times10^5$~\AA$^3$ and structures were rigidly fitted in ChimeraX (resolution 12~\AA, 150 random starts). Corr.\ is the correlation about the mean of the best fit and Incl.\ the fraction of atoms of the structure inside the contour at that pose. Structure is a deposited model, or ``sample'' for the BioEmu2 sample of the component with the best correlation (of its 8); Best deposited is the highest correlation of a deposited model for the three classes fitted by a component sample. No.\ is the component number of Table~\ref{tab:smem_components} at round 49, followed by the number of particles assigned to the component by the classification; the second Particles column is the number in the class that was fitted (classes judged usable by eye). One class of component 8 (J451 c1) and two of component 4 (J457 c0, c1) were junk and are not fitted; for three classes (J472 c2, J469 c1, J454 c2) the volume was fitted but has no unique placement, so no structure or correlation is quoted.}\label{tab:smem_validation}
\resizebox{\textwidth}{!}{%
\begin{tabular}{lrllrlrrll}
\toprule
No. & Particles & Job & Class & Particles & Structure & Corr. & Incl. & Best deposited & Reading \\
\midrule
1 & 16{,}884 & J472 & c2 & 6{,}713 & -- & -- & -- & -- & poor map, not assigned \\
\addlinespace[2pt]
2 & 20{,}049 & J463 & c1 & 12{,}677 & 9fv3 & 0.279 & 0.73 & -- & compact inward \\
 &  & J463 & c2 & 6{,}374 & sample 7 & 0.492 & 0.87 & 8tso 0.408 & outward leaning; fits better than any deposited structure \\
\addlinespace[2pt]
3 & 19{,}141 & J466 & c2 & 13{,}200 & sample 2 & 0.455 & 0.74 & 8tso 0.360 & outward open; fits better than 8tso \\
\addlinespace[2pt]
4 & 14{,}029 & J457 & c2 & 5{,}899 & 6uz2 & 0.274 & 0.69 & -- & tentative narrow intermediate \\
\addlinespace[2pt]
5 & 15{,}966 & J469 & c1 & 5{,}990 & -- & -- & -- & -- & poor map, not assigned \\
\addlinespace[2pt]
6 & 16{,}104 & J460 & c0 & 9{,}512 & sample 2 & 0.509 & 0.84 & 9fv3 0.462 & open tips, wide NBDs; fits better than any deposited structure \\
\addlinespace[2pt]
7 & 23{,}102 & J454 & c1 & 13{,}702 & 9fur & 0.371 & 0.82 & -- & intermediate inward open \\
 &  & J454 & c2 & 6{,}724 & -- & -- & -- & -- & poor map, not assigned \\
\addlinespace[2pt]
8 & 68{,}130 & J451 & c0 & 27{,}242 & 8tsq & 0.317 & 0.69 & -- & wide inward open \\
 &  & J451 & c2 & 33{,}035 & 8tsp & 0.561 & 0.90 & -- & narrower inward open \\
\bottomrule
\end{tabular}}
\end{table*}